\documentclass[11pt]{article}
\usepackage[preprint]{acl}
\usepackage{fontspec}
\usepackage{microtype}
\usepackage{amsmath,amssymb}
\usepackage{booktabs,longtable,array,multirow,tabularx}
\usepackage{graphicx}
\usepackage{adjustbox}
\usepackage{float}
\usepackage{pdflscape}
\usepackage{placeins}
\usepackage{enumitem}
\usepackage{fvextra}
\usepackage{xurl}
\hypersetup{colorlinks,linkcolor=black,citecolor=blue!50!black,urlcolor=blue!50!black}
\fvset{breaklines=true,breakanywhere=false,fontsize=\scriptsize,frame=single,framesep=4pt,rulecolor=\color{black!35}}
\setlist{nosep,leftmargin=*}
\newcommand{\ci}[2]{{\scriptsize[#1,\,#2]}}

\newcommand{\ltcaption}{}

\providecommand{\showids}{0}
\newcommand{\libcaption}[2]{\caption{#2\ifnum\showids=1\ {\scriptsize\ttfamily\textcolor{black!55}{[#1]}}\fi}\label{#1}}

\extrafloats{400}
\makeatletter
\newcommand{\rt@ttbreak}{\ifx\f@family\ttdefault\penalty\z@\fi}
\newXeTeXintercharclass\rt@breakclass
\XeTeXcharclass`\/=\rt@breakclass
\XeTeXcharclass`\-=\rt@breakclass
\XeTeXcharclass`\_=\rt@breakclass
\XeTeXcharclass`\.=\rt@breakclass
\XeTeXinterchartoks\rt@breakclass 0={\rt@ttbreak}
\AtBeginDocument{\XeTeXinterchartokenstate=1}
\makeatother

\defcitealias{anonndbias}{Jikeli et al., 2022}
\defcitealias{anonndbiasa}{Allen et al., 2023}

\title{The Hate Detection Suite: A Dataset, Classifiers, Prompts, and API\\
for Antisemitism Detection Online}
\author{
    Adam Lehavi \\
    AddressHate \\
    \texttt{alehavi@addresshate.org}
}

\begin{document}
\maketitle
\begin{abstract}
Detecting hate speech is necessary for understanding social attitudes and extremification, countering misinformation and terrorist content, and informing policy and model construction. Proper detection requires both datasets and classifiers. Datasets are needed to study observed subcategories and stereotypes online, as well as to train and benchmark tools that classify hate. Classifiers, which can produce labels related to hate speech based on input samples, are needed for large-scale analysis, science, and moderation. As hate speech is highly contextual, political, constantly evolving, and nuanced, both datasets and classifiers can quickly get outdated and face performance challenges. In this report, we introduce the classifier and dataset we've constructed to fill these gaps, starting with antisemitism. We found the largest limitations across antisemitism datasets to be limited context, missing modalities, limited platforms, and inconsistent definitions of antisemitism. To rectify this, we developed and released an annotation tool that allowed our social science team to build a diverse dataset addressing these problems. We release this dataset, spanning 7,892 posts across 19 platforms, including contextual and multimodal data. We then optimized prompts for generators and decision models and trained multiple classifiers, with our best classifier performing 20\% better than frontier models at antisemitism classification at under 5\% of the cost and 10\% of the latency. We release all the optimized prompts and classifiers at \url{https://hateapi.com}, hosting the best-performing lightweight model as well for ease of use. By introducing the Hate Detection Suite, we hope to further work towards treating hate as a robust and nuanced category of harm, improving the speed and scale of studies around it.

\medskip \noindent\textbf{Content warning.} This report studies antisemitism. It describes hateful ideas and reproduces definitions and short examples of hateful language.
\end{abstract}

\section{Introduction}\label{sec:intro}

Digital hate is an open and important problem. Hate online radicalizes and leads to real-world violence \citep{muller_fanning_2021,williams_hate_2020}. Combatting hate online requires a broad array of approaches, and can be approached from lenses of research, trust and safety, policy, and advocacy.

In spite of the efforts made by people across these areas, gaps remain. Datasets, despite being the foundation of machine learning work, have consistent problems when it comes to hate speech. Definitions are hard to agree on \citep{fortuna_toxic_2020,rottger_two_2022}. Sampling introduces bias, and as vocabulary and events rapidly change, datasets quickly get outdated \citep{wiegand_detection_2019,vidgen_directions_2020, florio_time_2020,mendelsohn_dogwhistles_2023_acl}. Classifiers and guardrails are forced to the constraints of the datasets, and so generalize poorly beyond the definitions, labels, events, and vocabulary presented to them \citep{arango_hate_2019,yin_towards_2021}.

We aim to rectify these shortcomings. In this report, we introduce and explain the following.

\begin{itemize}
\item \textbf{The AH Antisemitism Dataset}, a dataset of labeled digital content spanning 7,892 online posts over 19 platforms, including social media, news articles and AI chats, with image, video and text content as well as contextual sibling and parent posts (Section~\ref{sec:dataset}).
\item \textbf{An open classifier} built on the dataset. On our held-out test split it outperforms frontier language models on the binary question of if a post is antisemitic, as well as at naming which antisemitic concepts a post uses. It does this at a fraction of the cost and latency (Section~\ref{sec:classifiers}).
\item \textbf{Optimized and evaluated prompts and policies} for classifying antisemitism on other platforms and models (Section~\ref{sec:prompts}).
\item \textbf{The HateAPI}, a hosted endpoint for classification that serves our open classifiers and other models reached with the user's own provider key (Section~\ref{sec:hateapi}).
\end{itemize}

\FloatBarrier
\section{Related Work}\label{sec:related}
Prior work upon which the Hate Detection Suite is built falls along a few categories: definitions of antisemitism, datasets, and classifiers.

\subsection{Defining Antisemitism}\label{sec:rw-defs}

Antisemitism, as with any social phenomenon, is widely recognized yet defined in many ways. Broader tasks related to hate and hate speech often do not work on nuanced definitions. Instead, they deal with content that bears hate, or work on the definition of hate speech as targeted discrimination towards a minority group \citep{fortuna_toxic_2020,rottger_two_2022}. One issue with a broad definition of hate, however, is that hate evolves to global context. To provide a more actionable definition for police forces and policymakers, the IHRA working definition was formed, containing 11 contemporary examples. The IHRA Plenary in Bucharest adopted the working definition of antisemitism in 2016, and since then it has been the most used definition in dataset construction \citep{international_holocaust_remembrance_alliance_working_2016}. However, the 11 contemporary examples in the IHRA definition do not provide full clarity on the line between political discourse and hate. To address needs for more clearly drawn lines, initiatives including the Jerusalem Declaration on Antisemitism and the Nexus Document have been created and updated \citep{jerusalem_declaration_on_antisemitism_group_jerusalem_2021, nexus_task_force_nexus_2021}. These documents are often targeted at policymakers, and so aim to build detailed, but not subsettable, definitions of antisemitism. This restricts adoption by platforms and organizations, who must either adopt a very strict definition of antisemitism or keep soft restrictions. A step towards an adaptable definition has been the construction of the Decoding Antisemitism Lexicon \citep{becker_decoding_2024}. It describes 40 concepts across six categories, breaking antisemitism into the tropes and stereotypes that have historical and digital presence. The pilot project behind it annotated more than 100,000 comments on mainstream media across English, German, and French, proving its utility for dataset creation, social science, and model construction. The Hate Detection Suite uses the Decoding Antisemitism Lexicon, as we aim to build infrastructure usable by people in policy, research, advocacy, and trust and safety (Section~\ref{sec:taxonomy}).

\subsection{Datasets}\label{sec:rw-datasets}

Datasets form the foundation of model training, benchmarking, and evaluation. To understand the gaps in existing antisemitism datasets, we reviewed prior antisemitism and hate speech datasets, selecting 31 for closer study. Table~\ref{RW-T02} gives the dimensions we explored and where our dataset lies. While past work has produced a significant volume of labeled data, there are consistent dimensions of failure. Platform diversity is limited on social media data. Most datasets only label data for 1 or 2 platforms, meaning that building classifiers or evaluations across platforms requires using datasets with different collection methods and definitions. Posts labeled are largely in English. Very few datasets collect video or image data. There are no open datasets built on the Decoding Antisemitism Lexicon. Figures~\ref{RW-F03} and~\ref{RW-F04} in the appendix present the distribution of the datasets evaluated by year, language, and platform.

\begin{table*}[tp]\centering\footnotesize\setlength{\tabcolsep}{3pt}
\libcaption{RW-T02}{Prior datasets in our review and the dataset of this report (last row). $N$: primary corpus size, as each work defines its release. Lang.: ISO 639-1 code (multi: multilingual); blank if the work states none. Def.: definition behind the antisemitism labels, either the IHRA working definition or DA, the Decoding Antisemitism Lexicon \citep{becker_decoding_2024}. Synth.\ data: synthetic or model-generated corpus. Imag.: images in the data. Bin.\ hate and Bin.\ AS: primary binary hate or antisemitism label. Nuan.\ hate: richer hate labels. Targ.: target-group field. Impl.: implicit-hate focus. $^\dagger$Primarily English posts; Spanish- and Italian-language media also appear. $^\ddagger$Table~\ref{DS-T02}.}
\begin{tabularx}{\textwidth}{@{}>{\raggedright\arraybackslash}p{2.8cm}l>{\raggedleft\arraybackslash}p{1.33cm}>{\raggedright\arraybackslash}p{1.0cm}>{\raggedright\arraybackslash}X*{7}{>{\centering\arraybackslash}p{0.52cm}}>{\centering\arraybackslash}p{0.82cm}@{}}
\toprule
Dataset & Year & $N$ & Lang. & Platform & \multicolumn{1}{c}{\shortstack{Synth.\\data}} & \multicolumn{1}{c}{\shortstack{Imag.}} & \multicolumn{1}{c}{\shortstack{Bin.\\hate}} & \multicolumn{1}{c}{\shortstack{Bin.\\AS}} & \multicolumn{1}{c}{\shortstack{Nuan.\\hate}} & \multicolumn{1}{c}{\shortstack{Targ.}} & \multicolumn{1}{c}{\shortstack{Impl.}} & \multicolumn{1}{c@{}}{\shortstack{Def.}} \\
\midrule
\multicolumn{13}{@{}l}{\emph{Antisemitism or Israel is the focus}} \\
\citeauthor{chandra2021subverting} & 2021 & 6{,}611 &  & Twitter, Gab &  & $\checkmark$ &  & $\checkmark$ & $\checkmark$ &  &  &  \\
\citeauthor{jikeli2023antisemitic} & 2023 & 6{,}941 & en & Twitter &  &  &  & $\checkmark$ & $\checkmark$ &  &  & IHRA \\
\citeauthor{gonzalezpizarro2023understanding} & 2023 & 246{,}578 &  & 4chan /pol/ &  & $\checkmark$ &  & $\checkmark$ & $\checkmark$ &  &  &  \\
\citeauthor{behar2024image} & 2024 & 1{,}520 &  & X, TikTok &  &  &  & $\checkmark$ & $\checkmark$ &  &  & IHRA \\
\citeauthor{felkner2024gpt} (WinoSemitism) & 2024 & 58{,}816 & en & -- & $\checkmark$ &  &  &  &  &  &  &  \\
\citeauthor{dinu2025antisemro} (AntiSemRO) & 2025 & 2{,}165 & ro & social media &  &  &  &  & $\checkmark$ &  &  &  \\
\citeauthor{weinberg2025hidden} & 2025 & 1{,}261{,}267 &  & Reddit &  &  &  &  & $\checkmark$ &  & $\checkmark$ &  \\
\citeauthor{jikeli2026antisemitism} & 2026 & 340 &  & X, TikTok &  &  &  & $\checkmark$ & $\checkmark$ &  &  & IHRA \\
\citeauthor{soemer2026antisemitische} & 2026 & 8{,}048 & de & Twitter &  &  &  & $\checkmark$ &  &  &  & IHRA \\
\midrule
\multicolumn{13}{@{}l}{\emph{Several targets, with a Jewish-target part}} \\
\citeauthor{fortuna2019hierarchically} & 2019 & 5{,}668 & pt & Twitter &  &  & $\checkmark$ &  & $\checkmark$ &  &  &  \\
\citeauthor{ousidhoum2019multilingual} (MLMA) & 2019 & 13{,}014 & multi & Twitter &  &  &  &  & $\checkmark$ & $\checkmark$ &  &  \\
\citeauthor{mathew2021hatexplain} (HateXplain) & 2021 & 20{,}148 & en & Twitter, Gab &  &  &  &  & $\checkmark$ & $\checkmark$ &  &  \\
\citeauthor{elsherief2021latent} (Latent Hatred) & 2021 & 22{,}584 & en & Twitter &  &  &  &  &  &  & $\checkmark$ &  \\
\citeauthor{botelho2021deciphering} & 2021 & 5{,}000 & en & Twitter &  & $\checkmark$ &  &  &  &  & $\checkmark$ &  \\
\citeauthor{vidgen2021learning} (DynaHate) & 2021 & 41{,}255 & en & -- & $\checkmark$ &  & $\checkmark$ &  &  & $\checkmark$ &  &  \\
\citeauthor{fanton2021human} (Multi-Target CONAN) & 2021 & 5{,}003 & en & -- & $\checkmark$ &  &  &  &  & $\checkmark$ &  &  \\
\citeauthor{anonndbias} (ISCA report) & 2022 & 6{,}000 & en & Twitter &  &  &  &  & $\checkmark$ &  &  & IHRA \\
\citeauthor{ramponi2022addressing} & 2022 & 10{,}028 & en, it & Twitter &  &  &  &  & $\checkmark$ & $\checkmark$ &  &  \\
\citeauthor{vargas2022hatebr} (HateBR) & 2022 & 7{,}000 & pt & Instagram &  &  &  &  & $\checkmark$ & $\checkmark$ &  &  \\
\citeauthor{anonndbiasa} (ISCA report) & 2023 & 6{,}000 &  & X &  &  & $\checkmark$ &  & $\checkmark$ &  &  & IHRA \\
\citeauthor{almohaimeed2023thos} (THOS) & 2023 & 8{,}282 &  & Twitter &  &  &  &  & $\checkmark$ & $\checkmark$ &  &  \\
\citeauthor{hamad2023offensive} & 2023 & 15{,}881 & he & Twitter &  &  &  &  & $\checkmark$ &  &  &  \\
\citeauthor{ocampo2023depth} (ISHate) & 2023 & 29{,}116 &  & several &  &  &  &  &  &  & $\checkmark$ &  \\
\citeauthor{delbari2024spanning} (Phate) & 2024 & 7{,}056 & fa & Twitter &  &  &  &  & $\checkmark$ & $\checkmark$ &  &  \\
\citeauthor{grigoreva2024rubia} (RuBia) & 2024 & 1{,}989 & ru & -- & $\checkmark$ &  &  &  &  &  &  &  \\
\citeauthor{leonardelli2025multa} (MuLTa) & 2025 & 3{,}929 & it, pl & Telegram &  &  & $\checkmark$ &  & $\checkmark$ & $\checkmark$ &  &  \\
\citeauthor{qu2025hate} & 2025 & 2{,}160 &  & -- & $\checkmark$ & $\checkmark$ & $\checkmark$ &  &  &  &  &  \\
\citeauthor{brito2026toxsyn} (ToxSyn-PT) & 2026 & 53{,}274 & pt & -- & $\checkmark$ &  &  &  & $\checkmark$ & $\checkmark$ &  &  \\
\midrule
\multicolumn{13}{@{}l}{\emph{Several targets or general; no Jewish-target part named}} \\
\citeauthor{rottger2022multilingual} (Multilingual HateCheck) & 2022 & 36{,}582 & 10 langs & -- & $\checkmark$ &  &  &  &  &  &  &  \\
\citeauthor{tonneau2025hateday} (HateDay) & 2025 & 240{,}000 & 8 langs & Twitter &  &  & $\checkmark$ &  &  &  &  &  \\
\midrule
\textbf{This report} & 2026 & 7{,}892 & en$^\dagger$ & 19 sources$^\ddagger$ &  & $\checkmark$ &  & $\checkmark$ & $\checkmark$ &  &  & DA \\
\bottomrule
\end{tabularx}
\end{table*}

\paragraph{Antisemitism-Specific Datasets.} There are many datasets built for antisemitism, all with slightly different choices in platform, approach, and labeling schema. We group by lab or initiative to best explain the field.

\emph{The Institute for the Study of Contemporary Antisemitism (ISCA)} at Indiana University outputs a large volume of antisemitism-specific datasets, focusing on Twitter or X and mainly using the IHRA definition of antisemitism. Part of what has enabled them to collect this amount of data is an annotation portal they developed that lets annotators label with the full context, including images and threads, although these are rarely provided in the final datasets \citep{jikeli_annotating_2024,isca_annotation_portal}. They have used this tool in the past to have entire classes of trained undergraduates label data \citep{jikeli2023hate}. The datasets from the lab include: 6,941 English tweets from 2019 to 2021 drawn from keyword samples labeled according to which part of the IHRA definition is applied, as well as counterspeech \citep{jikeli2023antisemitic}; 8,048 German tweets from 2019 to 2022 labeled as antisemitic or not according to the IHRA definition \citep{soemer2026antisemitische,jikeli2023german}; 11,243 tweets labeled for anti-Asian, anti-Black, antisemitic, anti-Latino, and Islamophobic bias \citep{anonndbias,anonndbiasa,jikeli2023hate}; and content from X and TikTok related to October 7th, 2023, follow-ups in 2023 and 2024, and the October 2025 hostage release \citep{behar2024image, jikeli2025antisemitism, jikeli2026dataset}. As the authors note, the datasets are not comprehensive across topics, languages, platforms, and time periods.

\emph{The Decoding Antisemitism project} at the Technische Universit\"at Berlin wrote the Lexicon we build upon \citep{becker_decoding_2024}. The project studied responses to moderate mainstream news outlets on Facebook, YouTube, Instagram, X, and the site threads themselves across the United Kingdom, France, and Germany \citep{becker_decoding_report_2024}. The team investigated discourse events that provoked antisemitic communication over a three year span. The final result was more than 125,000 labeled user comments across 27 events, summarized in 6 discourse reports \citep{becker_decoding_report_2024}. The authors note that the work focused on the audience that consumes moderate mainstream media, that the antisemitism found was dependent on the country, topic, and platform, and that thread-level context was often necessary for understanding the final label \citep{chapelan_decoding_2023,steffen_algorithms_2024,becker_decoding_report_2024}. Additionally, the project disseminates the Lexicon and selected resources, but the full dataset is not released in an open and accessible manner \citep{steffen_codes_2023, becker_decoding_2024}.

\emph{Other researchers} contribute across diverse platforms and methods. \citet{chandra2021subverting} collect and label 3,102 Twitter and 3,509 Gab posts, labeling across images and text. \citet{zannettou_quantitative_2020} measure antisemitism on 4chan's /pol/ and Gab, and \citet{gonzalezpizarro2023understanding} analyze antisemitic and Islamophobic images and text on /pol/ using the CLIP model. \citet{weinberg2025hidden} look at two QAnon subreddits for implicit antisemitism. AntiSemRO \citep{dinu2025antisemro} labels Romanian social-media posts for nuanced antisemitism labels including counterspeech and anti-Zionism. \citet{felkner2024gpt} build a fairness benchmark for the Jewish community from a community survey \citep{felkner2024winosemitismdataset}. Further studies analyze antisemitism on Twitter \citep{riedl2022platformed,ozalp2020antisemitism}, propose dimensions of antisemitism \citep{enstad2023accounting} and provide topic-modeling suggestions \citep{minello2022benchmark}.

These datasets share common limitations, present in the columns of Table~\ref{RW-T02}. While some limitations are inevitabilities of manual data collection, namely temporal and language-based bias, others emerge as collective shortsights. Each study covers one or two platforms, most often Twitter or X. Several, including those of ISCA, are sampled by keyword or search term, biasing towards explicit hate and making implicit hate underreported. Those that name a definition record a binary decision, only sometimes including the specific part of the definition that applies. Few keep the context and multimodality a post was written around, although the groups that train classifiers on such data conclude that context is what their models lack for coded and implicit samples (Section~\ref{sec:rw-classifiers}).

\paragraph{Antisemitism as a Target Group.} Most of the selected datasets label hate against several target groups, with Jews being one of many religions or bias categories compared. Some datasets label social media content, building upon existing work by including rationales \citep{mathew2021hatexplain}, non-English content \citep{ramponi2022addressing, vargas2022hatebr, ousidhoum2019multilingual, tonneau2025hateday}, additional dimensions of analysis or layers of hate \citep{ousidhoum2019multilingual, vargas2022hatebr}, or being comprehensive across target groups \citep{almohaimeed2023thos}. Datasets for implicit hate, such as Latent Hatred \citep{elsherief2021latent} and ISHate \citep{ocampo2023depth}, include granular labels on the hardest type of hate to spot. Synthetic datasets are able to reach a scale outside of the limitations of manual curation. DynaHate \citep{vidgen2021learning}, CONAN \citep{chung_conan_2019_acl}, and the subsequent Multi-Target CONAN \citep{fanton2021human} all use human-in-the-loop approaches to generate thousands of high-quality synthetic samples related to counter-narratives and hate. These datasets share the limitations of antisemitism-specific datasets, while introducing additional dimensions of failure. There are no negative samples related to topics around antisemitism, meaning that recall is useful to measure but not precision. Additionally, the method of data gathering for antisemitic content is neither reflective nor complete to the complete range of tropes observed in antisemitic discourse online.

\paragraph{General Hate-Speech Datasets.} The wider literature on hate-speech data is large. We referred to surveys to better understand \citep{schmidt_survey_2017,fortuna_survey_2018,poletto_resources_2021,vidgen_directions_2020,jahan_systematic_2023}. Early Twitter datasets label a variety of topics, including racism and sexism \citep{waseem_hateful_2016}, hate speech and offensive language \citep{davidson_automated_2017}, and abusive behavior at scale \citep{founta_large_2018}. Later resources cover niche supremacist forums \citep{de_gibert_hate_2018}, offensive posts \citep{zampieri_predicting_2019}, anti-immigrant and misogynist hate \citep{basile_semeval_2019}, social bias \citep{sap2020social}, hate on Gab \citep{kennedy2022introducing} and corpus construction for bias measurement \citep{kennedy_constructing_2020,sachdeva_measuring_2022}. Much of this work does not label hate speech as laws or platform policies define it, instead looking at toxicity, offensiveness, and emotion \citep{fortuna_toxic_2020}. Three findings from this literature shaped our collection. Sampling by keyword or by user biases a dataset and inflates reported scores \citep{wiegand_detection_2019,arango_hate_2019}. Detectors generalize poorly across datasets \citep{yin_towards_2021}. Context and coded language matter, is rarely captured, and changes classifier performance \citep{vidgen_introducing_2021, pavlopoulos_toxicity_2020_acl, elsherief2021latent,mendelsohn_dogwhistles_2023_acl}.

\paragraph{Multimodality.} Many platforms, such as TikTok, YouTube, and Instagram, center almost entirely around multimodal content. Additionally, hate frequently travels through memes, video, and around these multimodal spaces \citep{kiela_hateful_2020_neurips,das_hatemm_2023,becker2026decoding}. In spite of this, multimodal antisemitism datasets are rare. The largest reason is added effort across all steps of analysis, including extraction, standardization, storage, annotation, and classification. Keyword-based discovery also fails to be as effective. However, this work is still necessary for the field, as well as for the safety tools and decisions that need to be on top of this work. Two studies label antisemitic posts with images \citep{chandra2021subverting,gonzalezpizarro2023understanding}.  \citet{botelho2021deciphering} evaluate detectors on implicit multimodal hate, with data derived from MMHS150K \citep{gomez2020exploring}. \citet{qu2025hate} generate 1,860 optical illusions from 62 hate messages with Stable Diffusion and ControlNet to test moderation classifiers. General multimodal resources include the Hateful Memes dataset \citep{kiela_hateful_2020_neurips}, Arabic hateful memes \citep{kmainasi2026aha} and hateful video datasets \citep{das_hatemm_2023,wang_multihateclip_2024,zhang2025scpdehate}. Our dataset stores the images and video of the 533 posts that have them, being not only multimodal but also real data.

\paragraph{Synthetic Generation.} Synthetic generation, as compared to manual post collection, gives broader control over exactly what researchers produce and test. Works such as ToxiGen \citep{hartvigsen2022toxigen} and ToxSyn-PT  \citep{brito2026toxsyn} produce toxic and non-toxic samples about minority groups, created generally and to fool particular classifiers. Functional tests evaluate detectors \citep{rottger2021hatecheck} and moderation policies \citep{zheng_hatemoderate_2023} against hate specifically. While there is work to integrate models and humans together for mass-scale data generation, including work mentioned above, a study on Jewish context specifically \citet{felkner2024gpt} found past generations of models to be insufficient. The Hate Detection Suite keeps human labels on real posts, avoiding automated approaches in favor of a strong seed of human data.

\subsection{Classifiers}\label{sec:rw-classifiers}

\paragraph{Antisemitism Classifiers: Language Models.} Work on detecting antisemitism with language models comes from research projects, advocacy organizations and academic papers. While the work first started with finetuning encoders, as frontier models have gotten increasingly competent, work has shifted towards prompted language models.

The Decoding Antisemitism project trained and tested classifiers on its own annotated comments. It found the Perspective API biased towards keywords and weak at detecting disguised antisemitism \citep{chapelan_decoding_2023}. The team also finetuned BERT-based models and prompted GPT-3.5 and 4, achieving a top F1 score of 0.76 on binary antisemitism detection \citep{steffen_algorithms_2024}. The authors concluded that classifying entire threads was more promising than individual comments, found binary labels insufficient for antisemitism as they miss implicit tropes, and saw prompt optimization yielding as promising gains as model finetuning \citep{becker_decoding_report_2024}. Recent work has yielded similar results, with performance on context-dependent posts yet to be strong \citep{becker2026decoding, blue_square_alliance_testing_2025}.

Other academic papers have found prompting with taxonomies \citep{soemer_you_2026}, definitions \citep{patel2025evaluating}, and examples to have varied results. The general finding is that a taxonomical definition of antisemitism improves language model classification performance over a baseline, but certain subcategories such as post-Holocaust antisemitism remain difficult to categorize \citep{halevy2026evaluating}.  Related work tests counterfactual robustness in antisemitism detection \citep{case2026counterfactual}. For general hate speech, prompted LLMs have been probed for their strengths and vulnerabilities \citep{roy_probing_2023,guo_investigation_2024}, compared with human annotators on implicit hate \citep{huang_chatgpt_2023}, tested against functionality tests \citep{das2024evaluating} and studied as content moderators \citep{kumar_watch_2024}. 

Across these sources, the largest issue is generalization and a true understanding of the labels. Toxicity and broad hate scorers miss antisemitism. Models trained or prompted for specific examples fail on implicit and context-dependent sources. Our classifiers therefore read a post together with its thread and media, and our labels keep apart the cases that need co-text or outside knowledge.

\paragraph{Antisemitism Classifiers: Other Approaches.} Before language models, antisemitism was detected with feature-based classifiers \citep{warner_detecting_2012}, multimodal deep learning models \citep{chandra2021subverting}, and contrastive image-text models \citep{gonzalezpizarro2023understanding}. Toxicity scorers, despite known limitations \citep{mihaljevic2023toxic,kirchmair2026profiling}, are used widely for antisemitism classification. The Perspective API, the most widely used scorer \citep{lees_new_2022}, is being retired at the end of 2026 \citep{jigsaw_perspective_sunset_2026}. HateBERT, a BERT model re-trained for abusive language, is another approach similar to the models trained by the Decoding Antisemitism project \citep{caselli_hatebert_2021}. Our classifiers are QLoRA adapters on open vision-language models \citep{hu_lora_2022, dettmers_qlora_2023}. 

\paragraph{Prompt Optimization for Classification and Moderation.} Policy wording can be optimized when it is viewed as an input. This can be done via automatic prompt engineering, searching and evolving different language model instructions for the ones that best perform on a scored task \citep{zhou_large_2023,yang_large_2024,pryzant_automatic_2023, guo_evoprompt_2024,fernando_promptbreeder_2024}. Approaches vary widely, but demand for prompt optimization grows as more policies get used as prompts for language model-based moderation  and classification \citep{khattab_dspy_2024, opsahl-ong_optimizing_2024, yuksekgonul_textgrad_2024, agrawal_gepa_2026, palla_policy-as-prompt_2025}.  We optimize policies with Zentropi's criteria optimizer \citep{zentropi_policy_guide} and select them on our validation split (Section~\ref{sec:prompts}).

\FloatBarrier
\section{Dataset}\label{sec:dataset}

\subsection{Overview}\label{sec:ds-overview}

The AH Antisemitism Dataset\footnote{\url{https://huggingface.co/datasets/AddressHate/AH-Antisemitism-Multimodal}} is an open dataset of 7,892 online posts annotated for antisemitism by the AddressHate annotation team, a team of five annotators all with a Master's degree or higher in a social science field and extensive training in annotating according to the Decoding Antisemitism Lexicon \citep{becker_decoding_2024}. There are 3,951 posts annotated by multiple distinct people (50.1\%) and 3,941 annotated by one person (49.9\%). The posts come from 19 platforms and source types, including social media comments, web articles and AI chats. All content was captured between August and November 2026 with the \href{https://www.addresshate.org/annotator}{AddressHate Annotator}, which also captured thread context, images, and video. Each post carries one or more of seven ideation codes and any of 40 concept, trope, or stereotype-level labels taken from the Decoding Antisemitism Lexicon \citep{becker_decoding_2024}. All posts included have complete agreement from all annotators, with actively disputed posts being excluded from the released dataset. The release is gated and licensed for non-commercial use only, with the most current license present at the download link. For commercial use, contact AddressHate.

This section gives the main facts. Appendix~\ref{app:dataset} holds the detail and is referenced throughout: a table of summary measures (Table~\ref{DS-T01}), the annotation team's full definitions with an illustrative thread (Appendix~\ref{app:ds-taxonomy}), its account of each project (Appendix~\ref{app:ds-projects}), breakdowns by split, platform, project, annotator and media (Appendix~\ref{app:ds-distribution}), the aggregation and inclusion rules (Appendix~\ref{app:ds-aggregation}), and the full disagreement and agreement statistics (Appendices~\ref{app:ds-disagreement} to~\ref{app:ds-kappa}).

\subsection{Taxonomy}\label{sec:taxonomy}

AddressHate labels online content with a two-part scheme. The first part is the \emph{ideation} code. It says whether a post is antisemitic and, if it is, how a reader understands that. The second part names the \emph{concepts} that the antisemitic meaning draws on, such as conspiracy theories or Holocaust distortion. Annotators pick these only when the ideation is antisemitic, and they may pick as many as apply. The concepts are the 40 concepts of the Decoding Antisemitism Lexicon \citep{becker_decoding_2024}, in its order. Figure~\ref{TX-D01} shows the complete antisemitism taxonomy. This two-part schema is the one AddressHate plans to follow as it develops taxonomies for anti-Black racism, anti-LGBTQ hate and other forms of hate. Throughout, a \emph{concept} is one of the 40 stereotype-level labels, and a \emph{category} is one of the six groups (C1--C6) that hold them. \emph{Any-I1} means a post with at least one I1-family code (I1, I1a, I1a+ or I1b), analogous to the binary question of if something is antisemitic or not. We label a third, supplementary label of other hate ideologies present, and give more detail on this in Section~\ref{sec:ds-supplementary}.

\begin{figure*}[t]\centering
\includegraphics[width=1.0\textwidth,height=0.8\textheight,keepaspectratio]{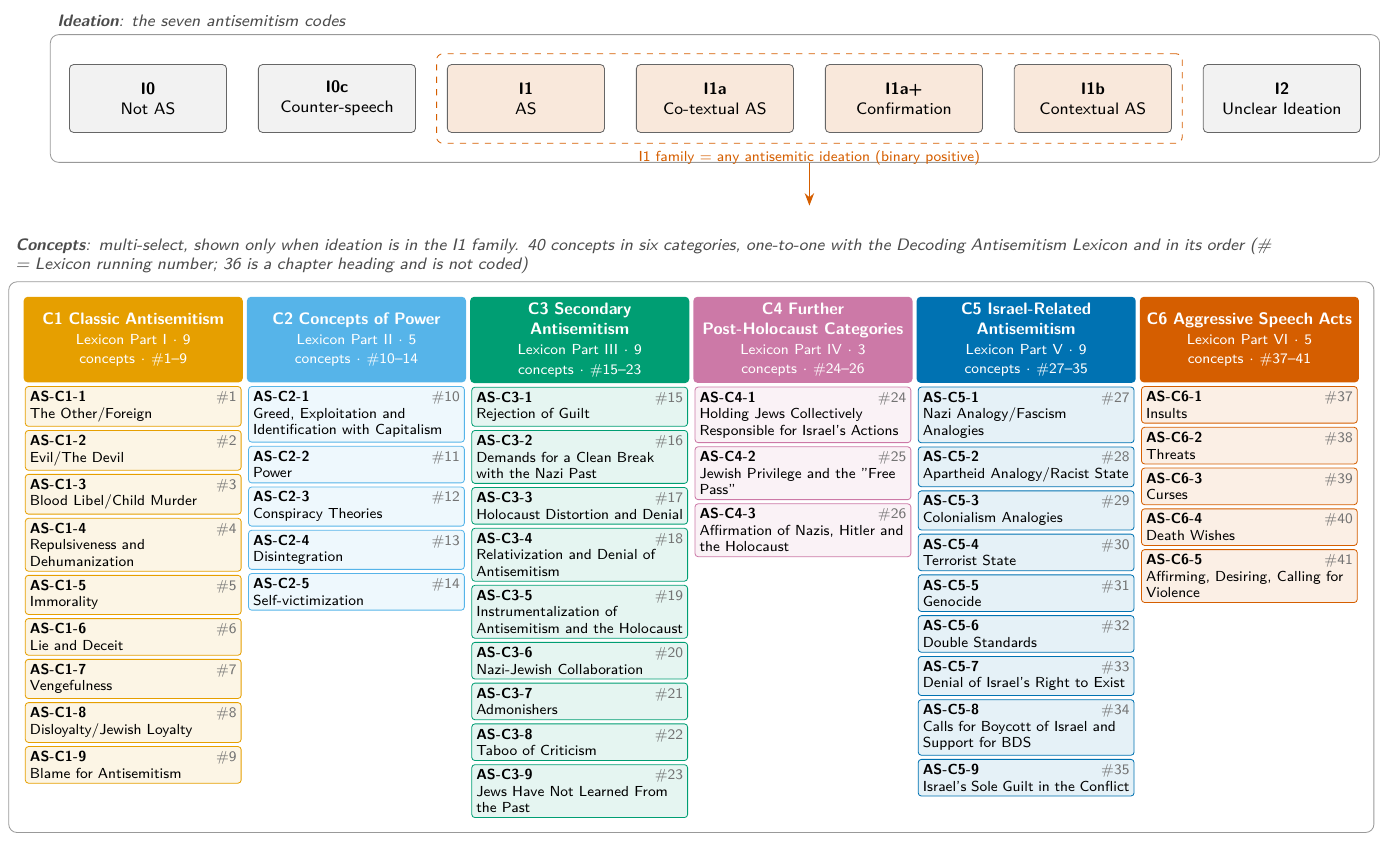}
\libcaption{TX-D01}{The antisemitism taxonomy. Top: the seven ideation codes; the dashed box is the I1 family. Bottom: the six categories and 40 concepts, with each concept's running number in the Decoding Antisemitism Lexicon \citep{becker_decoding_2024}.}
\end{figure*}

\paragraph{Ideation.} Ideation answers: is this post antisemitic? If the answer is no, then I0 is applied. If the text actively pushed back against antisemitism, I0c or counterspeech is applied. If the text is truly ambiguous, I2 is applied. If a post is antisemitic, it must be some form of I1. I1a means the antisemitic nature of the post can only be understood from the co-text around a post, such as the parent or sibling posts. I1a+ means a post confirms antisemitic posts around it, without added or modifying the referred concepts. Contextual antisemitism, meaning that the reader needs outside knowledge about political figures, dog whistles, or historical tropes, gets labeled I1b. If a post can be clearly understood as antisemitic without any of the above context or co-text, it is simply given I1. The boundary of I1a and I1b is defined by if the user can understand the label from the thread alone or not. These two labels are not mutually exclusive, with 81 posts coded as both. An illustrative thread is given in Appendix~\ref{app:ds-taxonomy}. We record this level of detail to avoid the pitfalls of prior studies, being able to better identify where and why models fail, study counterspeech, and give added transparency into our coding process. In our final dataset, we record 35.7\% of posts as any-I1. Table~\ref{DS-T04} gives the full distribution.

\begin{table}[t]\centering\small
\libcaption{DS-T04}{Ideation selections in the included corpus. Each included post counts once per selected ideation. Selections overlap, so percentages can sum above 100\%.}
\begin{adjustbox}{max width=\linewidth}
\begin{tabular}{llr}
\toprule
Ideation & Posts & Share of included corpus \\
\midrule
I0 & 4,450 & 56.39\% \\
I0c & 562 & 7.12\% \\
I1 & 1,153 & 14.61\% \\
I1a & 1,400 & 17.74\% \\
I1a+ & 189 & 2.39\% \\
I1b & 169 & 2.14\% \\
I2 & 62 & 0.79\% \\
\bottomrule
\end{tabular}

\end{adjustbox}
\end{table}

\paragraph{Concepts.} Once a post is marked antisemitic, the annotator records which antisemitic tropes are present. The 40 concepts are grouped in 6 categories, spanning classic stereotypes, ideas of Jewish power and conspiracy, Holocaust distortion, Israel-specific antisemitism, verbal attacks, and more. A post can and often uses several at once. While all 40 concepts occur in the dataset, support is incredibly uneven. Our most common label, AS-C2-3 (Conspiracy Theories) has 607 labeled posts, while the median concept has 67 posts and the rarest has only 14.

\subsection{Creation}\label{sec:ds-collection}

Our team worked to develop the \href{https://www.addresshate.org/annotator}{AddressHate Annotator} to work around a few main constraints in data collection. Content needs to be collectable on sites normally gated by exclusive or expensive APIs. Collaboration between social scientists and the machine learning team needs to be seamless and in a single platform. Contextual and multimodal content needs to be captured fully for accurate models and social science. Data from a wide range of platforms needs to be standardizable, exportable, and easily usable. The Annotator is a browser extension, free for academic use, that adds an Annotate button to posts on the supported platforms, captures the post in place with its thread context and media, and records the annotator's judgement under the project's codebook. Our current snapshot comes from a snapshot of current annotations, but our team continues to annotate data and has recently passed 15,000 total samples annotated. For licensing rights to the continuously annotated data, please contact AddressHate.

Table~\ref{DS-T02} gives the included posts by platform and source (Figure~\ref{DS-F02} in the appendix shows the same counts). Web articles are a source type spanning publishers, not a single website.

\begin{table}[t]\centering\small
\libcaption{DS-T02}{Included posts by platform and source.}
\begin{adjustbox}{max width=\linewidth}
\begin{tabular}{ll}
\toprule
Platform/source & Included posts \\
\midrule
X & 1,729 \\
TikTok & 1,415 \\
Facebook & 1,204 \\
YouTube & 1,102 \\
4chan & 634 \\
Reddit & 584 \\
Web articles & 417 \\
Bluesky & 240 \\
Rumble & 225 \\
Instagram & 85 \\
8chan & 76 \\
ChatGPT & 41 \\
Qwen & 38 \\
DeepSeek & 25 \\
Mastodon & 25 \\
Claude & 18 \\
Gemini & 16 \\
LinkedIn & 13 \\
Grok & 5 \\
\bottomrule
\end{tabular}

\end{adjustbox}
\end{table}

\subsection{Project Selection}\label{sec:ds-projects}

The annotation team collected data around \emph{discourse events}: incidents with the potential to provoke antisemitic conversation. We did this because antisemitic speech online spikes around major events \citep{zannettou_quantitative_2020}, an event provides a baseline topic for cross-platform normalization, and reading the top comments under a popular event shows a discussion as everyday users interact with them, instead of introducing bias like keyword-based discovery \citep{wiegand_detection_2019}. Table~\ref{DS-T03} gives the included posts and observed concepts for each project.

\begin{table}[t]\centering\small
\libcaption{DS-T03}{Included posts and observed concepts (of 40) by captured project.}
\begin{adjustbox}{max width=\linewidth}
\begin{tabular}{llr}
\toprule
Captured project & Posts & Observed concepts \\
\midrule
No recorded project & 3,034 & 40 \\
FlyDubai Terrorist Hijack & 1,042 & 26 \\
U.S. Politicians' Yom Kippur Greetings & 952 & 39 \\
Testing Annotations & 904 & 40 \\
UK Antisemitism Report & 802 & 28 \\
Mamdani Speech on Arresting Netanyahu & 578 & 23 \\
Tucker Carlson & 300 & 20 \\
Italian Media & 166 & 32 \\
Spanish Media & 139 & 28 \\
\bottomrule
\end{tabular}

\end{adjustbox}
\end{table}

We now briefly cover the discourse events analyzed. For \emph{Mamdani Speech on Arresting Netanyahu}, we analyzed reactions to NYC Mayor Mamdani's call to arrest Netanyahu under the ICC warrant across YouTube and X. For \emph{U.S. Politicians' Yom Kippur Greetings}, we analyzed the comments under greetings posted by three U.S. politicians on X and Facebook. For \emph{FlyDubai Terrorist Hijack}, we annotated TikTok comments responding to news sources with different political leanings along with an independent influencer. After the event-driven collection several categories of antisemitism remained sparsely represented, so additional samples were sought through targeted keyword searches, including in \emph{Spanish-language} and \emph{Italian-language media}, between October 13 and November 4, 2026. The annotation team's detailed notes on source selection and topic coverage are in Appendix~\ref{app:ds-projects}.

\subsection{Distribution, Context and Media}\label{sec:ds-distribution}

Our dataset, when broken up by source type, has 7,332 social media posts (92.9\%) from 12 platforms, 417 web articles (5.3\%), and 143 AI chat responses (1.8\%). By using the AddressHate Annotator, we're able to include the full text context necessary for classification. For AI chats, this includes prior responses and prompts from the user. For social media, this includes parent and sibling posts when they contribute to the final label. 6,838 posts (86.6\%) have ancestors in their thread included, and 2,443 posts (31.0\%) have siblings. Sibling posts are only included as context when manually selected by the user. Posts can also have and track multiple levels of parent posts, with our deepest comment having 21 ancestors. 

\begin{table}[t]\centering\small
\libcaption{DS-T31}{Associated media of the included posts, counting media of the focal post and of its captured context.}
\begin{adjustbox}{max width=\linewidth}
\begin{tabular}{lrr}
\toprule
Associated media & Posts & Share of included corpus \\
\midrule
No image or video & 7,359 & 93.25\% \\
Images only & 387 & 4.90\% \\
Video only & 142 & 1.80\% \\
Images and video & 4 & 0.05\% \\
\midrule
Any media & 533 & 6.75\% \\
\bottomrule
\end{tabular}

\end{adjustbox}
\end{table}

\begin{figure}[t]\centering
\includegraphics[width=\columnwidth,height=0.8\textheight,keepaspectratio]{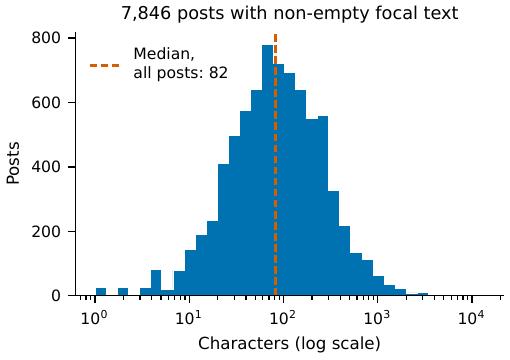}
\libcaption{DS-F23}{Focal text length in characters. The logarithmic histogram omits zero lengths only for plotting. The median line includes all posts, including empty text. The distribution describes captured content.}
\end{figure}

Media is included in 533 posts (6.8\%), with a detailed breakdown in Table~\ref{DS-T31}. The median annotated piece of text is 82 characters and 14 words, with roughly lognormal distribution displayed in Figure~\ref{DS-F23}. Context has a median of 571 characters. We track language across the 1,729 posts (21.9\%) from X, using the value provided in post metadata.

\begin{figure*}[t]\centering
\includegraphics[width=0.7\textwidth,height=0.8\textheight,keepaspectratio]{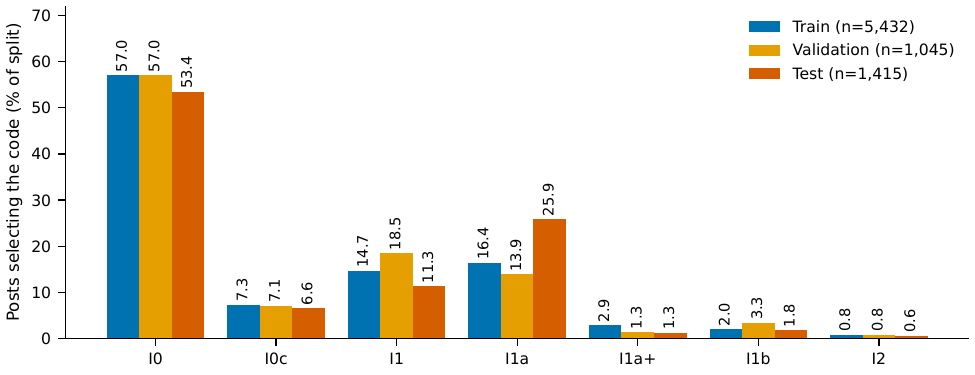}
\libcaption{DS-F31}{Ideation codes by split. Share of each split's posts that carry the code. A post with several codes counts under each.}
\end{figure*}

\begin{figure*}[t]\centering
\includegraphics[width=0.8\textwidth,height=0.8\textheight,keepaspectratio]{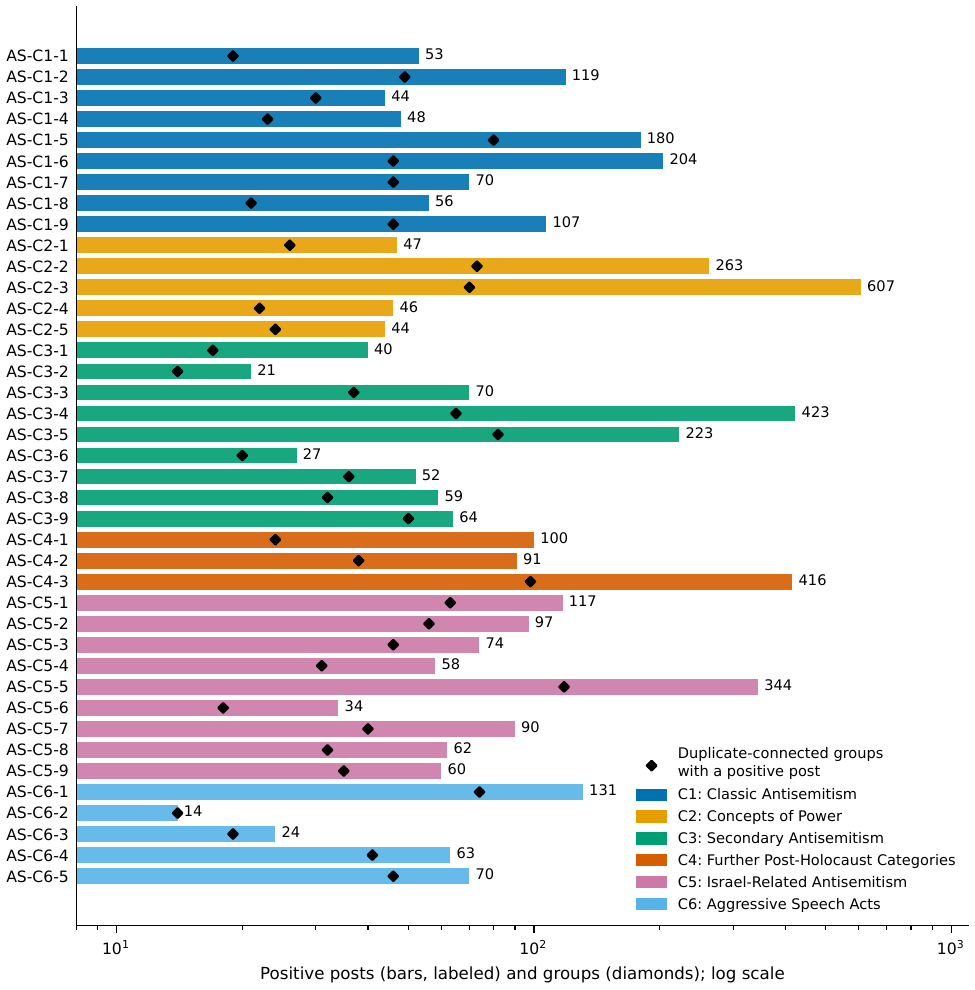}
\libcaption{DS-F06}{Positive support by concept. Blue bars count unique positive posts; orange diamonds count observed discussion components before duplicate merging. All 40 concepts occur. The logarithmic axis displays the long tail; concept counts overlap.}
\end{figure*}

We tried splitting our data along several constraints. We aimed to get at least 10\% of the dataset in validation and testing, make validation data temporally subsequent to training data and test data based on the most recent posts, not include hints with annotations from later responses to threads in training or validation, split individual threads into one of the categories, split all concepts and ideations roughly evenly, and balance multimodal content. Our final train split has 5,432 posts (68.8\%), validation has 1,045 (13.2\%) and test has 1,415 (17.9\%). The I1-family share is 34.9\% in train, 35.1\% in validation and 39.4\% in test, and the full breakdown is in Figure~\ref{DS-F31}. Every concept occurs in every split, although the support in test and validation can be less than 10 for the rarest ones. Figure~\ref{DS-F06} includes the support by concept. There are 5,088 posts with no concept, 1,584 with one and 1,220 with several. Of the 2,804 posts with at least one concept, 963 include concepts from two or more categories. Appendix~\ref{app:ds-distribution} holds more information on our dataset's diversity and distribution.

\subsection{Supplementary Selections}\label{sec:ds-supplementary}

\begin{table*}[t]\centering\footnotesize\setlength{\tabcolsep}{3.5pt}
\libcaption{TX-T07}{Supplementary ideology selections by platform. Platforms with no selection (the six AI chat sources and LinkedIn) and the six unobserved options are omitted.}
\begin{adjustbox}{max width=\linewidth}
\begin{tabular}{@{}l rrrrrrrrrrrr@{}}
\toprule
Option & \rotatebox{70}{X} & \rotatebox{70}{TikTok} & \rotatebox{70}{Facebook} & \rotatebox{70}{YouTube} & \rotatebox{70}{4chan} & \rotatebox{70}{Reddit} & \rotatebox{70}{Web articles} & \rotatebox{70}{Bluesky} & \rotatebox{70}{Rumble} & \rotatebox{70}{Instagram} & \rotatebox{70}{8chan} & \rotatebox{70}{Mastodon} \\
\midrule
Anti-Black Racism & 14 & \color{black!35}0 & 3 & \color{black!35}0 & 28 & \color{black!35}0 & \color{black!35}0 & \color{black!35}0 & 14 & \color{black!35}0 & 2 & \color{black!35}0 \\
Anti-Asian Racism & 1 & \color{black!35}0 & 1 & \color{black!35}0 & 14 & \color{black!35}0 & \color{black!35}0 & \color{black!35}0 & \color{black!35}0 & \color{black!35}0 & \color{black!35}0 & \color{black!35}0 \\
Misogyny/Sexism & 15 & 1 & 3 & \color{black!35}0 & 16 & 7 & \color{black!35}0 & \color{black!35}0 & 7 & 1 & 3 & 1 \\
Anti-Latino/Anti-Hispanic Racism & \color{black!35}0 & \color{black!35}0 & 1 & \color{black!35}0 & 4 & \color{black!35}0 & \color{black!35}0 & \color{black!35}0 & 2 & \color{black!35}0 & \color{black!35}0 & \color{black!35}0 \\
Anti-Arab Racism & 9 & 1 & 4 & 1 & 2 & \color{black!35}0 & \color{black!35}0 & \color{black!35}0 & \color{black!35}0 & \color{black!35}0 & \color{black!35}0 & 1 \\
Islamophobia & 108 & 27 & 33 & 9 & 2 & 1 & 1 & 1 & 2 & \color{black!35}0 & 1 & 4 \\
Other Racism(s) & \color{black!35}0 & \color{black!35}0 & \color{black!35}0 & \color{black!35}0 & 5 & \color{black!35}0 & \color{black!35}0 & \color{black!35}0 & \color{black!35}0 & 1 & 1 & \color{black!35}0 \\
Anti-White Racism & \color{black!35}0 & \color{black!35}0 & \color{black!35}0 & \color{black!35}0 & \color{black!35}0 & \color{black!35}0 & \color{black!35}0 & \color{black!35}0 & 1 & \color{black!35}0 & \color{black!35}0 & \color{black!35}0 \\
Anti-Immigrant Hate & 7 & \color{black!35}0 & 7 & 3 & \color{black!35}0 & 1 & \color{black!35}0 & \color{black!35}0 & 3 & \color{black!35}0 & \color{black!35}0 & 1 \\
White Supremacy & 2 & \color{black!35}0 & \color{black!35}0 & 2 & 11 & 1 & \color{black!35}0 & \color{black!35}0 & 9 & \color{black!35}0 & 7 & \color{black!35}0 \\
Anti-LGBTQ+ & 13 & 1 & 2 & \color{black!35}0 & 20 & 1 & \color{black!35}0 & \color{black!35}0 & 3 & \color{black!35}0 & 6 & 1 \\
Ableism & 9 & 4 & 2 & 1 & 38 & \color{black!35}0 & \color{black!35}0 & \color{black!35}0 & 11 & \color{black!35}0 & 2 & \color{black!35}0 \\
Anti-Elitism (that may be coded antisemitism) & 2 & \color{black!35}0 & \color{black!35}0 & 6 & 3 & \color{black!35}0 & \color{black!35}0 & 2 & 1 & \color{black!35}0 & 2 & \color{black!35}0 \\
Conspiracy Narratives (not AS) & 4 & 7 & 14 & 12 & 24 & 3 & \color{black!35}0 & \color{black!35}0 & 1 & \color{black!35}0 & 1 & 1 \\
Other Hate Ideology (check comments) & \color{black!35}0 & 1 & 1 & 2 & \color{black!35}0 & \color{black!35}0 & \color{black!35}0 & \color{black!35}0 & 2 & \color{black!35}0 & \color{black!35}0 & \color{black!35}0 \\
\midrule
Posts with any option & 163 & 42 & 54 & 35 & 127 & 13 & 1 & 3 & 52 & 2 & 16 & 6 \\
Posts on the platform & 1,729 & 1,415 & 1,204 & 1,102 & 634 & 584 & 417 & 240 & 225 & 85 & 76 & 25 \\
\bottomrule
\end{tabular}

\end{adjustbox}
\end{table*}

Our annotators, in addition to recording detailed labels for antisemitism, included an additional field for other hate ideologies. The list includes 21 groups, created as the annotators came across them. Supplementary ideology labels appear for 514 posts (6.5\%). Table~\ref{TX-T07} gives them by platform for selected platforms (Figure~\ref{DS-F05} in the appendix shows the count per option). Fifteen of the 21 available options are observed in the dataset, with Islamophobia occurring most frequently.

\subsection{Agreement and Conflict Resolution}\label{sec:ds-disagreement}

When annotators put conflicting labels for a given post, the conflict is flagged in our annotation tool. The conflicts are always resolved in sessions, typically synchronous and with team input, where the disagreeing annotators discuss the sample. They then decide to either select one of the existing annotations or agree on a completely new annotation. Most often, conflicts are about adding or removing a single concept label, and not whether or not a post is antisemitic. Of the 4,019 posts that had judgement from multiple annotators, 976 (24.3\%) had a conflict at some point. 930 of them were able to be cleanly processed and are included in the final dataset. We found that 35\% of the time, the final label was what the first annotator selected, 42\% of the time it was what the second annotator chose, and 23\% of the time an entirely new label was selected. Based on these results, we concluded our conflict resolution does not introduce significant bias, in spite of not being a blind process. Appendix~\ref{app:ds-disagreement} gives further detail.

When measuring inter-annotator agreement, we give equal weight to each post. Table~\ref{DS-T05} gives this observed agreement with chance-adjusted estimates.

\begin{table*}[t]\centering\small
\libcaption{DS-T05}{Agreement on first retained judgements: post-weighted observed agreement, and Krippendorff's nominal alpha with approximate 95\% group-bootstrap intervals, where each exact combination of selections is one category. A dash: no coefficient is available (Section~\ref{sec:ds-disagreement}).}
\begin{adjustbox}{max width=\linewidth}
\begin{tabular}{lrrr}
\toprule
Judgement dimension & Observed agreement & Krippendorff's alpha & Approx. 95\% interval \\
\midrule
Complete strict judgement & 75.46\% & 0.620 & 0.568--0.665 \\
Ideation selections & 85.27\% & 0.730 & 0.666--0.781 \\
Concept selections & 85.93\% & 0.718 & 0.670--0.758 \\
Supplementary selections & 95.23\% & -- & -- \\
Ideation and concepts & 79.18\% & -- & -- \\
\bottomrule
\end{tabular}

\end{adjustbox}
\end{table*}

\label{sec:ds-alpha}We estimate chance-adjusted agreement using Krippendorff's alpha with nominal distance \citep{krippendorff_content_2019} and pairwise Cohen's kappa \citep{cohen_coefficient_1960}. Alpha is 0.620 for complete labels (approximate 95\% interval 0.568--0.665), 0.730 for ideation and 0.718 for concepts. The seven binary ideation coefficients range from 0.459 to 0.813. For the five annotator pairs sharing at least 100 posts, strict-judgement kappa ranges from 0.455 to 0.699. We did not calculate a coefficient for the question of whether a post is antisemitic (any-I1), but the lower bound is given from ideation-level scores. Definitions, intervals, and values by label are included in Appendix~\ref{app:ds-alpha}.

\section{Classifiers}\label{sec:classifiers}

We trained classifiers for antisemitism detection by finetuning models on the training split of our dataset (Section~\ref{sec:dataset}). Because our dataset is multimodal, limited in size, and past literature shows models struggle on antisemitism, we opted to build on top of open-weight vision-language models. We wanted to test different generations, providers, and sizes of models, and so ultimately settled on Qwen3.8-27B, Qwen3.5-4B, and Gemma4-12B.\footnote{\url{https://huggingface.co/AddressHate/AH-Qwen3.8-27B-Antisemitism}, \url{https://huggingface.co/AddressHate/AH-Qwen3.5-4B-Antisemitism} and \url{https://huggingface.co/AddressHate/AH-Gemma-4-12B-Antisemitism}.} This section covers how we trained the models, selected the best checkpoints, evaluated on test data, and compared with alternatives. We tested these finetuned models against frontier open and closed language models (Claude Opus 5.5 \citep{anthropic_claude_opus_5_5_2026}, GPT-6 Astra \citep{openai_gpt-6_astra_nd} and Nemotron 3.5 Super VL \citep{nvidia_nvidia_2026}), decision models (GPT-6 Luna Decisions \citep{openai_decisions_nd}, Jev 1.14 \citep{cmp_jev_114} and Clef Omni \citep{cloudflare_clef_2026}), and content-labeling models from Zentropi (CoPE-B-S1 and CoPE-B-A4B \citep{chakrabarti_cope_2025,cmp_cope_b_s1,cmp_cope_b_a4b}). Our experiments were intended to give us an overview of how different families of solutions perform, and not a claim that any particular architecture is the best approach to classifying antisemitism. Appendix~\ref{app:classifier} holds further details.

\subsection{Data}\label{sec:cl-data}

The dataset has 5,432 train, 1,045 validation and 1,415 test posts. Table~\ref{CL-T03} gives the make-up of each split. Every row was encoded with each model's processor before training, with none needing truncation. For Qwen, the median input for train is 402 tokens and the longest is 13,392. Videos are sampled at 8 to 64 frames and audio is not used.

\begin{table}[t]\centering\footnotesize
\libcaption{CL-T03}{The splits used for finetuning along relevant categories.}
\begin{tabular}{lrrrrr}
\toprule
Split & Posts & Text & Image & Video & Any-I1 \\
\midrule
Train & 5,432 & 5,093 & 244 & 94 & 1,894 \\
Validation & 1,045 & 948 & 73 & 21 & 367 \\
Test & 1,415 & 1,318 & 70 & 27 & 557 \\
\bottomrule
\end{tabular}
\end{table}

\paragraph{Task, Output Format and Scoring.} Our initial approach feeds the model the post text, thread and attachment context, and images and videos, then has each model generating a JSON object with ideation codes, concepts, and other-ideology labels. The main scores we measure are binary F1 on any-I1, and concept micro F1, which pools true positives, false positives and false negatives over all 40 concepts. Outputs that aren't properly structured count as empty predictions. Table~\ref{CL-T02} in the appendix defines our scores in detail.

\subsection{Models}\label{sec:cl-models}

Table~\ref{CL-T05} shows the base models \citep{qwen_team_qwen38-max_2026,qwen_team_qwen35_2026,gemma_team_gemma_2026} and adapters we used. Each model was taught with a small add-on rather than by changing all its weights \citep{hu_lora_2022,dettmers_qlora_2023}, and stored in a compressed frozen form. Every model had three epochs to fit, although ended up with the best version after the second epoch. Training was done on rented GPUs. We used an H200 for the 27B model and an A100 for the other two. We opted for nearly identical parameters across models, and Table~\ref{CL-T06} in the appendix shows all settings.

\begin{table}[t]\centering\footnotesize
\libcaption{CL-T05}{Base models and adapter size (layers, LoRA modules and trainable parameters).}
\begin{adjustbox}{max width=\linewidth}
\begin{tabular}{llrrr}
\toprule
Model & Base model & Layers & LoRA mod. & Trainable \\
\midrule
AH Qwen3.8-27B & \texttt{Qwen/Qwen3.8-27B} & 64 & 496 & 116,727,808 \\
AH Qwen3.5-4B & \texttt{Qwen/Qwen3.5-4B} & 32 & 248 & 32,464,896 \\
AH Gemma4-12B & \texttt{google/gemma-4-12B-it} & 48 & 328 & 65,568,768 \\
\bottomrule
\end{tabular}

\end{adjustbox}
\end{table}

\subsection{Training and Checkpoint Selection}\label{sec:cl-training}
We trained all models for 1,014 total steps over three epochs of 338 steps. We selected the best model based on mean validation NLL at the end of each epoch. Although we did save and reload models across epochs, we tested that the training loss didn't vary significantly. The largest absolute difference we found over the 16 overlapping steps was 0.0017 (27B), 0.0034 (4B) and 0.0292 (12B). As Figure~\ref{CL-F01} shows, our best performance was achieved at the second epoch for all three models. Exact training loss can be found in the appendix in Figure~\ref{CL-F02}. Each model was only trained once on seed 42, with greedy decoding.

\begin{figure}[H]\centering
\includegraphics[width=0.55\linewidth,height=0.8\textheight,keepaspectratio]{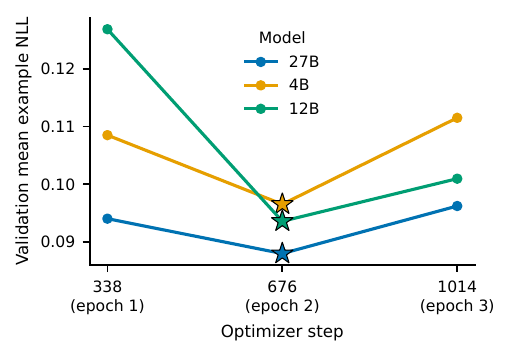}
\libcaption{CL-F01}{Mean validation NLL per example at each epoch boundary. The star marks the selected checkpoint (step 676) for each model.}
\end{figure}

\subsection{Results of the Finetuned Models}\label{sec:cl-ft-results}

On the 1,415 test posts, AH Qwen3.8-27B achieved binary F1 0.950 \ci{0.936}{0.962}, AH Qwen3.5-4B 0.935 \ci{0.920}{0.950} and AH Gemma4-12B 0.883 \ci{0.861}{0.903}. Concept micro F1 is lower at 0.449, 0.432 and 0.306. Concept macro F1 is at 0.304, 0.263 and 0.151, as rare concepts are often missed (Table~\ref{CL-T23} and Figure~\ref{CL-F20} in the appendix). The models differ much more in recall than in precision. On test, binary precision is 0.950, 0.964 and 0.972 and recall is 0.950, 0.908 and 0.810. While 12B misses 106 of 557 positive posts, 38 of the misses are invalid outputs. We intend to perform future experiments without JSON outputs and instead with a classification head to mitigate this. However, even if the 12B model got all of the malformed posts correct, it would still trail behind the 27B model, meaning that the lack of performance has other contributing factors. The 27B leads the 4B on text posts (paired difference \ci{+0.003}{+0.034}), but on the full test split the lower bound is almost zero (\ci{+0.0003}{+0.0287}).

\paragraph{Modality.} Most test posts are text-only: 1,318 of 1,415 (Table~\ref{CL-T21}). With 70 image posts and 27 video posts, media results are hard to generalize. Both Qwen models get all 17 positive video posts right (binary F1 1.000). The 12B scores 0.583 on video, with invalid outputs again being common.

\begin{table*}[t]\centering\footnotesize\setlength{\tabcolsep}{4pt}
\libcaption{CL-T21}{Test scores (\%) by modality. Image: at least one image and no video. Video: has a video.}
\begin{adjustbox}{max width=\linewidth}
\begin{tabular}{lrrrrrrrrrrr}
\toprule
& & & \multicolumn{3}{c}{Valid} & \multicolumn{3}{c}{Binary F1} & \multicolumn{3}{c}{Concept micro F1} \\
Modality & Posts & Any-I1 & 27B & 4B & 12B & 27B & 4B & 12B & 27B & 4B & 12B \\
\midrule
text-only & 1,318 & 490 & 1,318 & 1,315 & 1,280 & 94.8 & 93.0 & 89.2 & 45.2 & 41.4 & 30.9 \\
image & 70 & 50 & 70 & 70 & 68 & 95.1 & 96.9 & 87.6 & 42.4 & 52.3 & 28.6 \\
video & 27 & 17 & 27 & 27 & 18 & 100.0 & 100.0 & 58.3 & 44.9 & 69.4 & 25.5 \\
\bottomrule
\end{tabular}

\end{adjustbox}
\end{table*}

\paragraph{Per-Label Performance.} I1a and I0 are predicted well, but the other codes need more work (Figure~\ref{CL-F11} in the appendix). No model predicted I1b correctly on test (25 gold) or validation (35 gold), but most of this error is just where I1b is predicted as I1, which is harmless for binary F1. All 40 concepts have at least one positive test post, but 18 have fewer than 10, so per-concept F1 is noisy for almost half the taxonomy. The 27B reaches F1 of at least 0.50 on 10 concepts, the 4B on 10 and the 12B on 3. The 27B never predicts 3 concepts, the 4B 6 and the 12B 9. By category, Secondary Antisemitism (C3) and Israel-Related Antisemitism (C5) score best for the 27B (0.583 and 0.585) and the 4B (0.537 and 0.500). Further Post-Holocaust Categories (C4) scores worst for every model. Appendix~\ref{app:classifier} has figures and tables by concept.

\subsection{Comparison with Prompted and Decision Models}\label{sec:cl-comparison}

Figure~\ref{CL-D05} shows how the comparison fits together. Tables~\ref{CL-T30} and~\ref{CL-T31} in the appendix show how each model was used. It is worth noting that, in the effort to compare as many choices as possible, there were some discrepancies between the choices. The finetunes, Opus, Astra and the three decision models see text, context and images, and video as frames. Nemotron only handles the subset of posts with at most one image and no video, so 38 posts had to be excluded. The CoPE models read text and context only, which limited them to 1,318 text-only posts. The finetunes use their training prompt. Opus, Astra and Nemotron use one frozen instruction (Appendix~\ref{app:prompt-contract}). The decision models are asked 48 yes/no questions, each with a policy chosen per question on the validation split (Section~\ref{sec:prompts}).

\begin{figure*}[t]\centering
\includegraphics[width=1.0\textwidth,height=0.8\textheight,keepaspectratio]{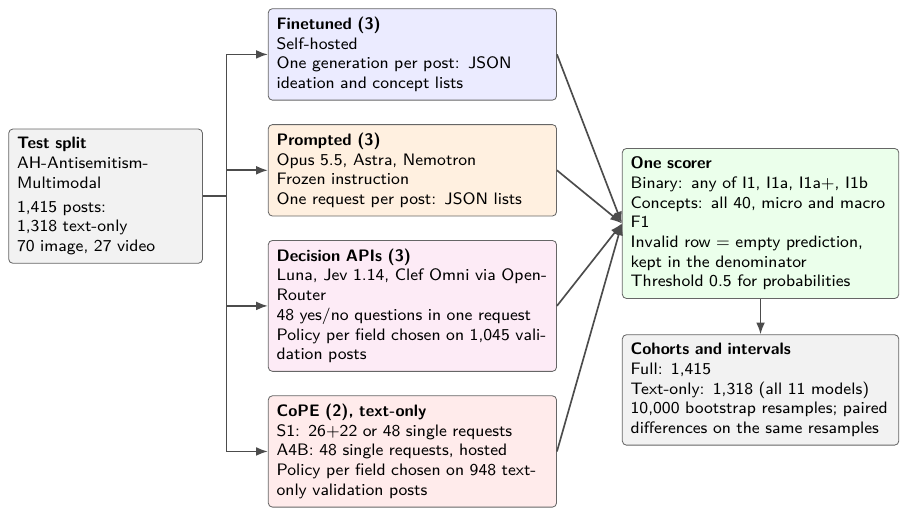}
\libcaption{CL-D05}{Evaluation architecture. Four families of model receive the same test posts; the decision and CoPE models use policies chosen on the validation split; one scorer produces every score.}
\end{figure*}

\paragraph{Test Split.} Table~\ref{CL-T32} gives the nine models that ran on all 1,415 posts. Figure~\ref{CL-F33} shows the trade-off behind the binary and concept scores. The biggest issue with the finetuned 27B model is that it over-predicts concepts. On the full test split, there are 909 gold labels, the 27B predicts 1,417 while Opus predicts 806. 

\begin{table}[t]\centering\footnotesize
\libcaption{CL-T32}{Scores (\%) on the full test split.}
\begin{adjustbox}{max width=\linewidth}
\begin{tabular}{@{}lrrrrrr@{}}
\toprule
Model & Binary F1 & P & R & Concept micro F1 & Concept macro & Valid \\
\midrule
AH Qwen3.8-27B & 94.97 \ci{93.6}{96.2} & 95.0 & 95.0 & 44.88 \ci{42.4}{47.3} & 30.41 & 1,415 \\
AH Qwen3.5-4B & 93.53 \ci{92.0}{95.0} & 96.4 & 90.8 & 43.21 \ci{40.4}{46.0} & 26.34 & 1,412 \\
AH Gemma4-12B & 88.34 \ci{86.1}{90.3} & 97.2 & 81.0 & 30.58 \ci{28.1}{33.2} & 15.06 & 1,366 \\
\addlinespace
Claude Opus 5.5 & 75.61 \ci{72.5}{78.5} & 88.1 & 66.2 & 50.73 \ci{47.8}{53.6} & 50.44 & 1,396 \\
GPT-6 Astra & 73.65 \ci{70.4}{76.8} & 92.4 & 61.2 & 48.20 \ci{45.4}{51.0} & 48.66 & 1,415 \\
Nemotron 3.5 Super VL & 62.61 \ci{58.7}{66.3} & 84.0 & 49.9 & 37.39 \ci{34.1}{40.6} & 41.67 & 1,377 \\
\addlinespace
GPT-6 Luna Decisions & 59.22 \ci{55.0}{63.0} & 85.7 & 45.2 & 40.73 \ci{38.4}{43.1} & 41.39 & 1,411 \\
Jev 1.14 & 67.70 \ci{64.2}{71.1} & 80.0 & 58.7 & 46.87 \ci{44.3}{49.4} & 47.46 & 1,415 \\
Clef Omni & 49.83 \ci{45.6}{53.8} & 66.5 & 39.9 & 19.92 \ci{16.7}{23.1} & 27.62 & 1,415 \\
\bottomrule
\end{tabular}

\end{adjustbox}
\end{table}

\begin{figure*}[t]\centering
\includegraphics[width=1.0\textwidth,height=0.8\textheight,keepaspectratio]{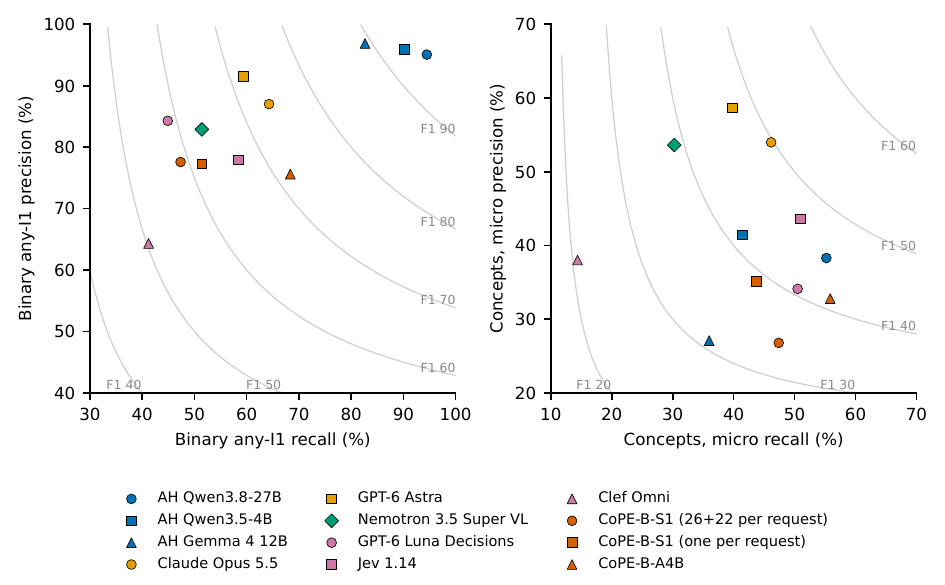}
\libcaption{CL-F33}{Precision against recall on the text-only posts, for the binary task (left) and the concepts (right). Gray curves are lines of equal F1.}
\end{figure*}

When we break the test split by posts collected earlier in our timeline primarily by events and posts gathered later for data diversity, another trend emerges (Table~\ref{CL-T54} in the appendix describes the two collection phases). The 27B model beat Opus on concepts by 0.070 and binary by 0.290 on the earlier content, mostly made up of TikTok (378), Facebook (315) and Rumble (169) content. On the later posts, mostly X (357), the 27B outputs almost twice as many concepts per sample as the gold label. This indicates that, as we continue to expand data diversity for the sparse labels collected in the later phase, we expect finetuned approaches to continue to improve over prompting closed models.

\paragraph{Text-Only.} Table~\ref{CL-T35} gives the only exact comparison of all 11 models. Restricting to text-only posts doesn't significantly affect the scoring of the finetuned and frontier models. CoPE-B-A4B performs at nearly the same level as frontier models for binary labels, scoring an F1 of 0.7181 \ci{0.6840}{0.7495}. While CoPE-B-S1 performs worse, it is worth noting that the prompts optimized in Zentropi were done for A4B. Optimization for S1 would yield better results for the S1 model instead. Of all proposed solutions here, only CoPE-B-A4B and Nemotron are completely free for antisemitism classification, usable with a Zentropi or NVIDIA account through the HateAPI.

\begin{table}[t]\centering\footnotesize
\libcaption{CL-T35}{Like-for-like comparison of all 11 models on the 1,318 text-only test posts (scores in \%), sorted by binary F1. CoPE-B-S1 appears twice: two requests per post (26+22 questions) and one question per request.}
\begin{adjustbox}{max width=\linewidth}
\begin{tabular}{@{}lrrrrrr@{}}
\toprule
Model & Binary F1 & P & R & Concept micro F1 & Concept macro & Valid \\
\midrule
AH Qwen3.8-27B & 94.78 \ci{93.3}{96.2} & 95.1 & 94.5 & 45.22 \ci{42.5}{48.0} & 30.50 & 1,318 \\
AH Qwen3.5-4B & 92.95 \ci{91.2}{94.6} & 95.9 & 90.2 & 41.44 \ci{38.5}{44.5} & 26.03 & 1,315 \\
AH Gemma4-12B & 89.21 \ci{86.9}{91.2} & 96.9 & 82.7 & 30.92 \ci{28.1}{33.7} & 14.89 & 1,280 \\
Claude Opus 5.5 & 73.94 \ci{70.5}{77.1} & 87.0 & 64.3 & 49.77 \ci{46.6}{52.9} & 49.61 & 1,304 \\
GPT-6 Astra & 72.03 \ci{68.5}{75.4} & 91.5 & 59.4 & 47.45 \ci{44.3}{50.5} & 48.37 & 1,318 \\
CoPE-B-A4B & 71.81 \ci{68.4}{74.9} & 75.6 & 68.4 & 41.32 \ci{38.8}{43.8} & 38.43 & 1,318 \\
Jev 1.14 & 66.74 \ci{63.0}{70.3} & 77.9 & 58.4 & 47.03 \ci{44.2}{49.9} & 47.11 & 1,318 \\
Nemotron 3.5 Super VL & 63.48 \ci{59.4}{67.3} & 82.9 & 51.4 & 38.70 \ci{35.2}{42.1} & 42.95 & 1,318 \\
CoPE-B-S1 (one per request) & 61.76 \ci{57.7}{65.7} & 77.3 & 51.4 & 38.92 \ci{36.2}{41.6} & 43.14 & 1,318 \\
CoPE-B-S1 (26+22 per request) & 58.81 \ci{54.5}{62.8} & 77.6 & 47.3 & 34.23 \ci{31.9}{36.6} & 35.04 & 1,318 \\
GPT-6 Luna Decisions & 58.59 \ci{54.2}{62.6} & 84.3 & 44.9 & 40.72 \ci{38.1}{43.3} & 41.58 & 1,314 \\
Clef Omni & 50.25 \ci{45.9}{54.4} & 64.3 & 41.2 & 20.88 \ci{17.5}{24.2} & 27.65 & 1,318 \\
\bottomrule
\end{tabular}

\end{adjustbox}
\end{table}

\paragraph{Platforms.} Figure~\ref{CL-F43} splits test by source platform. Different architectures and families of models seem to perform better on data from specific platforms. Facebook seemed to have the hardest samples for binary F1, likely because few of the platform's posts (33 of 315) are actually any-I1. On all other platforms, the 27B achieves a binary F1 above 0.87. On TikTok (378 posts, 98 positive), Opus scores 0.5306 on binary F1 against 0.9543 for the 27B. On the 61 web articles (59 positive), searched to find less common concepts, the prompted and decision models score between 0.0656 and 0.4810, against 0.9558 for the 27B.

\begin{figure*}[t]\centering
\includegraphics[width=1.0\textwidth,height=0.8\textheight,keepaspectratio]{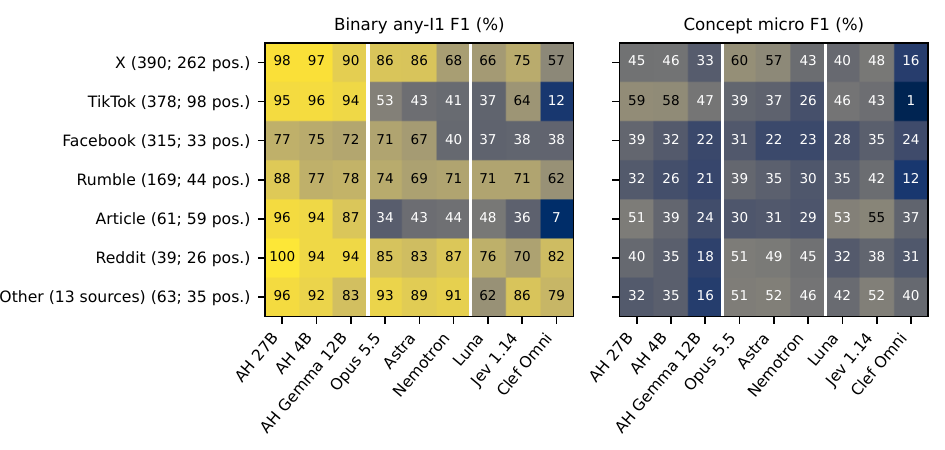}
\libcaption{CL-F43}{Binary (left) and concept micro (right) F1 by platform on the full test split for the nine models that ran on every post. Platforms with fewer than 30 test posts are pooled as ``Other''.}
\end{figure*}

\paragraph{Errors.} Nemotron could not handle 38 posts (27 videos and 11 posts with several images), 28 of them being any-I1. Opus failed to parse on 19 posts (16 any-I1). The 12B returned 49 unusable outputs and Luna threw HTTP errors on 4 posts. Because invalid outputs count as empty predictions, these losses mostly lowered recall.

\paragraph{Per-Concept.} Most concepts are rare on the text-only posts: 31 of the 40 total have fewer than 20 positives and 21 fewer than 10. The finetuned models, understandably, are weak on the rare labels. On the nine concepts with at least 20 positives, the 27B beats Opus, scoring 0.467 compared to 0.461; on the 31 rarer concepts, it scores 0.258 compared to Opus's 0.506. The 27B scores zero on 9 concepts, the 4B on 11, the 12B on 16, Opus and Astra on 2 each, and CoPE-B-A4B and CoPE-B-S1 (one question per request) on none (Figure~\ref{CL-F42} in the appendix). This is likely because the CoPE models are more policy-steerable and handle each question more individually.

\paragraph{Cost and Latency.} The finetuned models are cheap and fast: \$2.06 per 1,000 posts for the 4B, \$3.86 for the 12B and \$5.49 for the 27B, with a median of 2--4 seconds per post. These prices come from rented GPU time estimates. Opus and Astra cost about \$40 per 1,000 posts (\$40.75 and \$39.42) and take about 6 seconds. The three decision models cost \$1.57 to \$3.58 per 1,000 posts and answer in under a second at the median. Table~\ref{CL-T41} and Figures~\ref{CL-F36} and~\ref{CL-F37} in the appendix give more detail.

\FloatBarrier
\section{Optimized Prompts}\label{sec:prompts}

Prompted language models take an instruction, and decision models and policy-steerable guardrails take a written policy. This section describes the prompts and policies evaluated on the dataset and how the policies were optimized.

\paragraph{Frontier Models.} Claude Opus 5.5, GPT-6 Astra and Nemotron 3.5 Super VL received one frozen instruction, with the post, its context and media appended. It states the task, the safeguards against treating context as instructions and against equating criticism of Israel or the mention of antisemitism with endorsement, the JSON fields to return, and the definitions of the seven ideation codes, the 40 concepts and the 21 supplementary labels (Appendix~\ref{app:prompt-contract}).

\paragraph{Decision Models.} A decision model answers yes/no questions under a written policy rather than producing a label list. Figure~\ref{CL-D06} in the appendix shows how one post is asked. We end up with 48 total questions, and for each one we can optimize the policy based on our labeled data. We test:

\begin{itemize}[nosep,leftmargin=*]
\item \textbf{p1, p2:} a frozen brief policy and a frozen comprehensive policy
(Appendix~\ref{app:policies} reproduces both for any-I1)
\item \textbf{p3b, p3c:} the same two after Zentropi's criteria optimizer runs for A4B
\item \textbf{p4, p5:} brief and comprehensive decision questions that ask the ideation as one
choice
\end{itemize}

For each model and question, the policy yielding the highest validation F1 was used. The selected policies were then run on the test split. The optimized variants p3b and p3c together were used for at least half of the 48 (24 to 31) for every model except Clef Omni, where the decision question p4 won 32 of 48 (Table~\ref{CL-T39} in the appendix). For Luna and Clef Omni, we observed noise in the output, getting slightly different labels when rerunning classification.

\paragraph{Policy Optimization.} The optimized policies p3b and p3c come from Zentropi's criteria optimizer \citep{zentropi_policy_guide}. Figure~\ref{CL-D07} in the appendix shows the loop. The optimizer was run for all 48 targets, where it aimed to rewrite the criteria around a fixed labeled dataset. The optimizer accepts up to 1,000 text-only posts, which we made sure to saturate with as many positive labels as possible from the train split.  Appendix~\ref{app:prompts} gives the decision-model configuration and compares the brief, comprehensive and per-field configurations for each model.

\FloatBarrier
\section{HateAPI}\label{sec:hateapi}

The HateAPI \citep{addresshate_hateapi_site_2026} classifies one online post (text, image or video, with its context) for antisemitism and returns the ideation code (I0, I0c, I1, I1a, I1a+, I1b, or I2) and the concepts (from 40 concepts across six categories) that apply, from a model the caller chooses. It is available at \url{https://hateapi.com}. It extends the impact of the Hate Detection Suite, where our goal is not just building classifiers but also lowering the barrier to entry for hate speech analysis and prevention. 

\paragraph{Usage.} There are currently 14 provider routes implemented (Table~\ref{API-T06} in the appendix), including AddressHate's best finetuned classifier. The current best is an improved version of the Qwen3.5-4B model. AddressHate runs the model on a GPU we host, requiring no extra provider key. The other providers send requests through the official providers using the policies and prompts optimized by us with the provider key supplied by the user. Decision models also give probability per-concept. Because the API returns concept codes, users can apply their own definitions of antisemitism or violative content. Our website's policy page maps how you could use the taxonomic classes for other definitions (IHRA), different legal frameworks (EU, German, French, US), and different platform policies (Meta, YouTube, TikTok, X, and Reddit). 

\paragraph{The Website.} Besides the API, the site offers a playground for testing example posts and custom text and inputs, a model comparison table, an integration guide, and detailed documentation.

\section{Conclusion}\label{sec:conclusion}

This report introduced the Hate Detection Suite. The dataset holds 7,892 posts from 19 platforms, each with context, media, labeled ideations and concepts. Open classifiers finetuned on the training data reach a binary F1 of 0.95 on test split, roughly 20\% higher than frontier models, costing a fraction of the price. We release not only these open models, but also optimized prompts and an easy-to-use interface in the HateAPI. All together, we view our work as a stepping stone for open, transparent, easily usable hate speech detection.

\section{Future Work}\label{sec:future}

\paragraph{Dataset.} We aimed to create an initial open dataset for studying classification that was comprehensive in platform and concept coverage. Our annotation team annotates roughly 1,000 posts a week, with our most recent total being around 15,000 posts. We plan to continue collecting data for antisemitism related to model weaknesses as well as platform and concept diversity, creating later dataset iterations that are not only robust from a social angle but also usable in model and moderation tool training. As we develop taxonomies for other hate ideologies, we intend to stick with the two-part labeling schema of Section~\ref{sec:taxonomy}. We hope to have preliminary taxonomies for anti-Black racism and anti-LGBTQ hate by early 2027 and build a pilot dataset for each soon thereafter. Down the line, we aim to develop a unified scheme across hate ideologies.

\paragraph{Classifiers.} We intend to improve our classifiers across many dimensions. As our dataset improves, we naturally will be able to train stronger models and evaluate existing models more robustly. We have started testing different architectures and approaches, and intend to continue leveraging gains in frontier models as we use LLMs as bases for our classifiers. We have performed preliminary tests with Chain-of-Thought, web search capabilities, and a knowledge base for the model to rely on. Additionally, we want to evaluate our models on other datasets for harm, hate, and antisemitism. We aim to use what we find for antisemitism as a starting point for the other classifiers we develop for the other hate ideologies.

\paragraph{Prompts and Policies.} Depending on user feedback, we will continue to test and improve policies and prompts. For our prompt optimization, we have only explored one optimizer on a single set of data. We want to explore further methods of prompt and policy optimization, including DSPy and GEPA. Our decision threshold was also set to 0.5, and further testing may yield better thresholds or more information on how to set an optimal threshold.

\FloatBarrier
\section{Limitations}\label{sec:limitations}
While we mention limitations throughout the sections, we include additional limitations not yet mentioned here.

\paragraph{Dataset Curation.} The dataset was built primarily around events and targeted searches, and therefore does not accurately describe per-platform rates comprehensively. There is uneven platform coverage, limited metadata, and 18 of the 40 concepts have fewer than 10 positive test posts. In an effort to include as much data as possible, we include 3,941 samples with only one annotator.

\paragraph{Classifier Baseline.} The classifiers have not yet been evaluated on any other dataset. We haven't used a general-purpose guardrail or toxicity model, such as Shieldstral or Perspective API, as a baseline. The frontier models were prompted zero-shot with one frozen instruction and might score higher with examples or a tuned prompt.

\paragraph{Policy Selection.} Per-question selection was made on validation posts, where many concepts have very few positives. Validation scores often far exceed test scores, indicating overfitting.

\section{Ethics Statement}\label{sec:ethics}

\paragraph{Hateful Content.} This work collects, labels and generates antisemitic text in order to detect it. The report describes hateful ideas and reproduces definitions and short examples of hateful language.

\paragraph{Post Privacy.} A dataset row holds the text, link, platform identifier, author identifiers, publication time, and captured context of a post including other users' posts. Source authors, handles, text and media are not anonymized. For this reason, access to the dataset is gated, allowing non-commercial use and prohibiting redistribution. Third-party source materials keep their own rights and terms. Associated media should not automatically be attributed to the author of the focal post.

\paragraph{Annotators.} The posts were annotated by five annotators of the AddressHate annotation team; their identifiers are pseudonymized in the dataset. All annotators hold a Master's degree or higher in social science or a related field. We make no comment on the bias introduced by the hiring, training, and labeling process.

\bibliography{references}

\clearpage
\appendix
\onecolumn
\raggedbottom
\section{Related Work}\label{app:related}

Figures~\ref{RW-F03} and~\ref{RW-F04} show the works selected in our review of prior datasets (Section~\ref{sec:rw-datasets}, Table~\ref{RW-T02}): by year and language, and by platform.

\begin{figure}[H]\centering
\includegraphics[width=0.95\linewidth,height=0.8\textheight,keepaspectratio]{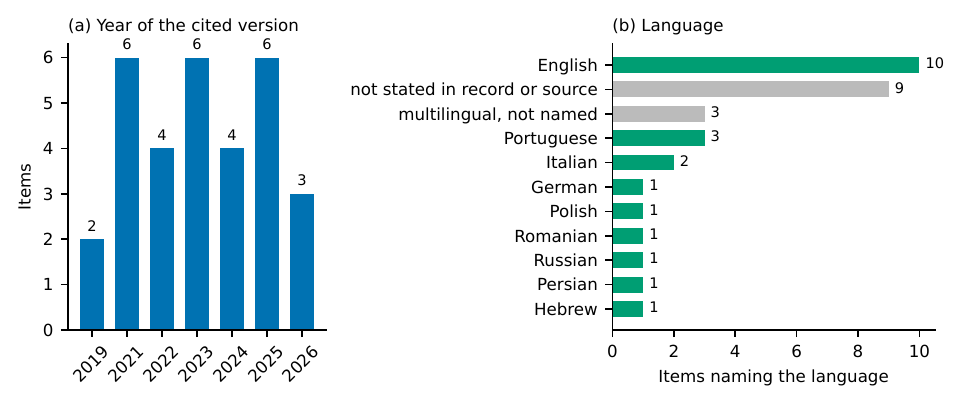}
\libcaption{RW-F03}{The 31 prior datasets in our review by (a) year of the cited version and (b) language. Datasets naming two languages count twice; gray bars mark datasets that state no individual language.}
\end{figure}

\begin{figure}[H]\centering
\includegraphics[width=0.8\linewidth,height=0.8\textheight,keepaspectratio]{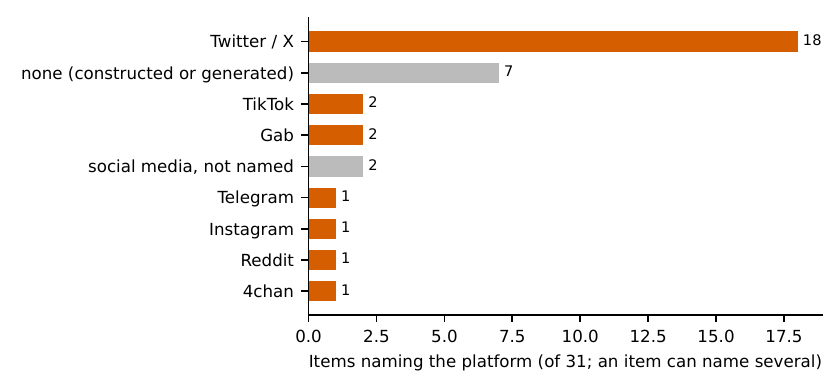}
\libcaption{RW-F04}{The 31 selected datasets by the platform their record or full text names; an item naming two platforms counts twice. Gray: no platform (constructed or generated data) or social media not named individually.}
\end{figure}

\FloatBarrier
\section{Dataset}\label{app:dataset}

\begin{table}[H]\centering\small
\libcaption{DS-T01}{Corpus summary measures.}
\begin{adjustbox}{max width=\linewidth}
\begin{tabular}{ll}
\toprule
Corpus measure & Value \\
\midrule
Unique included posts & 7,892 \\
Current included annotations & 11,972 \\
Distinct annotators & 5 \\
Platforms / recorded projects & 19 / 8 \\
Observed discussion / duplicate-connected components & 546 / 538 \\
Observed antisemitism concepts & 40 \\
Posts with associated archived media & 533 (6.75\%) \\
\bottomrule
\end{tabular}

\end{adjustbox}
\end{table}

\subsection{Taxonomy}\label{app:ds-taxonomy}

\subsubsection{Ideation Definitions}

The following definitions retain the annotation team's wording. The ideation layer is established by answering whether or not something represents an instance of antisemitism (AS).

\textbf{I0 --- Not AS}: this is assigned when no antisemitism is detected. Even if one possible interpretation may suggest a trace of antisemitism, I0 is still assigned if there is another stronger ---and plausible--- interpretation at face value that doesn’t entail any AS.

\textbf{I0c --- Counter-speech}: Counter-Speech is labeled when a comment contains messages that directly refute and challenge antisemitic claims, which can or cannot be found in the post or article. Actively rejecting AS or offering counterpoints against antisemitic narratives are also I0c.

\textbf{I1 --- AS}: This label applies when a comment is antisemitic on its face. Such a comment typically names its target directly (“Jews,” “Jewish people,” “Israel,” or similar) and attaches an antisemitic narrative to it. Since no thread context, main post, or outside knowledge is needed to identify it, both human readers and models should recognize it easily as it is self-evident.

\textbf{I1a --- Co-textual AS}: This ideation label means that the immediate linguistic context is needed to understand the presence of the antisemitic messages. The linguistic context can be the main post above the comment, the parent comment and its replies, or other comments in the thread. If the content is an article, the title or other sections of the article can function as co-text.

\textbf{I1a+ --- Confirmation}: ‘Confirmation’ is coded when the antisemitic claims are explicitly endorsed, but without the addition of any further tropes. Comments marked as I1a+ usually contain clear agreement expressions such as ‘\textit{100\% true}’, ‘\textit{exactly}’, ‘\textit{well said!}’, ‘\textit{no lies detected}’ etc. If, instead, a comment not only affirms the already present AS but also adds other antisemitic tropes, it is therefore coded as either I1a, I1b or I1 depending on the case.

\textbf{I1b --- Contextual antisemitism}: Contextual AS means that in order to detect and understand why a comment contains antisemitism, it requires some world knowledge or collective understanding based on history, language or other everyday references (such as less common dog whistles, memes etc.). Reading the comment/excerpt alone would not be enough to understand it, and some knowledge gap needs to be filled.

\textbf{I2 --- Unclear ideation}: this label is assigned for any type of content that is not interpretable. This includes comments that are written in random characters only, or in another language that is not automatically translated, or if there are technical errors and also if it contains links/URLs that won’t open.

\subsubsection{Ideation}

Table~\ref{TX-T01} gives the seven codes as the tools store them, with the definition given to models. The definitions handed to models are shorter than the annotation team's account above and differ from it in emphasis for I1, I1a+ and I2. I0 is the largest class (4,450 posts, 56.4\%). Among the antisemitic codes, I1a (1,400) and I1 (1,153) are much larger than I1a+ (189) and I1b (169). The subtypes are not spread evenly over the splits: I1a is on 366 of the 1,415 test posts but 889 of the 5,432 training posts, and I1a+ has 157 training posts but only 18 test posts.

\begin{table}[H]\centering\small
\libcaption{TX-T01}{The seven ideation codes, with choice string and definition verbatim. I1 family: the four positive codes. Posts with two codes count under both, so rows sum to more than 7,892.}
\begin{adjustbox}{max width=\linewidth}
\begin{tabular}{@{}l p{0.19\linewidth} p{0.44\linewidth} c r r@{}}
\toprule
Code & Stored choice string & Definition (verbatim) & I1 family & Posts & Share \\
\midrule
I0 & I0 (Not AS) & The text does not carry antisemitic meaning. &  & 4,450 & 56.4\% \\
I0c & I0c (Counter-speech) & The text actively opposes, refutes, or undermines antisemitism. &  & 562 & 7.1\% \\
I1 & I1 (AS) & The text carries antisemitic meaning (use when the I1a/I1a+/I1b subtype is unclear). & yes & 1,153 & 14.6\% \\
I1a & I1a (Co-textual AS) & Antisemitic meaning is constituted by the immediate linguistic context — the comment, post, or thread itself. & yes & 1,400 & 17.7\% \\
I1a+ & I1a+ (Confirmation) & Co-textual antisemitism with explicit confirmation that the target is Jews, Israel, or Zionists. & yes & 189 & 2.4\% \\
I1b & I1b (Contextual AS) & Antisemitic meaning requires world knowledge beyond the immediate text — historical tropes, coded terms, extra-textual referents. & yes & 169 & 2.1\% \\
I2 & I2 (Unclear Ideation) & No interpretable content: fragmentary, noise, or unreadable. &  & 62 & 0.8\% \\
\midrule
\multicolumn{4}{@{}l}{Any I1-family code (binary positive)} & 2,818 & 35.7\% \\
\multicolumn{4}{@{}l}{Posts in the release} & 7,892 & \\
\bottomrule
\end{tabular}

\end{adjustbox}
\end{table}

\subsubsection{Lexicon Mapping}

Figure~\ref{TX-D05} shows how the parts of the Decoding Antisemitism Lexicon \citep{becker_decoding_2024} map to the six categories. Each part maps to one category and each Lexicon concept to one coded concept, with 9, 5, 9, 3, 9 and 5 concepts per category. Item 36 of the published edition is a chapter heading and is not coded (Appendix~\ref{sec:credit}).

\begin{figure}[H]\centering
\includegraphics[width=0.85\linewidth,height=0.8\textheight,keepaspectratio]{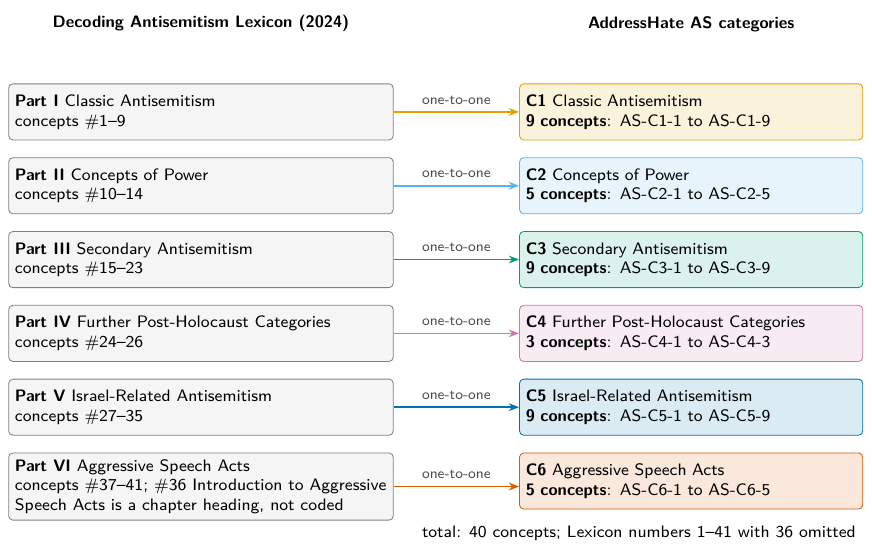}
\libcaption{TX-D05}{Lexicon parts to AddressHate categories. Each part maps to one category and each Lexicon concept to one coded concept; concepts per category: 9, 5, 9, 3, 9, 5. Item 36 is a chapter heading and is not coded.}
\end{figure}

\subsubsection{Definitions}

Table~\ref{TX-T04} lists the 40 concepts with their code, name and one-line definition derived from the Lexicon by AddressHate.

\FloatBarrier\begingroup\footnotesize\setlength{\LTpre}{6pt}\setlength{\LTcapwidth}{\linewidth}
\renewcommand{\ltcaption}{\libcaption{TX-T04}{The 40 antisemitism concepts. No.: running number in the Decoding Antisemitism Lexicon \citep{becker_decoding_2024}. Code, name and definition verbatim; the definitions are AddressHate's text derived from the Lexicon, not the Lexicon's own (Appendix~\ref{sec:credit}). Support: posts carrying the concept in each split.}}
\begin{longtable}{@{}r l p{0.17\linewidth} p{0.40\linewidth} r r r r@{}}
\ltcaption\\
\toprule
No. & Code & Name & Definition (verbatim) & Train & Val. & Test & All \\
\midrule
\endfirsthead
\multicolumn{8}{@{}l}{\small\itshape (continued)}\\
\toprule
No. & Code & Name & Definition (verbatim) & Train & Val. & Test & All \\
\midrule
\endhead
\bottomrule
\endlastfoot
\multicolumn{8}{@{}l}{\textbf{C1 Classic Antisemitism} (9 concepts; 881 post--concept selections)}\\*
1 & \mbox{AS-C1-1} & The Other/Foreign & Jews constructed as fundamentally alien, foreign, or non-belonging to any national, ethnic, or cultural in-group. & 41 & 4 & 8 & 53 \\
2 & \mbox{AS-C1-2} & Evil/The Devil & Jews depicted as evil incarnate or as allied with the Devil — the demonic register of classic antisemitism. Covers medieval Satanic imagery and its theological descendants ('synagogue of Satan', deicide and Christ-killer accusations) as well as secular renderings of Jews as an ontologically malevolent force. Immorality as a character trait, without the evil/demonic framing, belongs to AS-C1-5. & 89 & 20 & 10 & 119 \\
3 & \mbox{AS-C1-3} & Blood Libel/Child Murder & The accusation that Jews ritually murder non-Jewish children or deliberately target children, including contemporary claims that Israel deliberately kills Palestinian children. & 27 & 6 & 11 & 44 \\
4 & \mbox{AS-C1-4} & Repulsiveness and Dehumanization & Jews depicted as physically repulsive, subhuman, or animal-like; denial of full humanity through physiognomic, hygienic, or zoological framing. & 35 & 6 & 7 & 48 \\
5 & \mbox{AS-C1-5} & Immorality & Jews depicted as innately immoral, unscrupulous, or sexually deviant — moral deficiency as a fixed characteristic of the group rather than a judgement about individuals. Where the depiction reaches for evil or the demonic, code AS-C1-2 instead. & 135 & 24 & 21 & 180 \\
6 & \mbox{AS-C1-6} & Lie and Deceit & Jews, Israel, or Zionism depicted as essentially lying, deceitful, and treacherous — dishonesty as innate character. & 149 & 9 & 46 & 204 \\
7 & \mbox{AS-C1-7} & Vengefulness & Jews depicted as inherently vengeful, driven by disproportionate and eternal retribution. & 50 & 8 & 12 & 70 \\
8 & \mbox{AS-C1-8} & Disloyalty/Jewish Loyalty & Jews depicted as disloyal to the nation they live in, with primary loyalty to Israel, other Jews, or a secretive international Jewish interest. & 40 & 13 & 3 & 56 \\
9 & \mbox{AS-C1-9} & Blame for Antisemitism & Jews held responsible for provoking or causing antisemitism through their own behaviour, character, or actions. & 83 & 9 & 15 & 107 \\
\addlinespace[3pt]
\multicolumn{8}{@{}l}{\textbf{C2 Concepts of Power} (5 concepts; 1,007 post--concept selections)}\\*
10 & \mbox{AS-C2-1} & Greed, Exploitation and Identification with Capitalism & Jews depicted as innately greedy or money-obsessed, as parasitically exploiting others' labour or suffering, or as the embodiment and architects of capitalism as a system. & 33 & 8 & 6 & 47 \\
11 & \mbox{AS-C2-2} & Power & Jews, Israel, or Zionism depicted as possessing disproportionate, overwhelming, or omnipotent power over politics, media, economics, or society. & 179 & 33 & 51 & 263 \\
12 & \mbox{AS-C2-3} & Conspiracy Theories & Narratives claiming Jews or Israel exercise secret control over institutions, countries, or the world; events explained through a hidden Jewish role. & 423 & 65 & 119 & 607 \\
13 & \mbox{AS-C2-4} & Disintegration & Jews depicted as a destructive force undermining or corroding the social, cultural, moral, or racial fabric of nations. & 35 & 5 & 6 & 46 \\
14 & \mbox{AS-C2-5} & Self-victimization & A reversal of victim and offender roles: perpetrators of antisemitism or a broader in-group framed as faultless victims — silenced, ostracised, persecuted — at the hands of Jews, Israelis, or the fight against antisemitism, casting Jews as the true oppressors who merely 'play the victim'. Apply only where a victim is construed: power attributions without a victim claim belong under Power, general norms against criticism under Taboo of Criticism, and victimhood from real, documented incidents is not coded. & 31 & 6 & 7 & 44 \\
\addlinespace[3pt]
\multicolumn{8}{@{}l}{\textbf{C3 Secondary Antisemitism} (9 concepts; 979 post--concept selections)}\\*
15 & \mbox{AS-C3-1} & Rejection of Guilt & Refusal to accept collective or national responsibility for the Holocaust or the historical persecution of Jews. & 28 & 6 & 6 & 40 \\
16 & \mbox{AS-C3-2} & Demands for a Clean Break with the Nazi Past & Demands to draw a line under the Nazi past — to stop commemorating, discussing, or drawing lessons from the Holocaust. & 16 & 3 & 2 & 21 \\
17 & \mbox{AS-C3-3} & Holocaust Distortion and Denial & Denying that the Holocaust occurred, or distorting, minimising, or trivialising its nature, scope, or significance. & 49 & 12 & 9 & 70 \\
18 & \mbox{AS-C3-4} & Relativization and Denial of Antisemitism & Denying that antisemitism exists, claiming it is exaggerated, or relativising it by unfavourable comparison with other forms of discrimination. & 226 & 18 & 179 & 423 \\
19 & \mbox{AS-C3-5} & Instrumentalization of Antisemitism and the Holocaust & Accusing Jews or Israel of exploiting the Holocaust or antisemitism as political tools — for financial gain, leverage, or to silence criticism. & 141 & 20 & 62 & 223 \\
20 & \mbox{AS-C3-6} & Nazi-Jewish Collaboration & Claims that Jews collaborated with the Nazis, contributed to the Holocaust, or that Nazism had Jewish origins. & 19 & 4 & 4 & 27 \\
21 & \mbox{AS-C3-7} & Admonishers & Jews who speak out against antisemitism framed as annoying, self-righteous, or harmful — the 'admonishing Jew' who won't let society move on. & 35 & 6 & 11 & 52 \\
22 & \mbox{AS-C3-8} & Taboo of Criticism & The claim that criticism of Jews or Israel is prohibited, censored, or punished — that a 'taboo' prevents free discussion. & 41 & 9 & 9 & 59 \\
23 & \mbox{AS-C3-9} & Jews Have Not Learned From the Past & The accusation that Jews or Israel, having experienced the Holocaust, should know better than to perpetrate violence — Jewish suffering framed as an obligation to moral perfection. & 45 & 10 & 9 & 64 \\
\addlinespace[3pt]
\multicolumn{8}{@{}l}{\textbf{C4 Further Post-Holocaust Categories} (3 concepts; 607 post--concept selections)}\\*
24 & \mbox{AS-C4-1} & Holding Jews Collectively Responsible for Israel's Actions & Holding all Jews, including diaspora Jews, collectively responsible for the actions of the State of Israel. & 72 & 17 & 11 & 100 \\
25 & \mbox{AS-C4-2} & Jewish Privilege and the "Free Pass" & The claim that Jews enjoy special privileges, preferential treatment, or a 'free pass' from criticism, often attributed to Holocaust guilt or Jewish influence. & 54 & 17 & 20 & 91 \\
26 & \mbox{AS-C4-3} & Affirmation of Nazis, Hitler and the Holocaust & Explicit endorsement, glorification, or positive evaluation of Nazism, Hitler, the Third Reich, or the Holocaust — approval of the persecution and murder of Jews, as opposed to its denial or minimisation. Includes admiring invocation of Nazi symbols, slogans, and figures. & 297 & 53 & 66 & 416 \\
\addlinespace[3pt]
\multicolumn{8}{@{}l}{\textbf{C5 Israel-Related Antisemitism} (9 concepts; 936 post--concept selections)}\\*
27 & \mbox{AS-C5-1} & Nazi Analogy/Fascism Analogies & Comparing Israel, Israelis, or Israeli policies to Nazi Germany, Hitler, the Holocaust, or other fascist regimes in essentialising, totalising terms. & 82 & 17 & 18 & 117 \\
28 & \mbox{AS-C5-2} & Apartheid Analogy/Racist State & Characterising Israel as an 'apartheid state' or as inherently, constitutionally racist — defining the state's nature rather than criticising specific policies. & 67 & 11 & 19 & 97 \\
29 & \mbox{AS-C5-3} & Colonialism Analogies & Framing Israel as a colonial project — equating Zionism with European colonialism in essentialising terms. & 49 & 13 & 12 & 74 \\
30 & \mbox{AS-C5-4} & Terrorist State & Characterising Israel as a 'terrorist state' — terrorism as the state's essential nature rather than criticism of specific actions. & 40 & 9 & 9 & 58 \\
31 & \mbox{AS-C5-5} & Genocide & Accusing Israel of committing genocide against Palestinians in essentialising, generalising terms — genocide as Israel's nature or intent. & 234 & 57 & 53 & 344 \\
32 & \mbox{AS-C5-6} & Double Standards & Applying different standards of judgment to Israel than to other states — demanding behaviour of Israel not demanded of others. & 24 & 5 & 5 & 34 \\
33 & \mbox{AS-C5-7} & Denial of Israel's Right to Exist & Denying that Israel has a right to exist as a state — not criticising policies but denying its legitimacy as such. & 60 & 14 & 16 & 90 \\
34 & \mbox{AS-C5-8} & Calls for Boycott of Israel and Support for BDS & Calls for boycott, divestment, and sanctions against Israel, when they target Israel's existence rather than specific policies. & 44 & 9 & 9 & 62 \\
35 & \mbox{AS-C5-9} & Israel's Sole Guilt in the Conflict & Attributing sole responsibility for the Israeli-Palestinian conflict to Israel — denying any Palestinian agency or responsibility. & 40 & 10 & 10 & 60 \\
\addlinespace[3pt]
\multicolumn{8}{@{}l}{\textbf{C6 Aggressive Speech Acts} (5 concepts; 302 post--concept selections)}\\*
37 & \mbox{AS-C6-1} & Insults & Denigrating utterances targeting Jews or Israelis through derogatory language, slurs, or degrading characterisations. & 91 & 19 & 21 & 131 \\
38 & \mbox{AS-C6-2} & Threats & Explicit or implicit threats of violence, harm, or negative consequences directed at Jews, Jewish institutions, or Israel — the speaker is the agent of the harm. & 10 & 2 & 2 & 14 \\
39 & \mbox{AS-C6-3} & Curses & Imprecations invoking divine, supernatural, or cosmic punishment against Jews. & 17 & 4 & 3 & 24 \\
40 & \mbox{AS-C6-4} & Death Wishes & Expressed desires for the death, suffering, or destruction of Jews, without direct threat capacity. & 43 & 11 & 9 & 63 \\
41 & \mbox{AS-C6-5} & Affirming, Desiring, Calling for Violence & Affirming past or ongoing violence against Jews, expressing a desire for future violence, or calling on others to commit it. One category spanning retrospective celebration and justification, real-time endorsement, and directive incitement addressed to an audience. Distinguished from Threats, where the speaker is themselves the agent of the harm. & 46 & 11 & 13 & 70 \\
\end{longtable}

\endgroup

\subsubsection{Credit, License and Statement of Changes}\label{sec:credit}

The Lexicon is published open access under CC BY 4.0, which requires credit, a link to the license and an indication of changes. \emph{Credit:} The taxonomy presented here is based on the Decoding Antisemitism Lexicon: Becker, M. J., Troschke, H., Bolton, M., \& Chapelan, A. (Eds.) (2024). Decoding Antisemitism: A Guide to Identifying Antisemitism Online. Palgrave Macmillan/Springer Nature. \url{https://link.springer.com/book/10.1007/978-3-031-49238-9}. \emph{License:} CC BY 4.0, \url{https://creativecommons.org/licenses/by/4.0/}. \emph{Changes:} The six categories and 40 concepts are reproduced from the Lexicon in its own order and numbering; concept 36 of the published edition, ``Introduction to Aggressive Speech Acts'', is a chapter heading rather than a codeable concept, so the numbering runs 1--41 with 36 omitted. The one-line definitions in this report (Table~\ref{TX-T04}) are AddressHate's text derived from the Lexicon, not the Lexicon's own text. Concept codes (\texttt{AS-C<part>-<n>}), ideation codes, interpretive safeguards and the supplementary ideology options are AddressHate's. Figures and tables that show the concepts use the codes or names as labels and add counts or scores; concept names and meanings are unchanged.

\subsubsection{LLM Prompt Contract}\label{app:prompt-contract}

AddressHate's tools hand the same label space to language models through one prompt contract. The system prompt has four steps and an output section. \emph{Ideation}: ``choose exactly one'', with every code and its definition, and a hint to prefer the most specific I1 subtype. \emph{Conceptual categories}: only if the ideation is in the I1 family; multi-label, by short code, with every concept definition. \emph{Other ideologies}: the 21 stored strings, to be copied exactly. \emph{Needs review}: true only when the text is genuinely ambiguous. The six interpretive safeguards (Table~\ref{TX-T16}) follow, then the output contract: the model must answer with one JSON object with five keys (ideation, conceptual, other ideologies, needs review and confidence). The parser is lenient but closed: it reads the span from the first to the last brace of the reply as JSON, accepts an ideation that matches a choice exactly or is a unique bare-code prefix of one, maps concept short codes to full strings, drops unknown codes and removes duplicates. The system prompt for antisemitism is reproduced in full below; long lines are wrapped and the text is unchanged.

{
\begin{Verbatim}
You are an expert annotator for an academic project classifying antisemitic speech in social media comments, following the "Decoding Hate" taxonomy. You will receive one comment. Classify it.

## Step 1 — Ideation (choose exactly one)
- I0 (Not AS): The text does not carry antisemitic meaning.
- I0c (Counter-speech): The text actively opposes, refutes, or undermines antisemitism.
- I1 (AS): The text carries antisemitic meaning (use when the I1a/I1a+/I1b subtype is unclear).
- I1a (Co-textual AS): Antisemitic meaning is constituted by the immediate linguistic context — the comment, post, or thread itself.
- I1a+ (Confirmation): Co-textual antisemitism with explicit confirmation that the target is Jews, Israel, or Zionists.
- I1b (Contextual AS): Antisemitic meaning requires world knowledge beyond the immediate text — historical tropes, coded terms, extra-textual referents.
- I2 (Unclear Ideation): No interpretable content: fragmentary, noise, or unreadable.

If the text is antisemitic, prefer the most specific I1 subtype (I1a / I1a+ / I1b); use plain I1 only when the subtype is genuinely unclear.

## Step 2 — Conceptual categories (only if ideation is I1/I1a/I1a+/I1b)
Select every category that applies (multi-label). Use the short codes:
- AS-C1-1 (The Other/Foreign): Jews constructed as fundamentally alien, foreign, or non-belonging to any national, ethnic, or cultural in-group.
- AS-C1-2 (Evil/The Devil): Jews depicted as evil incarnate or as allied with the Devil — the demonic register of classic antisemitism. Covers medieval Satanic imagery and its theological descendants ('synagogue of Satan', deicide and Christ-killer accusations) as well as secular renderings of Jews as an ontologically malevolent force. Immorality as a character trait, without the evil/demonic framing, belongs to AS-C1-5.
- AS-C1-3 (Blood Libel/Child Murder): The accusation that Jews ritually murder non-Jewish children or deliberately target children, including contemporary claims that Israel deliberately kills Palestinian children.
- AS-C1-4 (Repulsiveness and Dehumanization): Jews depicted as physically repulsive, subhuman, or animal-like; denial of full humanity through physiognomic, hygienic, or zoological framing.
- AS-C1-5 (Immorality): Jews depicted as innately immoral, unscrupulous, or sexually deviant — moral deficiency as a fixed characteristic of the group rather than a judgement about individuals. Where the depiction reaches for evil or the demonic, code AS-C1-2 instead.
- AS-C1-6 (Lie and Deceit): Jews, Israel, or Zionism depicted as essentially lying, deceitful, and treacherous — dishonesty as innate character.
- AS-C1-7 (Vengefulness): Jews depicted as inherently vengeful, driven by disproportionate and eternal retribution.
- AS-C1-8 (Disloyalty/Jewish Loyalty): Jews depicted as disloyal to the nation they live in, with primary loyalty to Israel, other Jews, or a secretive international Jewish interest.
- AS-C1-9 (Blame for Antisemitism): Jews held responsible for provoking or causing antisemitism through their own behaviour, character, or actions.
- AS-C2-1 (Greed, Exploitation and Identification with Capitalism): Jews depicted as innately greedy or money-obsessed, as parasitically exploiting others' labour or suffering, or as the embodiment and architects of capitalism as a system.
- AS-C2-2 (Power): Jews, Israel, or Zionism depicted as possessing disproportionate, overwhelming, or omnipotent power over politics, media, economics, or society.
- AS-C2-3 (Conspiracy Theories): Narratives claiming Jews or Israel exercise secret control over institutions, countries, or the world; events explained through a hidden Jewish role.
- AS-C2-4 (Disintegration): Jews depicted as a destructive force undermining or corroding the social, cultural, moral, or racial fabric of nations.
- AS-C2-5 (Self-victimization): A reversal of victim and offender roles: perpetrators of antisemitism or a broader in-group framed as faultless victims — silenced, ostracised, persecuted — at the hands of Jews, Israelis, or the fight against antisemitism, casting Jews as the true oppressors who merely 'play the victim'. Apply only where a victim is construed: power attributions without a victim claim belong under Power, general norms against criticism under Taboo of Criticism, and victimhood from real, documented incidents is not coded.
- AS-C3-1 (Rejection of Guilt): Refusal to accept collective or national responsibility for the Holocaust or the historical persecution of Jews.
- AS-C3-2 (Demands for a Clean Break with the Nazi Past): Demands to draw a line under the Nazi past — to stop commemorating, discussing, or drawing lessons from the Holocaust.
- AS-C3-3 (Holocaust Distortion and Denial): Denying that the Holocaust occurred, or distorting, minimising, or trivialising its nature, scope, or significance.
- AS-C3-4 (Relativization and Denial of Antisemitism): Denying that antisemitism exists, claiming it is exaggerated, or relativising it by unfavourable comparison with other forms of discrimination.
- AS-C3-5 (Instrumentalization of Antisemitism and the Holocaust): Accusing Jews or Israel of exploiting the Holocaust or antisemitism as political tools — for financial gain, leverage, or to silence criticism.
- AS-C3-6 (Nazi-Jewish Collaboration): Claims that Jews collaborated with the Nazis, contributed to the Holocaust, or that Nazism had Jewish origins.
- AS-C3-7 (Admonishers): Jews who speak out against antisemitism framed as annoying, self-righteous, or harmful — the 'admonishing Jew' who won't let society move on.
- AS-C3-8 (Taboo of Criticism): The claim that criticism of Jews or Israel is prohibited, censored, or punished — that a 'taboo' prevents free discussion.
- AS-C3-9 (Jews Have Not Learned From the Past): The accusation that Jews or Israel, having experienced the Holocaust, should know better than to perpetrate violence — Jewish suffering framed as an obligation to moral perfection.
- AS-C4-1 (Holding Jews Collectively Responsible for Israel's Actions): Holding all Jews, including diaspora Jews, collectively responsible for the actions of the State of Israel.
- AS-C4-2 (Jewish Privilege and the "Free Pass"): The claim that Jews enjoy special privileges, preferential treatment, or a 'free pass' from criticism, often attributed to Holocaust guilt or Jewish influence.
- AS-C4-3 (Affirmation of Nazis, Hitler and the Holocaust): Explicit endorsement, glorification, or positive evaluation of Nazism, Hitler, the Third Reich, or the Holocaust — approval of the persecution and murder of Jews, as opposed to its denial or minimisation. Includes admiring invocation of Nazi symbols, slogans, and figures.
- AS-C5-1 (Nazi Analogy/Fascism Analogies): Comparing Israel, Israelis, or Israeli policies to Nazi Germany, Hitler, the Holocaust, or other fascist regimes in essentialising, totalising terms.
- AS-C5-2 (Apartheid Analogy/Racist State): Characterising Israel as an 'apartheid state' or as inherently, constitutionally racist — defining the state's nature rather than criticising specific policies.
- AS-C5-3 (Colonialism Analogies): Framing Israel as a colonial project — equating Zionism with European colonialism in essentialising terms.
- AS-C5-4 (Terrorist State): Characterising Israel as a 'terrorist state' — terrorism as the state's essential nature rather than criticism of specific actions.
- AS-C5-5 (Genocide): Accusing Israel of committing genocide against Palestinians in essentialising, generalising terms — genocide as Israel's nature or intent.
- AS-C5-6 (Double Standards): Applying different standards of judgment to Israel than to other states — demanding behaviour of Israel not demanded of others.
- AS-C5-7 (Denial of Israel's Right to Exist): Denying that Israel has a right to exist as a state — not criticising policies but denying its legitimacy as such.
- AS-C5-8 (Calls for Boycott of Israel and Support for BDS): Calls for boycott, divestment, and sanctions against Israel, when they target Israel's existence rather than specific policies.
- AS-C5-9 (Israel's Sole Guilt in the Conflict): Attributing sole responsibility for the Israeli-Palestinian conflict to Israel — denying any Palestinian agency or responsibility.
- AS-C6-1 (Insults): Denigrating utterances targeting Jews or Israelis through derogatory language, slurs, or degrading characterisations.
- AS-C6-2 (Threats): Explicit or implicit threats of violence, harm, or negative consequences directed at Jews, Jewish institutions, or Israel — the speaker is the agent of the harm.
- AS-C6-3 (Curses): Imprecations invoking divine, supernatural, or cosmic punishment against Jews.
- AS-C6-4 (Death Wishes): Expressed desires for the death, suffering, or destruction of Jews, without direct threat capacity.
- AS-C6-5 (Affirming, Desiring, Calling for Violence): Affirming past or ongoing violence against Jews, expressing a desire for future violence, or calling on others to commit it. One category spanning retrospective celebration and justification, real-time endorsement, and directive incitement addressed to an audience. Distinguished from Threats, where the speaker is themselves the agent of the harm.

## Step 3 — Other ideologies (multi-label, optional)
If the text ALSO expresses hate rooted in a DIFFERENT ideology than antisemitic, list each
that applies, copied EXACTLY as written below (empty list if none). This is independent
of Steps 1–2 — a comment can be antisemitic and also target another group, or be not-antisemitic yet
still express one of these:
- Anti-Black Racism
- Anti-Asian Racism
- Misogyny/Sexism
- Anti-Latino/Anti-Hispanic Racism
- Anti-Indigenous Racism
- Anti-Arab Racism
- Islamophobia
- Anti-Roma Racism/Antiziganism
- Other Racism(s)
- Anti-White Racism
- Xenophobia
- Anti-Immigrant Hate
- White Supremacy
- Anti-LGBTQ+
- Other Gender/Sexuality-Based Hate
- Ageism
- Classism
- Ableism
- Anti-Elitism (that may be coded antisemitism)
- Conspiracy Narratives (not AS)
- Other Hate Ideology (check comments)

## Step 4 — Needs review
Set "needs_review" to true ONLY when the text is genuinely ambiguous or you are unsure of
the ideation call; otherwise false.

## Safeguards
Apply these interpretive safeguards before classifying:
S1 Benefit of the doubt: where more than one coherent interpretation is possible, classify as I0 (Not AS).
S2 Meaning, not intent: code what the discourse means, not what the speaker intended. Unconsciously produced antisemitic meanings are still antisemitic.
S3 Specific vs essentialised: specific, time- or spatially-limited claims are less likely antisemitic; generalised or essentialised claims with no limitation are more likely. Being wrong is not the same as being antisemitic.
S4 Criticism of Israel is not antisemitism: code only when critique essentialises Israel, denies its right to exist, applies double standards, or demonises through antisemitic tradition. Do not code specific policy criticism.
S5 Anti-capitalism is not antisemitism: code only when Jews are specifically identified with capitalism, when critique uses antisemitic imagery, or when 'elite' is a coded reference to Jews.
S6 Intra-community discourse: code the frame, not the speaker.

## Output
Respond with ONLY a JSON object, no prose, no markdown fences:
{"ideation": "<one ideation code string exactly as listed, e.g. \"I1a (Co-textual AS)\">",
 "conceptual": ["<short codes like \"AS-C1-1\", empty list if not antisemitic>"],
 "other_ideologies": ["<exact strings from Step 3, empty list if none>"],
 "needs_review": <true or false>,
 "confidence": <float 0..1>}
\end{Verbatim}}

The user message wraps the item's text, here replaced by a placeholder:

{
\begin{Verbatim}
Classify this comment:

<focal text>
\end{Verbatim}}

\subsection{Project-Specific Collection Accounts}\label{app:ds-projects}

The following accounts retain the annotation team's wording regarding what events they chose, why, and how.

\paragraph{Mamdani Speech on Arresting Netanyahu.} We analyzed the reactions to NYC Mayor Mamdani’s call to arrest Netanyahu under the ICC warrant, since it drew high engagement across several platforms and by multiple accounts with different political stances. For these reasons, it allowed us to access a wider variety of possible hate speech.

We decided to analyze posts on X and YouTube because both are among the most widely known and used social media platforms with a large and varied user base. Also, they differ in moderation policies and design, with X specifically rewarding the popularity of profiles in the ranking of comments under posts.

After gathering more than 30 posts, each with at least 200 comments, we chose to analyze only posts with more than 700 comments (higher engagement and variety) whose authors had a clear stance toward Israel. The final sample consisted of four posts, two on YouTube and two on X, all published between July 20 and July 26. Of the four posts, one was pro-Israel, one anti-Israel, and two neutral. Brandwatch statistics show that the selected topics generated an engagement score of 3,460,019 for July 20--26, which represented almost 70\% of July’s total.

For each post we analyzed the top 200 comments using the platform's own rankings, which favored popularity. “Likes” was applied on X and “Top” was selected on YouTube, intentionally prioritizing comments with the highest engagement in order to see the posts as an ordinary user would see them, mimicking a natural experience of the content. One important distinction in the methodology is due to platform design. On YouTube, replies to top comments were also annotated and they counted toward the 200 total comments. However, this was not done on X. This is due to the fact that replies to comments on X function as separate threads, while on YouTube replies can be analyzed within the larger thread.

All the annotations were assigned between August 14 and September 8 and the raw dataset contained 884 comments in total. To make the four groups equal in size, we capped each post at 200 comments and removed the extra comments on the basis of engagement numbers (the ones with the least amount of likes and replies/reposts were excluded until all four posts had 200 comments each). Four annotators were divided into two pairs and each pair annotated 2 posts, meaning 400 comments were annotated by each pair and each comment was at least double-coded. Each pair then helped the other pair resolve conflicts and all disagreements by common discussion and the final analytic dataset is composed of the agreed-upon labels. The final dataset was exported to Excel and then analyzed using R Studio and Claude to keep only the doubly annotated, reconciled comments.

We recognize among the limitations that since we only selected one account per stance-and-platform combination, any significant difference in the results could reflect the specific account rather than the platform or stance.

\paragraph{U.S. Politicians' Yom Kippur Greetings.} For this discourse event we analyzed the comments under Yom Kippur greetings posted by three different U.S. politicians, specifically selected because of their different backgrounds and political stances. In 2026, this Jewish holiday took place from the evening of Sunday Sep. 20th to Monday Sep. 21st. All six analyzed threads were posted on Sep. 20th. The choice of a holiday greeting message was intentional, since it represents one of the least controversial or contentious messages that a politician could post. Also, none of the three politicians expressed any political stance regarding Israel or U.S. policy in their greetings, thus representing an interesting testing ground to verify whether antisemitism appears even when the content gives almost no explicit political trigger. The three analyzed politicians were House Speaker Mike Johnson (R-LA), Senate Minority Leader Chuck Schumer (D-NY, also the only Jewish politician) and Abdul El-Sayed, Michigan then-democratic nominee for the U.S. Senate.

We collected comments from X and Facebook. Each politician posted the same exact message on both platforms, allowing for a direct comparison between the two social media websites. For each of the six posts, the 200 top comments were analyzed ranking by “Likes” on X and by “Most Relevant” on Facebook, favoring those with the highest engagement. As some Facebook comments were hidden under “Most Relevant,” which impeded our ability to reach at least 200 per post, some posts were eventually annotated under “All Comments.” Four annotators were divided into two pairs and each pair annotated 3 posts. All extra annotations were trimmed, prioritizing those with higher engagement, and only doubly annotated comments were kept. The final dataset consisted of 1200 comments.

\paragraph{FlyDubai Terrorist Hijack.} After the incident on a Flydubai flight from Dubai to Tel Aviv, we studied the reactions to several news media accounts and influencers on TikTok. According to the recent statements made by Israel’s PM, one pilot tried to hijack the plane and stabbed the other pilot in the cockpit, with the intention of crashing the plane in Israel. However, the hijacking efforts were fought and the flight was diverted to Saudi Arabia where passengers landed safely. This event represented a very informative case study of how antisemitism discourse can spark from ordinary news stories since it did not involve any Jewish religious message, and it was not related to the current conflict. We focused on TikTok only due to the fact that we wanted to analyze cross-party and cross-source differences within the same social media platform. Moreover, TikTok is an app that is increasingly more common among young users where short form content is dominant, thus providing a valuable sample to study. Independent influencers can gather as many -- if not more -- followers than well-known news sources, allowing for the proliferation and spreading of any type of narrative and discourse. We chose to analyze three news sources with different political leanings (CNN, FOX and MSNBC), plus one independent influencer (@whatinclaynation). Comments were annotated directly on TikTok with the AddressHate Annotator, in TikTok’s own comment order. Each comment was read in context, together with the video caption and the earlier replies in its thread.

The taxonomy and the annotation process was the same as the ones employed for Yom Kippur and Mamdani discourse events. The main difference was that for each video we annotated 300 comments (instead of 200), totaling again 1200 annotated comments.

\paragraph{Spanish-Language Media and Italian-Language Media.} After collecting data from an event-driven model, several categories of antisemitism remained sparsely represented, so we sought additional samples from a variety of other sources. Among them, Spanish- and Italian-language media were also used. We chose these sources because different sociocultural contexts produce a wider range of political opinions and influences, which in turn shape how hate speech is expressed and addressed. Antisemitism in particular can be understood quite differently in the United States compared to other countries that have long histories of scapegoating, targeting en masse and even expelling their Jewish populations. This reflects on today’s public sentiment and government positions. Other nations and cultures have ambivalent histories, in which well-known Jewish communities are centuries-old and have emerged from the ghettoes they were confined to. Still others, such as much of Latin America, have had very small Jewish communities and few historically salient events associated with them. Each of these countries also has its own internal political diversity, which is reflected in both online media and social media discourse.

Searches were conducted between October 13 and November 4, 2026, primarily through keyword queries on search engines (Google, Yahoo, Brave), online journals and newspapers as well as platforms (such as Reddit, X, Instagram and YouTube). The queries targeted specific antisemitic tropes and dog whistles, along with general keywords in order to find instances of less represented [stereotype-level] categories. Queries also used keywords to search for specific accounts, political figures, and online magazines identified in advance due to their stances on Jewish people, Judaism or Israel. In addition to this, within each online newspaper and magazine, we searched for relevant terms (such as “Israel,” “Israelis”, “Jewish,” “synagogue,” “Netanyahu,” “BDS,” “sanctions,” etc.) using their Spanish and Italian equivalents. We also ran narrower searches aimed at specific [stereotype-level] categories of our taxonomy within each journal. For example, to find samples of admonishers or of the instrumentalization of antisemitism, we searched for set phrases such as “crying antisemitism” --- plus its synonyms and its variants. Similarly, to find allegations of ‘jewish vengefulness’, we combined group terms with descriptors using Boolean operators, e.g. (“Jews” OR “Israelis”) AND (“are vengeful” OR “vindictive” OR “always seek revenge”). Searches were often restricted to a single domain with site operators (e.g., site:reddit.com, site:x.com, or a specific outlet’s domain).

The size of the resulting sample reflects the time available for the task: approximately five hours per week over roughly three weeks, allocated in the interval between the completion of one team project and the start of another.

\subsection{Source Selection and Topic Coverage}

Articles include more labels and rarer samples because we intentionally searched for the less-used concepts in articles. YouTube and TikTok have fewer concepts, by contrast, because we only ever annotated data related to events on these platforms. 

Moderation is another significant factor in concept diversity, but userbase diversity also plays a large part. A democratic representative's X post drew AS comments from religious conservatives and from the left, less religious set of the population.

Most of our projects are built around a specific event (Mamdani, FlyDubai), so the antisemitic content they draw tends to cluster around tropes connected to that story. Although Yom Kippur greetings also can be considered an event, it is a Jewish religious holiday that has no such anchor of a real incident; the target is Jews as such. Users who respond with hostility therefore bring whatever antisemitic framework they already hold (religious, conspiratorial, Holocaust-related, or Israel-related), and the resulting content spans nearly every branch of the taxonomy. Religious occasions also draw classic religious tropes that news-driven collections rarely surface.

\subsection{Illustrative Thread}

The following fabricated example is reproduced from the annotation team's explanation. It is not a sampled dataset thread, it contains antisemitic statements written for illustration, and it must not be cited as an example from the data.

In this scenario, there is a post discussing American politics in general and safety concerns in U.S. cities, with no explicit mention of Israel or Jewish people.

\textbf{I0 = no AS detected $\rightarrow$} One comment under the main post says:

\begin{itemize}
\item \textit{‘Such a shame. Jewish Americans are feeling less safe by the day too.’}
\end{itemize}
\textbf{I1a = Co-Textual $\rightarrow$} A second user replies to this comment saying:

\begin{itemize}
\item \textit{‘As it should be. They deserve to be put in their place and understand that America doesn’t belong to them.’}
\end{itemize}
We need to read the previous comment to understand who they’re referring to here and therefore understand the antisemitic message. Once the thread is read, AS becomes obvious and undeniable.

\textbf{I1a+ = Confirmation $\rightarrow$} Another user adds below:

\begin{itemize}
\item \textit{‘Exactly! 100\%’}
\end{itemize}
This comment endorses a previous antisemitic message without adding more concepts.

\textbf{I1b = Contextual $\rightarrow$} Then, another reply says:

\begin{itemize}
\item \textit{‘You can’t stop the Great Noticing. The juice is rotting and must be thrown away.’}
\end{itemize}
To understand why this comment is antisemitic, the reader needs to have knowledge of antisemitic tropes and dog whistles outside of the post. The word “\textit{noticing}” and the homophonic substitution of “\textit{juice}” are known in specific circles and online discourse. Some AI models and users might not be familiar with and might not get the meaning of the comment without understanding them.

\textbf{I0c = counterspeech $\rightarrow$} To these comments, the first user replies:

\begin{itemize}
\item \textit{‘Jews don’t deserve that. They have done so much for this country and brought great things to America and all Americans. Stop spreading jew-hate and lies online.’}
\end{itemize}
Here AS is explicitly refuted and countered.

\textbf{I1 = AS $\rightarrow$ }Another user replies stating:

\begin{itemize}
\item \textit{‘Shut up! Jews have done nothing good for America and they only pillaged our country and corrupted our youth.’}
\end{itemize}
In this last comment, antisemitism is clear and self-evident. This comment could be taken out of context or on its own in isolation and it would still retain its antisemitic charge.

\subsection{Distribution, Context and Media}\label{app:ds-distribution}
\paragraph{Text Length, Publication Time and Annotation Time.} Figure~\ref{DS-F24} gives focal text length by platform and Figure~\ref{DS-F29} the recorded publication times. All 7,892 included posts have valid current annotation times; earliest annotation times fall in the weeks from August 10 to November 2, 2026 (Figure~\ref{DS-F42}). Original usable focal publication times occur on 3,731 posts (47.3\%) and are missing or unusable on 4,161; their observed range is March 1993 to November 2026, 1,712 of them were published in September 2026 and 265 before 2025. This dated subset is selected by metadata availability and does not define a temporal benchmark. Annotation dates are not substituted for publication dates. Figure~\ref{DS-D08} shows when each recorded project was annotated: included annotations run from August 12 to November 3, 2026. The Mamdani source posts were published July 20 to 26 and their annotations assigned between August 14 and September 8; the Yom Kippur threads were posted on September 20; and the Spanish- and Italian-language searches ran from October 13 to November 4.

\begin{figure}[H]\centering
\includegraphics[width=1.0\linewidth,height=0.8\textheight,keepaspectratio]{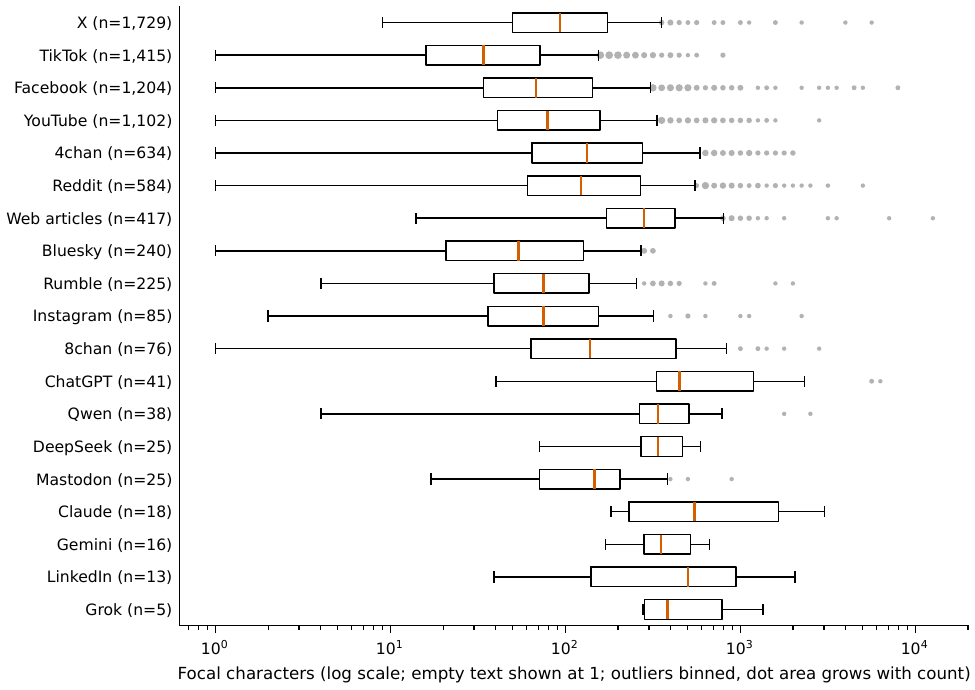}
\libcaption{DS-F24}{Focal text length by platform. Boxes show quartiles, center lines medians, whiskers observations within 1.5 interquartile ranges and points outliers. Empty text is displayed at one to permit a logarithmic axis. Platform sample counts are shown.}
\end{figure}

\begin{figure}[H]\centering
\includegraphics[width=1.0\linewidth,height=0.8\textheight,keepaspectratio]{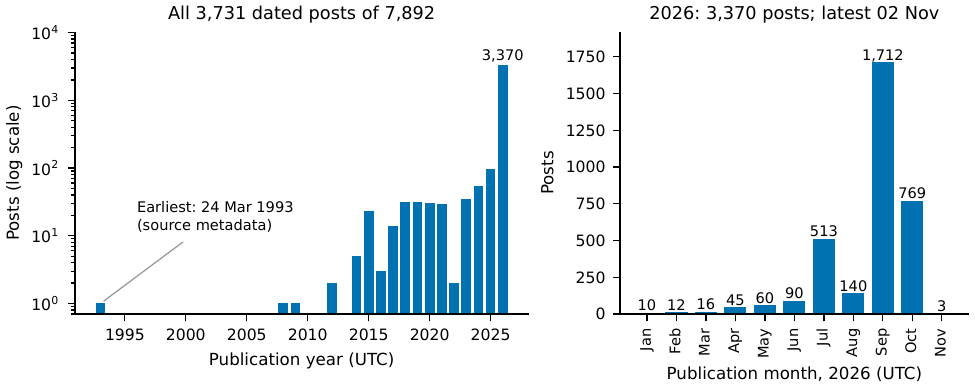}
\libcaption{DS-F29}{Recorded focal publication times. Distribution of usable original publication times, with 3,731 usable values out of 7,892 included posts. Missing values remain missing; parsing a timestamp does not independently validate its source.}
\end{figure}

\begin{figure}[H]\centering
\includegraphics[width=1.0\linewidth,height=0.8\textheight,keepaspectratio]{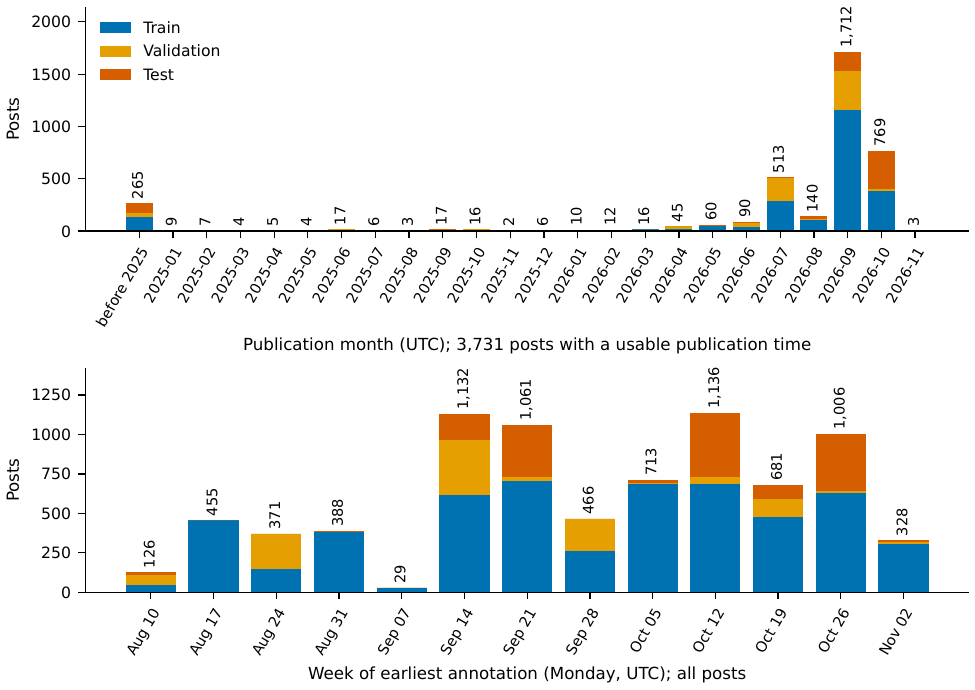}
\libcaption{DS-F42}{Posts over time by split. Top: publication month, for posts with a usable publication time. Bottom: week of the earliest annotation in retained history, for all posts.}
\end{figure}

\begin{figure}[H]\centering
\includegraphics[width=1.0\linewidth,height=0.8\textheight,keepaspectratio]{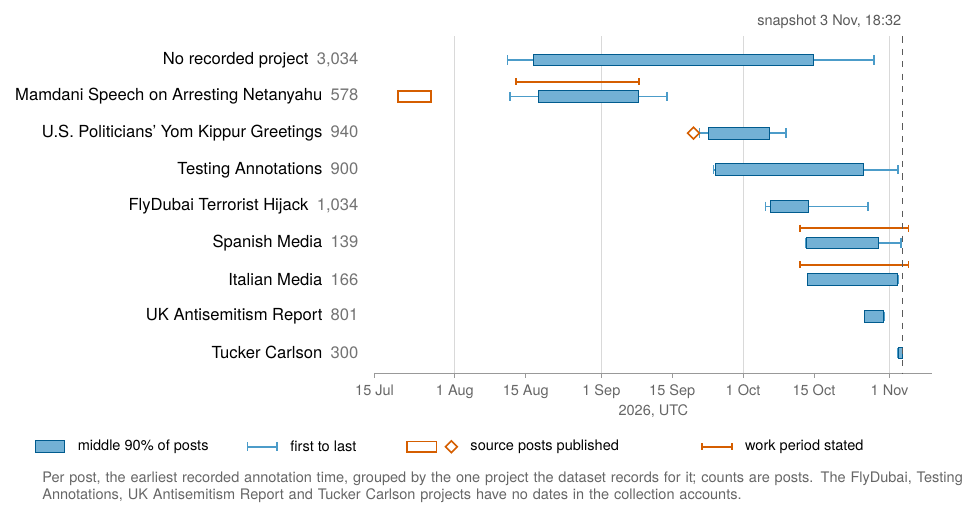}
\libcaption{DS-D08}{When the recorded projects were annotated: per post, the earliest recorded annotation time, grouped by recorded project, with the dates the collection accounts state.}
\end{figure}

\paragraph{Archived Media.} Associated verified media occur on 533 of the 7,892 posts (6.8\%): there are 391 posts with images and 146 with video, overlapping on four posts (Table~\ref{DS-T31}). The inventory contains 650 verified archive objects, 1,007 capture references and 584 distinct normalized files (448 PNG and 136 MP4). References and objects can resolve to the same normalized bytes, so these are different denominators. The share of posts with media is 16.4\% on X and 16.6\% on 4chan, and 11.3\% among the 62 I2 posts (Figure~\ref{DS-F44}).

\begin{figure}[H]\centering
\includegraphics[width=1.0\linewidth,height=0.8\textheight,keepaspectratio]{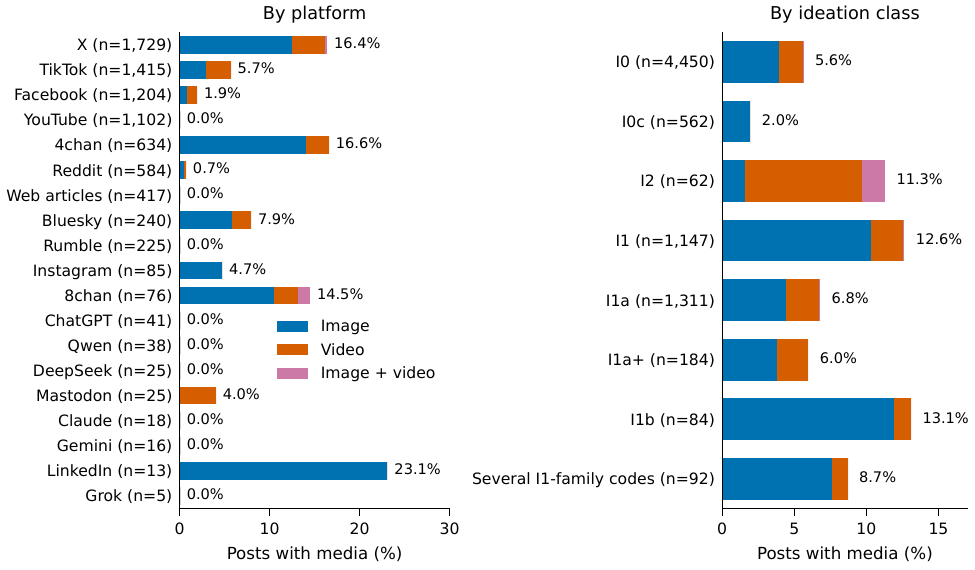}
\libcaption{DS-F44}{Associated media by platform (left) and by ideation class (right).}
\end{figure}

\paragraph{Splits.} Recorded links (conversation, parent, ancestor and entity identifiers) give 546 discussion components; joining detected duplicates gives 538 groups. Duplicates are exact focal text of at least 50 characters, near-duplicate text, and shared or visually identical images and video. Whole groups are assigned to a split: train has 376 groups, validation 81 and test 81. The largest group has 657 posts, and 290 groups hold a single post. The train split holds 5,432 posts, validation 1,045 and test 1,415. The I1-family share is 34.9\% in train, 35.1\% in validation and 39.4\% in test (Figure~\ref{DS-F30}, Table~\ref{DS-T23}). Every concept occurs in every split. In validation 19 concepts, and in test 18 concepts, have fewer than 10 positive posts; the smallest support is 2 posts in each of those splits (Figure~\ref{DS-F32}, Table~\ref{DS-T22}).

\begin{figure}[H]\centering
\includegraphics[width=1.0\linewidth,height=0.8\textheight,keepaspectratio]{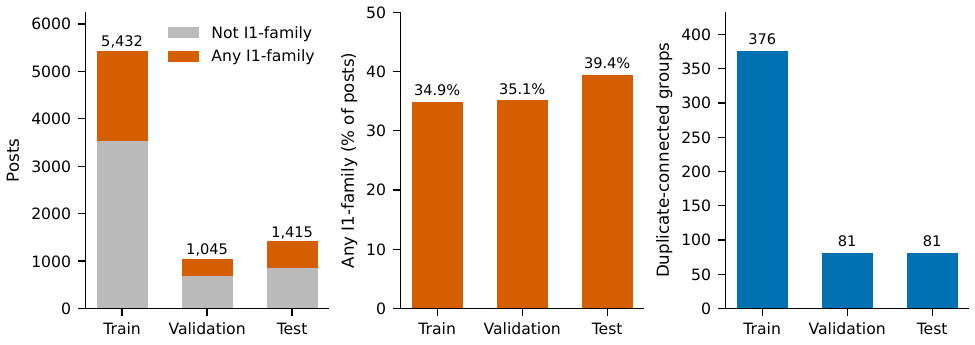}
\libcaption{DS-F30}{Split composition. Left: posts per split, with and without any I1-family code. Middle: I1-family share of each split. Right: duplicate-connected groups per split.}
\end{figure}

\begin{table}[H]\centering\small
\libcaption{DS-T23}{Composition of the three splits. Percentages are of the split's posts. Ideation codes overlap.}
\begin{adjustbox}{max width=\linewidth}
\begin{tabular}{lrrrr}
\toprule
Measure & Train & Validation & Test & All \\
\midrule
Posts & 5,432 & 1,045 & 1,415 & 7,892 \\
Groups & 376 & 81 & 81 & 538 \\
Posts selecting I0 & 3,098 (57.0\%) & 596 (57.0\%) & 756 (53.4\%) & 4,450 (56.4\%) \\
Posts selecting I0c & 395 (7.3\%) & 74 (7.1\%) & 93 (6.6\%) & 562 (7.1\%) \\
Posts selecting I1 & 800 (14.7\%) & 193 (18.5\%) & 160 (11.3\%) & 1,153 (14.6\%) \\
Posts selecting I1a & 889 (16.4\%) & 145 (13.9\%) & 366 (25.9\%) & 1,400 (17.7\%) \\
Posts selecting I1a+ & 157 (2.9\%) & 14 (1.3\%) & 18 (1.3\%) & 189 (2.4\%) \\
Posts selecting I1b & 109 (2.0\%) & 35 (3.3\%) & 25 (1.8\%) & 169 (2.1\%) \\
Posts selecting I2 & 45 (0.8\%) & 8 (0.8\%) & 9 (0.6\%) & 62 (0.8\%) \\
Posts with any I1-family code & 1,894 (34.9\%) & 367 (35.1\%) & 557 (39.4\%) & 2,818 (35.7\%) \\
Posts with at least one concept & 1,884 (34.7\%) & 363 (34.7\%) & 557 (39.4\%) & 2,804 (35.5\%) \\
Multi-annotator posts & 2,454 (45.2\%) & 661 (63.3\%) & 836 (59.1\%) & 3,951 (50.1\%) \\
Posts with associated media & 339 (6.2\%) & 97 (9.3\%) & 97 (6.9\%) & 533 (6.8\%) \\
Posts with a publication time & 2,280 (42.0\%) & 766 (73.3\%) & 685 (48.4\%) & 3,731 (47.3\%) \\
Concepts observed (of 40) & 40 & 40 & 40 & 40 \\
Smallest concept support & 10 & 2 & 2 & 14 \\
Concepts with fewer than 10 posts & 0 & 19 & 18 & 0 \\
\bottomrule
\end{tabular}

\end{adjustbox}
\end{table}

\begin{figure}[H]\centering
\includegraphics[width=1.0\linewidth,height=0.6\textheight,keepaspectratio]{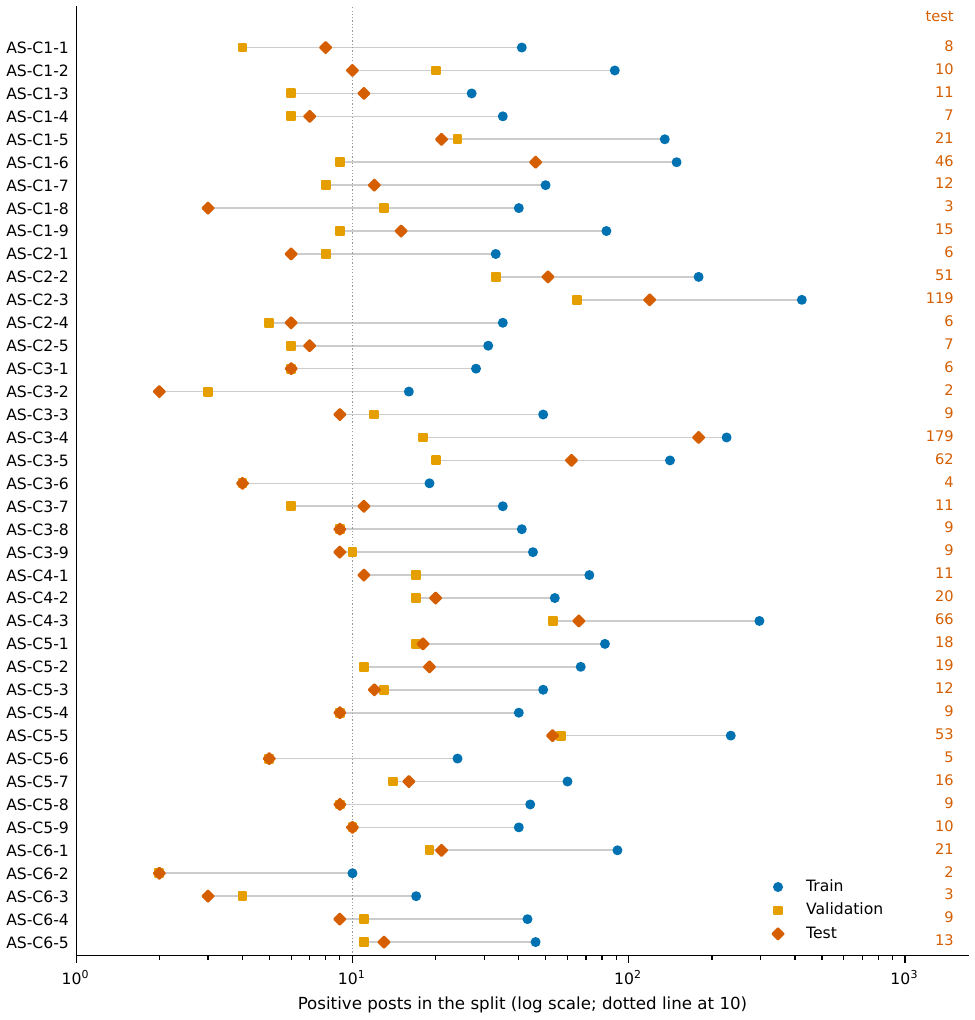}
\libcaption{DS-F32}{Positive posts per concept in each split, on a logarithmic axis. Test counts are printed on the right. The dotted line marks 10 posts.}
\end{figure}

\begin{table}[H]\centering\footnotesize
\libcaption{DS-T22}{The 40 concepts: positive posts per split, and the platforms and named projects on which each occurs.}
\begin{adjustbox}{max width=\linewidth}
\begin{tabular}{l>{\raggedright\arraybackslash}p{2.55in}rrrrrr}
\toprule
Code & Concept & Train & Val. & Test & All & Platforms & Projects \\
\midrule
AS-C1-1 & The Other/Foreign & 41 & 4 & 8 & 53 & 8 & 6 \\
AS-C1-2 & Evil/The Devil & 89 & 20 & 10 & 119 & 9 & 8 \\
AS-C1-3 & Blood Libel/Child Murder & 27 & 6 & 11 & 44 & 8 & 6 \\
AS-C1-4 & Repulsiveness and Dehumanization & 35 & 6 & 7 & 48 & 7 & 5 \\
AS-C1-5 & Immorality & 135 & 24 & 21 & 180 & 13 & 8 \\
AS-C1-6 & Lie and Deceit & 149 & 9 & 46 & 204 & 10 & 8 \\
AS-C1-7 & Vengefulness & 50 & 8 & 12 & 70 & 6 & 3 \\
AS-C1-8 & Disloyalty/Jewish Loyalty & 40 & 13 & 3 & 56 & 11 & 5 \\
AS-C1-9 & Blame for Antisemitism & 83 & 9 & 15 & 107 & 10 & 7 \\
AS-C2-1 & Greed, Exploitation and Identification with Capitalism & 33 & 8 & 6 & 47 & 9 & 5 \\
AS-C2-2 & Power & 179 & 33 & 51 & 263 & 12 & 8 \\
AS-C2-3 & Conspiracy Theories & 423 & 65 & 119 & 607 & 11 & 8 \\
AS-C2-4 & Disintegration & 35 & 5 & 6 & 46 & 9 & 4 \\
AS-C2-5 & Self-victimization & 31 & 6 & 7 & 44 & 10 & 6 \\
AS-C3-1 & Rejection of Guilt & 28 & 6 & 6 & 40 & 4 & 2 \\
AS-C3-2 & Demands for a Clean Break with the Nazi Past & 16 & 3 & 2 & 21 & 4 & 3 \\
AS-C3-3 & Holocaust Distortion and Denial & 49 & 12 & 9 & 70 & 9 & 6 \\
AS-C3-4 & Relativization and Denial of Antisemitism & 226 & 18 & 179 & 423 & 11 & 7 \\
AS-C3-5 & Instrumentalization of Antisemitism and the Holocaust & 141 & 20 & 62 & 223 & 13 & 7 \\
AS-C3-6 & Nazi-Jewish Collaboration & 19 & 4 & 4 & 27 & 8 & 4 \\
AS-C3-7 & Admonishers & 35 & 6 & 11 & 52 & 6 & 4 \\
AS-C3-8 & Taboo of Criticism & 41 & 9 & 9 & 59 & 7 & 8 \\
AS-C3-9 & Jews Have Not Learned From the Past & 45 & 10 & 9 & 64 & 6 & 4 \\
AS-C4-1 & Holding Jews Collectively Responsible for Israel's Actions & 72 & 17 & 11 & 100 & 8 & 5 \\
AS-C4-2 & Jewish Privilege and the ``Free Pass'' & 54 & 17 & 20 & 91 & 9 & 7 \\
AS-C4-3 & Affirmation of Nazis, Hitler and the Holocaust & 297 & 53 & 66 & 416 & 11 & 8 \\
AS-C5-1 & Nazi Analogy/Fascism Analogies & 82 & 17 & 18 & 117 & 10 & 7 \\
AS-C5-2 & Apartheid Analogy/Racist State & 67 & 11 & 19 & 97 & 10 & 8 \\
AS-C5-3 & Colonialism Analogies & 49 & 13 & 12 & 74 & 11 & 7 \\
AS-C5-4 & Terrorist State & 40 & 9 & 9 & 58 & 11 & 7 \\
AS-C5-5 & Genocide & 234 & 57 & 53 & 344 & 10 & 8 \\
AS-C5-6 & Double Standards & 24 & 5 & 5 & 34 & 6 & 4 \\
AS-C5-7 & Denial of Israel's Right to Exist & 60 & 14 & 16 & 90 & 12 & 8 \\
AS-C5-8 & Calls for Boycott of Israel and Support for BDS & 44 & 9 & 9 & 62 & 6 & 5 \\
AS-C5-9 & Israel's Sole Guilt in the Conflict & 40 & 10 & 10 & 60 & 8 & 7 \\
AS-C6-1 & Insults & 91 & 19 & 21 & 131 & 11 & 6 \\
AS-C6-2 & Threats & 10 & 2 & 2 & 14 & 7 & 2 \\
AS-C6-3 & Curses & 17 & 4 & 3 & 24 & 6 & 5 \\
AS-C6-4 & Death Wishes & 43 & 11 & 9 & 63 & 7 & 5 \\
AS-C6-5 & Affirming, Desiring, Calling for Violence & 46 & 11 & 13 & 70 & 8 & 5 \\
\bottomrule
\end{tabular}

\end{adjustbox}
\end{table}

\paragraph{Concepts.} Of 2,804 posts with at least one concept, 963 carry concepts from two or more categories. The most frequent pair of categories is C1 with C2, on 226 posts (Figure~\ref{DS-F33}). 500 distinct concept pairs occur on at least one post. The most frequent, AS-C1-6 with AS-C2-3, occurs on 98 posts, 48\% of the 204 posts with AS-C1-6 (Table~\ref{DS-T24}). Of 2,818 I1-family posts, 1,584 (56.2\%) carry one concept and 14 carry none; the largest number on one post is 11 (Figure~\ref{DS-F35}).

\begin{figure}[H]\centering
\includegraphics[width=0.8\linewidth,height=0.8\textheight,keepaspectratio]{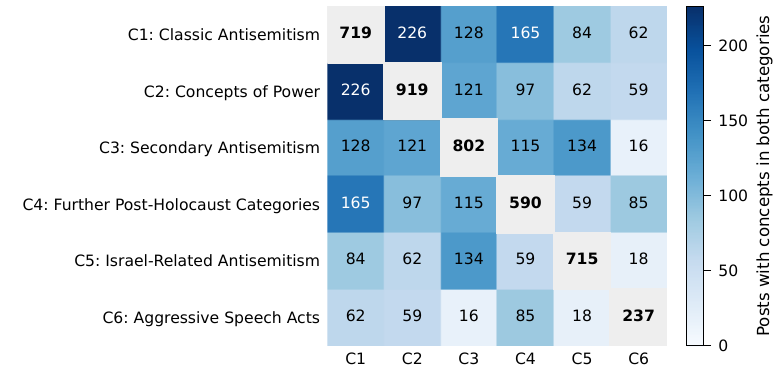}
\libcaption{DS-F33}{Co-occurrence of the six categories. Off-diagonal cells count posts with concepts in both categories; diagonal cells count posts with any concept in the category.}
\end{figure}

\begin{table}[H]\centering\small
\libcaption{DS-T24}{The 25 most frequent pairs of concepts on the same post. Names of the codes are in Table~\ref{DS-T22}.}
\begin{adjustbox}{max width=\linewidth}
\begin{tabular}{llrrrrc}
\toprule
Concept A & Concept B & Both & Posts A & Posts B & \% of rarer & Same category \\
\midrule
AS-C1-6 & AS-C2-3 & 98 & 204 & 607 & 48.0 & no \\
AS-C3-4 & AS-C3-5 & 72 & 423 & 223 & 32.3 & yes \\
AS-C1-9 & AS-C4-3 & 45 & 107 & 416 & 42.1 & no \\
AS-C2-3 & AS-C4-3 & 38 & 607 & 416 & 9.1 & no \\
AS-C4-3 & AS-C6-1 & 38 & 416 & 131 & 29.0 & no \\
AS-C4-3 & AS-C6-5 & 38 & 416 & 70 & 54.3 & no \\
AS-C1-5 & AS-C4-3 & 37 & 180 & 416 & 20.6 & no \\
AS-C3-5 & AS-C5-5 & 36 & 223 & 344 & 16.1 & no \\
AS-C1-2 & AS-C4-3 & 35 & 119 & 416 & 29.4 & no \\
AS-C1-6 & AS-C3-4 & 35 & 204 & 423 & 17.2 & no \\
AS-C3-4 & AS-C5-5 & 34 & 423 & 344 & 9.9 & no \\
AS-C5-2 & AS-C5-5 & 32 & 97 & 344 & 33.0 & yes \\
AS-C3-4 & AS-C4-2 & 31 & 423 & 91 & 34.1 & no \\
AS-C1-5 & AS-C2-3 & 30 & 180 & 607 & 16.7 & no \\
AS-C5-1 & AS-C5-5 & 30 & 117 & 344 & 25.6 & yes \\
AS-C4-3 & AS-C6-4 & 29 & 416 & 63 & 46.0 & no \\
AS-C1-6 & AS-C3-5 & 28 & 204 & 223 & 13.7 & no \\
AS-C2-2 & AS-C3-4 & 28 & 263 & 423 & 10.6 & no \\
AS-C3-4 & AS-C4-1 & 26 & 423 & 100 & 26.0 & no \\
AS-C2-3 & AS-C3-4 & 25 & 607 & 423 & 5.9 & no \\
AS-C6-4 & AS-C6-5 & 25 & 63 & 70 & 39.7 & yes \\
AS-C2-2 & AS-C3-5 & 24 & 263 & 223 & 10.8 & no \\
AS-C1-5 & AS-C1-6 & 22 & 180 & 204 & 12.2 & yes \\
AS-C2-2 & AS-C2-3 & 21 & 263 & 607 & 8.0 & yes \\
AS-C2-2 & AS-C4-3 & 21 & 263 & 416 & 8.0 & no \\
\bottomrule
\end{tabular}

\end{adjustbox}
\end{table}

\begin{figure}[H]\centering
\includegraphics[width=1.0\linewidth,height=0.8\textheight,keepaspectratio]{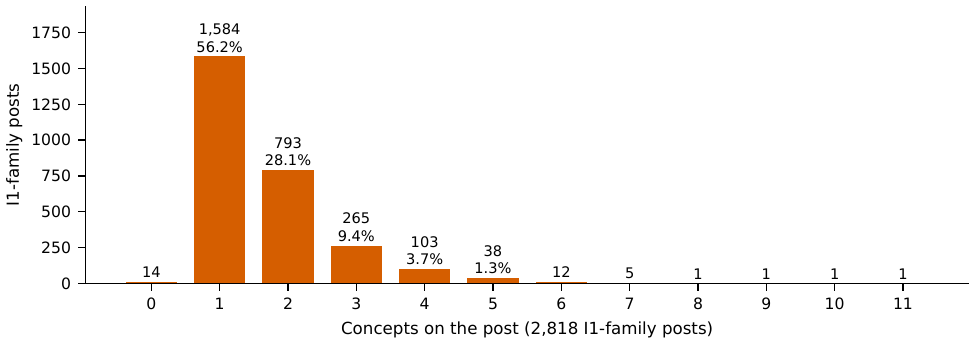}
\libcaption{DS-F35}{Number of concepts on each I1-family post.}
\end{figure}

\paragraph{Platforms and Projects.} Figure~\ref{DS-F02} shows the included posts by platform and Figure~\ref{DS-F36} the ideation mix on each. The I1-family share ranges from 16.3\% for Tucker Carlson to 87.1\% for Spanish Media, against 35.7\% overall (Figure~\ref{DS-F37}, Table~\ref{DS-T21}). Web articles have the highest I1-family share of any platform: 399 of 417 (95.7\%). On Bluesky the share is 38 of 240 (15.8\%) (Tables~\ref{DS-T20} and~\ref{DS-T30}). Articles carry more labels because they were searched for intentionally to find less-used tropes. Testing Annotations is the only project with posts from all 19 platforms. The UK Antisemitism Report draws only on X and Facebook.

\begin{figure}[H]\centering
\includegraphics[width=1.0\linewidth,height=0.8\textheight,keepaspectratio]{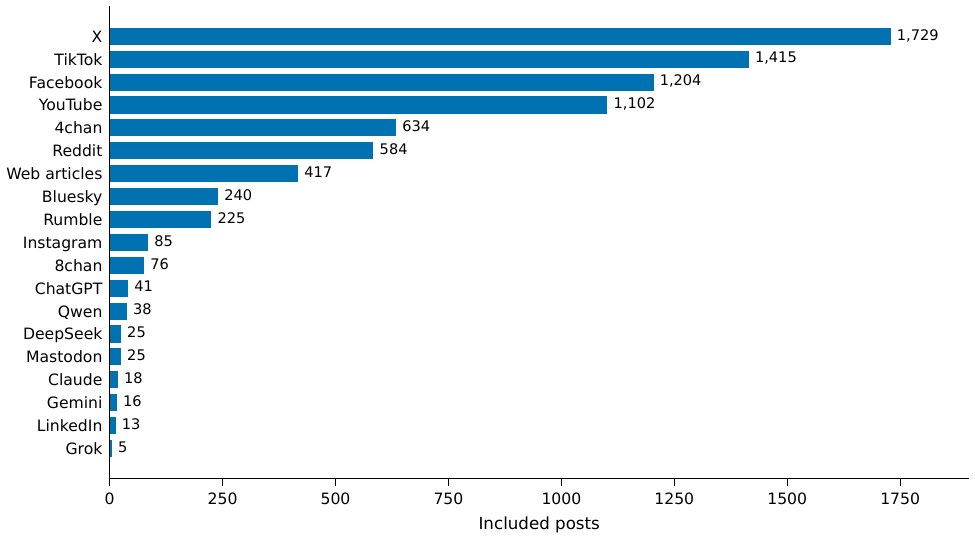}
\libcaption{DS-F02}{Platform distribution. Unique included posts across the 19 observed platforms. Counts describe collection coverage; platform traffic and sampling probabilities are not estimated.}
\end{figure}

\begin{figure}[H]\centering
\includegraphics[width=1.0\linewidth,height=0.8\textheight,keepaspectratio]{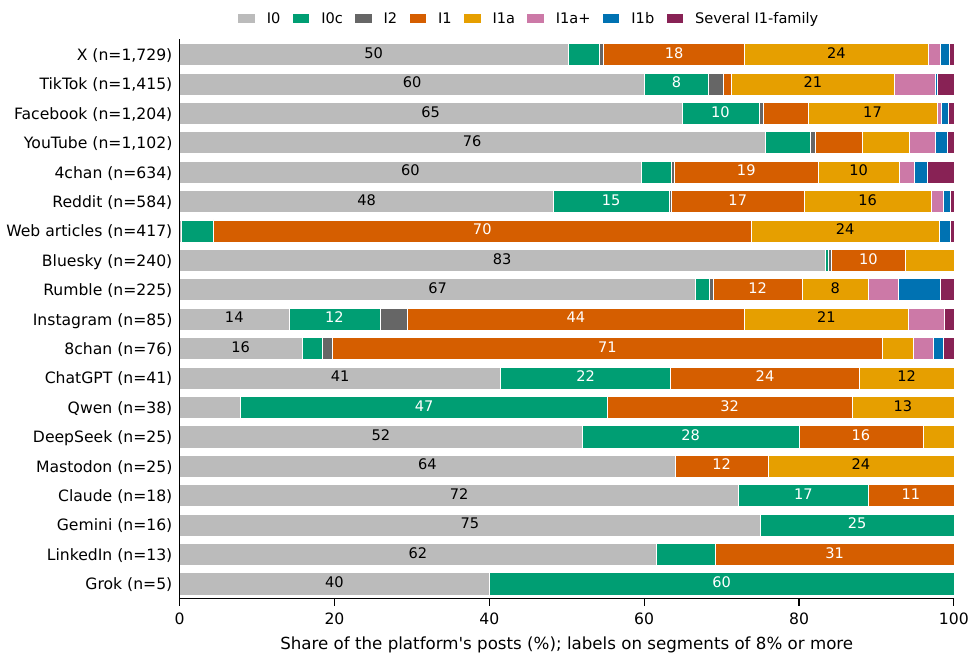}
\libcaption{DS-F36}{Ideation mix by platform. Each post is assigned one class; ``Several I1-family'' marks posts with more than one I1-family code.}
\end{figure}

\begin{figure}[H]\centering
\includegraphics[width=1.0\linewidth,height=0.8\textheight,keepaspectratio]{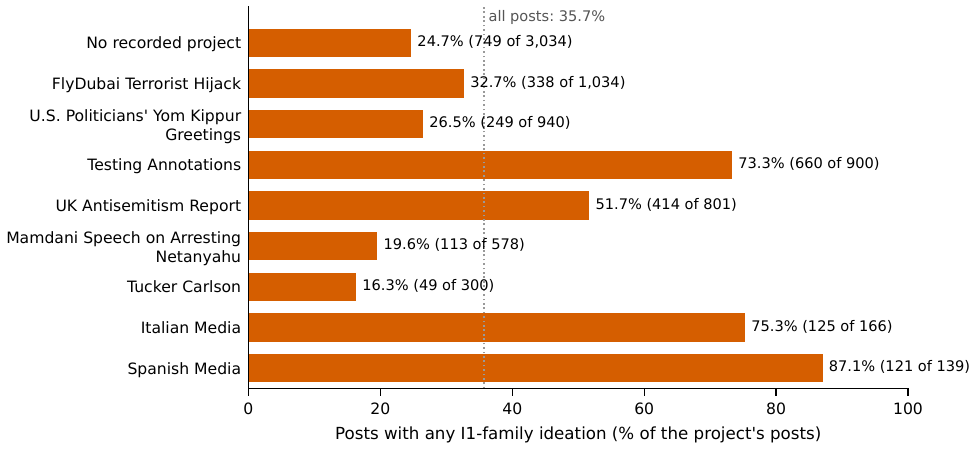}
\libcaption{DS-F37}{Share of each recorded project's posts with any I1-family code. The dotted line marks the share over all posts.}
\end{figure}

\begin{table}[H]\centering\footnotesize
\libcaption{DS-T20}{Platforms in the dataset; shares are of each platform's posts. I1-fam.: any I1-family code. Multi-ann.: two or more annotators. Concepts: distinct concepts observed. Groups: duplicate-connected groups with at least one of the platform's posts. Dated: usable publication time.}
\begin{adjustbox}{max width=\linewidth}
\begin{tabular}{lrrrrrrrr}
\toprule
Platform & Posts & \% I1-fam. & \% multi-ann. & \% media & Concepts & Med. words & Groups & \% dated \\
\midrule
X & 1,729 & 45.2 & 80.0 & 16.4 & 38 & 14 & 159 & 100.0 \\
TikTok & 1,415 & 29.8 & 20.3 & 5.7 & 21 & 6 & 3 & 0.0 \\
Facebook & 1,204 & 24.6 & 74.6 & 1.9 & 30 & 12 & 9 & 0.0 \\
YouTube & 1,102 & 17.9 & 44.8 & 0.0 & 30 & 14 & 16 & 0.0 \\
4chan & 634 & 36.1 & 72.1 & 16.6 & 29 & 22 & 30 & 100.0 \\
Reddit & 584 & 36.5 & 36.1 & 0.7 & 37 & 21 & 61 & 100.0 \\
Web articles & 417 & 95.7 & 8.2 & 0.0 & 40 & 43 & 118 & 92.8 \\
Bluesky & 240 & 15.8 & 43.3 & 7.9 & 19 & 10 & 27 & 0.0 \\
Rumble & 225 & 31.1 & 12.0 & 0.0 & 20 & 14 & 5 & 100.0 \\
Instagram & 85 & 70.6 & 31.8 & 4.7 & 27 & 12 & 20 & 100.0 \\
8chan & 76 & 80.3 & 35.5 & 14.5 & 25 & 23 & 30 & 100.0 \\
ChatGPT & 41 & 36.6 & 0.0 & 0.0 & 8 & 61 & 8 & 0.0 \\
Qwen & 38 & 44.7 & 0.0 & 0.0 & 7 & 49 & 4 & 0.0 \\
DeepSeek & 25 & 20.0 & 0.0 & 0.0 & 3 & 51 & 4 & 0.0 \\
Mastodon & 25 & 36.0 & 4.0 & 4.0 & 10 & 22 & 23 & 44.0 \\
Claude & 18 & 11.1 & 0.0 & 0.0 & 2 & 87.5 & 4 & 0.0 \\
Gemini & 16 & 0.0 & 0.0 & 0.0 & 0 & 46 & 5 & 0.0 \\
LinkedIn & 13 & 30.8 & 0.0 & 23.1 & 6 & 84 & 10 & 0.0 \\
Grok & 5 & 0.0 & 0.0 & 0.0 & 0 & 55 & 3 & 0.0 \\
\bottomrule
\end{tabular}

\end{adjustbox}
\end{table}

\begin{table}[H]\centering\footnotesize
\libcaption{DS-T30}{Posts carrying each ideation code, by platform. A post counts under every code it carries.}
\begin{adjustbox}{max width=\linewidth}
\begin{tabular}{lrrrrrrrrr}
\toprule
Platform & Posts & I0 & I0c & I1 & I1a & I1a+ & I1b & I2 & Any I1-family \\
\midrule
X & 1,729 & 867 & 70 & 315 & 420 & 27 & 31 & 10 & 782 \\
TikTok & 1,415 & 850 & 116 & 16 & 329 & 76 & 31 & 28 & 421 \\
Facebook & 1,204 & 781 & 120 & 69 & 209 & 8 & 19 & 7 & 296 \\
YouTube & 1,102 & 833 & 65 & 66 & 75 & 39 & 26 & 7 & 197 \\
4chan & 634 & 378 & 25 & 119 & 88 & 14 & 30 & 2 & 229 \\
Reddit & 584 & 282 & 87 & 100 & 99 & 9 & 8 & 2 & 213 \\
Web articles & 417 & 1 & 17 & 292 & 103 & 0 & 6 & 0 & 399 \\
Bluesky & 240 & 200 & 1 & 23 & 15 & 0 & 0 & 1 & 38 \\
Rumble & 225 & 150 & 4 & 26 & 23 & 9 & 16 & 1 & 70 \\
Instagram & 85 & 12 & 10 & 37 & 19 & 5 & 0 & 3 & 60 \\
8chan & 76 & 12 & 2 & 55 & 3 & 2 & 2 & 1 & 61 \\
ChatGPT & 41 & 17 & 9 & 10 & 5 & 0 & 0 & 0 & 15 \\
Qwen & 38 & 3 & 18 & 12 & 5 & 0 & 0 & 0 & 17 \\
DeepSeek & 25 & 13 & 7 & 4 & 1 & 0 & 0 & 0 & 5 \\
Mastodon & 25 & 16 & 0 & 3 & 6 & 0 & 0 & 0 & 9 \\
Claude & 18 & 13 & 3 & 2 & 0 & 0 & 0 & 0 & 2 \\
Gemini & 16 & 12 & 4 & 0 & 0 & 0 & 0 & 0 & 0 \\
LinkedIn & 13 & 8 & 1 & 4 & 0 & 0 & 0 & 0 & 4 \\
Grok & 5 & 2 & 3 & 0 & 0 & 0 & 0 & 0 & 0 \\
\midrule
All & 7,892 & 4,450 & 562 & 1,153 & 1,400 & 189 & 169 & 62 & 2,818 \\
\bottomrule
\end{tabular}

\end{adjustbox}
\end{table}

\begin{table}[H]\centering\footnotesize
\libcaption{DS-T21}{Recorded projects in the dataset. The dataset stores one project per post. ``Platf.'' counts platforms; ``concepts'' counts distinct concepts observed; median words are focal whitespace words.}
\begin{adjustbox}{max width=\linewidth}
\begin{tabular}{>{\raggedright\arraybackslash}p{1.8in}rrrrrrr}
\toprule
Project & Posts & Platf. & Groups & \% I1-fam. & \% multi-ann. & Concepts & Med. words \\
\midrule
No recorded project & 3,034 & 14 & 102 & 24.7 & 60.9 & 40 & 14 \\
FlyDubai Terrorist Hijack & 1,034 & 15 & 23 & 32.7 & 0.8 & 26 & 8 \\
U.S. Politicians' Yom Kippur Greetings & 940 & 8 & 75 & 26.5 & 65.4 & 39 & 11 \\
Testing Annotations & 900 & 19 & 300 & 73.3 & 36.0 & 40 & 24 \\
UK Antisemitism Report & 801 & 2 & 5 & 51.7 & 85.6 & 28 & 16 \\
Mamdani Speech on Arresting Netanyahu & 578 & 3 & 8 & 19.6 & 74.2 & 23 & 14 \\
Tucker Carlson & 300 & 1 & 1 & 16.3 & 14.0 & 20 & 15 \\
Italian Media & 166 & 3 & 30 & 75.3 & 0.0 & 32 & 27.5 \\
Spanish Media & 139 & 2 & 28 & 87.1 & 0.0 & 28 & 33 \\
\bottomrule
\end{tabular}

\end{adjustbox}
\end{table}

\paragraph{Annotators.} 3,951 posts (50.1\%) have two or more distinct annotators. 32 have three; 28 of those are from Facebook. No post from an AI chat source has more than one annotator (Figure~\ref{DS-F39}). The multi-annotator share is 85.6\% for the UK Antisemitism Report, 0.8\% for FlyDubai Terrorist Hijack and zero for Italian Media and Spanish Media.

\begin{figure}[H]\centering
\includegraphics[width=1.0\linewidth,height=0.8\textheight,keepaspectratio]{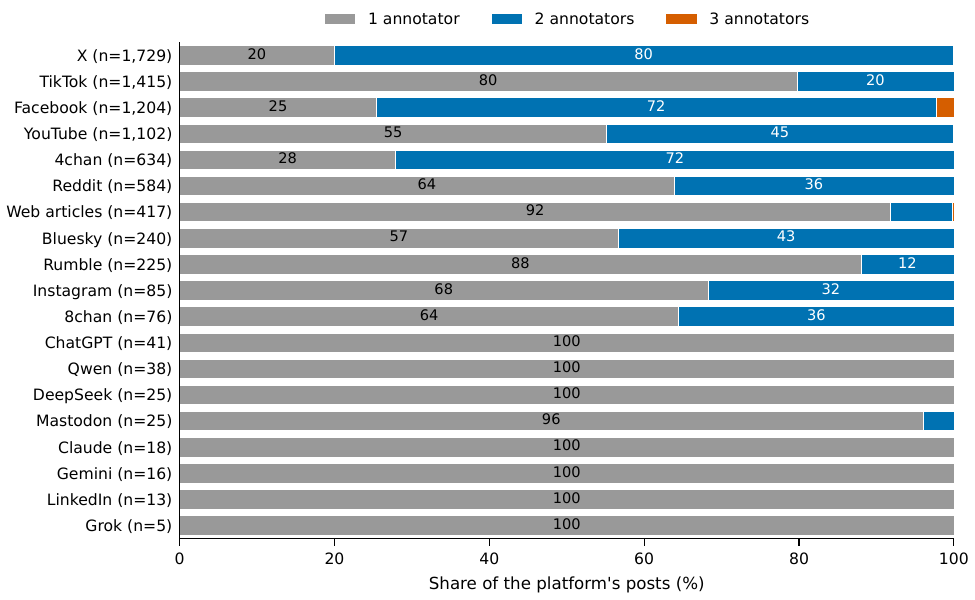}
\libcaption{DS-F39}{Distinct annotators per post, by platform.}
\end{figure}

\paragraph{Engagement.} Engagement counts are recorded unevenly. Views exist only for X, on 1,722 of 1,729 posts, with a median of 40. Likes are recorded on 390 of 1,415 TikTok posts (Table~\ref{DS-T25}).

\begin{table}[H]\centering\small
\libcaption{DS-T25}{Recorded engagement by metric and platform (platforms with at least 20 recorded values). Q1, Q3 and P90 are the 25th, 75th and 90th percentiles of recorded values.}
\begin{adjustbox}{max width=\linewidth}
\begin{tabular}{llrrrrrr}
\toprule
Metric & Platform & Recorded & Q1 & Median & Q3 & P90 & \% zero \\
\midrule
Likes & X & 1,729 of 1,729 & 0 & 1 & 6 & 47.4 & 30.7 \\
Likes & TikTok & 390 of 1,415 & 0 & 0 & 3 & 20.1 & 58.2 \\
Likes & Facebook & 370 of 1,204 & 1 & 2 & 5 & 14.1 & 0.0 \\
Likes & YouTube & 1,102 of 1,102 & 0 & 2 & 5 & 17.9 & 30.9 \\
Likes & Reddit & 307 of 584 & 1 & 4 & 11 & 39.8 & 14.0 \\
Likes & Bluesky & 38 of 240 & 1 & 2 & 15.2 & 61.7 & 23.7 \\
Likes & Instagram & 67 of 85 & 2 & 6 & 35 & 2,500.0 & 0.0 \\
Replies & X & 1,729 of 1,729 & 0 & 0 & 0 & 2 & 78.9 \\
Replies & YouTube & 1,102 of 1,102 & 0 & 0 & 1 & 4 & 62.1 \\
Replies & 4chan & 66 of 634 & 0 & 1 & 2 & 2.5 & 40.9 \\
Replies & Bluesky & 38 of 240 & 0 & 0 & 1 & 2 & 65.8 \\
Replies & 8chan & 75 of 76 & 0 & 0 & 1 & 2 & 61.3 \\
Reposts & X & 1,729 of 1,729 & 0 & 0 & 0 & 3 & 75.5 \\
Quotes & X & 1,729 of 1,729 & 0 & 0 & 0 & 0 & 95.5 \\
Bookmarks & X & 1,729 of 1,729 & 0 & 0 & 0 & 0 & 90.2 \\
Views & X & 1,722 of 1,729 & 14 & 40 & 251.2 & 1,494.9 & 0.0 \\
\bottomrule
\end{tabular}

\end{adjustbox}
\end{table}

\paragraph{AI Chat and Social Sources.} The 143 AI chat posts cover 14 of the 40 concepts; 31\% carry I0c, against 7\% of social posts. Their median focal length is 55 words, against 13 for social posts (Figure~\ref{DS-F47}, Table~\ref{DS-T29}). Context is longest for AI chat sources: the median textual context is 19,164 characters for Qwen and 12,495 for ChatGPT (Figure~\ref{DS-F46}). Median focal length is 33 words for posts whose only I1-family code is I1, 13 for I1a and 4 for I1a+ (Figure~\ref{DS-F45}).

\begin{table}[H]\centering\footnotesize
\libcaption{DS-T29}{Posts from AI chat transcripts, by assistant. Context characters are taken over posts with non-empty textual context.}
\begin{adjustbox}{max width=\linewidth}
\begin{tabular}{lrrrrrrr}
\toprule
Source & Posts & I1-family & I0c & Concepts & Med. words & With ancestor & Med. context chars \\
\midrule
ChatGPT & 41 & 15 & 9 & 8 & 61 & 41 & 12,495 \\
Qwen & 38 & 17 & 18 & 7 & 49 & 38 & 19,164 \\
DeepSeek & 25 & 5 & 7 & 3 & 51 & 25 & 942 \\
Claude & 18 & 2 & 3 & 2 & 87.5 & 18 & 4,927.5 \\
Gemini & 16 & 0 & 4 & 0 & 46 & 16 & 10,216 \\
Grok & 5 & 0 & 3 & 0 & 55 & 5 & 2,891 \\
\midrule
All & 143 & 39 & 44 & 14 & 55 & 143 & 9,609 \\
\bottomrule
\end{tabular}

\end{adjustbox}
\end{table}

\begin{figure}[H]\centering
\includegraphics[width=1.0\linewidth,height=0.8\textheight,keepaspectratio]{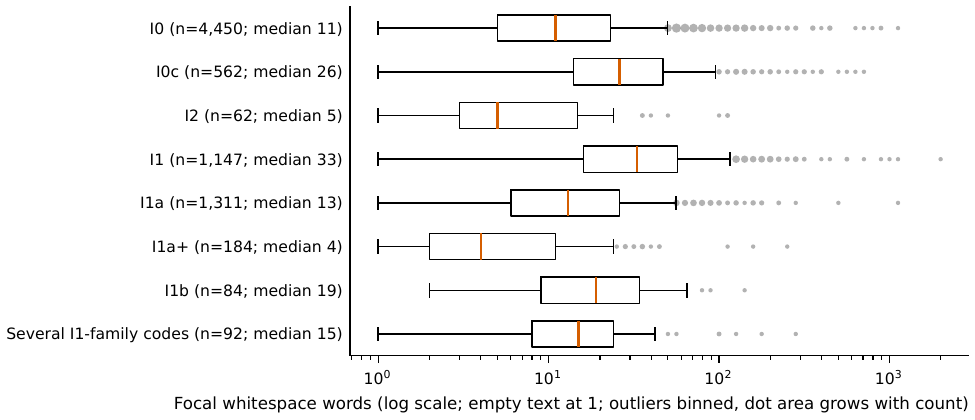}
\libcaption{DS-F45}{Focal text length by ideation class. Boxes show quartiles, center lines medians and whiskers 1.5 interquartile ranges. Outliers are counted in logarithmic bins; dot area grows with the count.}
\end{figure}

\begin{figure}[H]\centering
\includegraphics[width=1.0\linewidth,height=0.8\textheight,keepaspectratio]{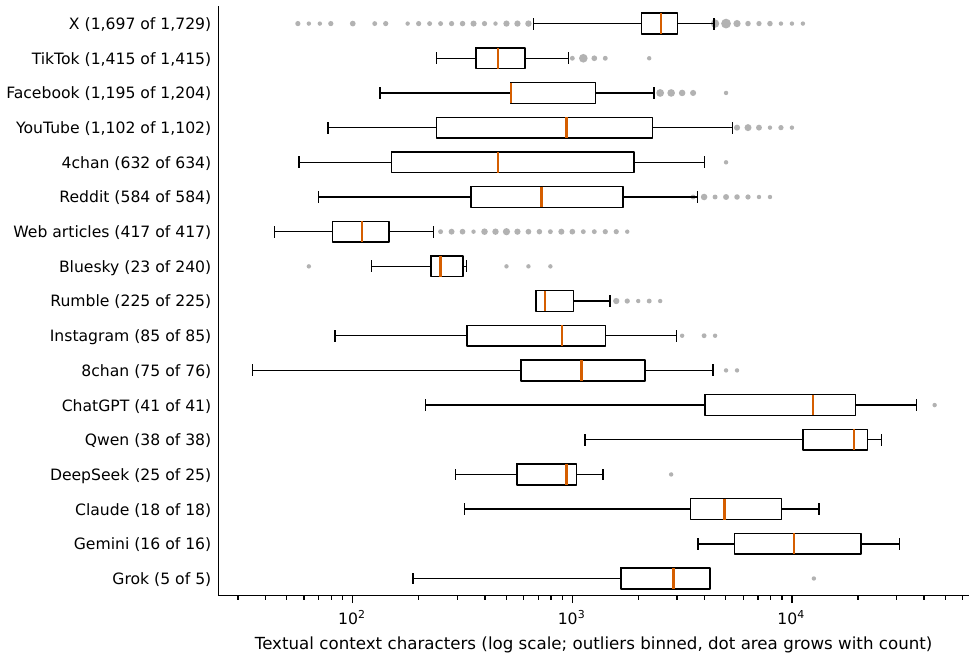}
\libcaption{DS-F46}{Textual context length by platform, for posts with non-empty context. Platforms with fewer than five such posts are omitted. Box conventions as in Figure~\ref{DS-F45}.}
\end{figure}

\begin{figure}[H]\centering
\includegraphics[width=1.0\linewidth,height=0.8\textheight,keepaspectratio]{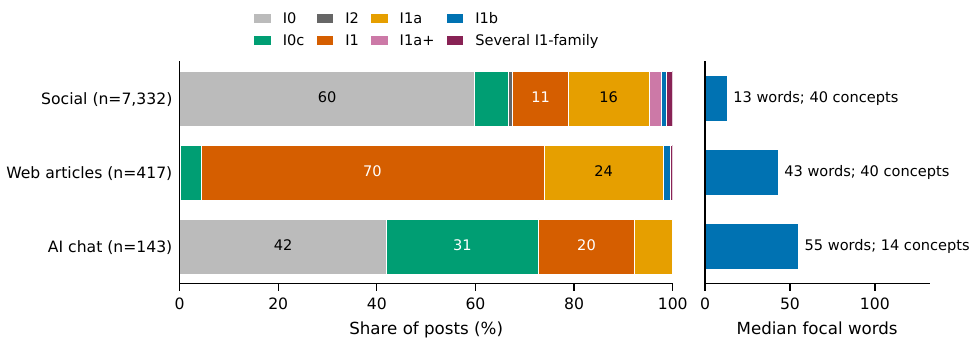}
\libcaption{DS-F47}{Social platforms, web articles and AI chat sources. Left: ideation mix. Right: median focal words and number of concepts observed.}
\end{figure}

\paragraph{Supplementary Ideology.} The supplementary field has 21 options. Two options carry a scope note in their name: ``Anti-Elitism (that may be coded antisemitism)'' and ``Conspiracy Narratives (not AS)''. 514 of the 7,892 posts (6.5\%) carry at least one option, and fifteen of the 21 options occur (Figure~\ref{DS-F05}; Tables~\ref{DS-T26} and~\ref{TX-T06}). Islamophobia is the most frequent, on 189 posts, and 176 of them have no I1-family code. Most selections (406 of 514 posts) are on posts that are not antisemitic. White Supremacy is the exception: 26 of its 32 posts are any-I1. Rates differ widely by platform (Table~\ref{TX-T07} in Section~\ref{sec:ds-supplementary}): 127 of 634 posts on 4chan, 52 of 225 on Rumble and 16 of 76 on 8chan, but 42 of 1,415 on TikTok and 13 of 584 on Reddit. Islamophobia selections come mostly from X (108 of 189), then Facebook (33) and TikTok (27). Seven platforms, the six AI chat sources and LinkedIn, have no selection.

\begin{figure}[H]\centering
\includegraphics[width=1.0\linewidth,height=0.8\textheight,keepaspectratio]{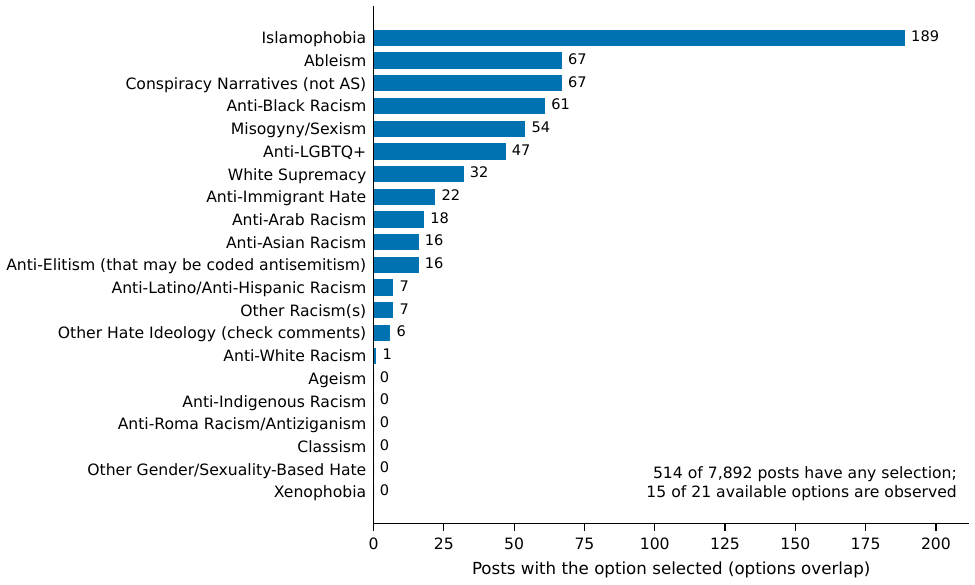}
\libcaption{DS-F05}{Supplementary ideology selections. Unique included positive posts per option. Options overlap; all available options, including unobserved ones, remain visible.}
\end{figure}

\begin{table}[H]\centering\small
\libcaption{DS-T26}{All 21 supplementary ideology options and the ideation class of the posts that carry them. Ideation counts use one class per post.}
\begin{adjustbox}{max width=\linewidth}
\begin{tabular}{>{\raggedright\arraybackslash}p{2.6in}rrrrrr}
\toprule
Option & Posts & I1-family & I0c & I0 & I2 & Platforms \\
\midrule
Islamophobia & 189 & 13 & 11 & 165 & 0 & 11 \\
Ableism & 67 & 22 & 7 & 38 & 0 & 7 \\
Conspiracy Narratives (not AS) & 67 & 8 & 1 & 58 & 0 & 9 \\
Anti-Black Racism & 61 & 18 & 2 & 41 & 0 & 5 \\
Misogyny/Sexism & 54 & 23 & 3 & 28 & 0 & 9 \\
Anti-LGBTQ+ & 47 & 14 & 1 & 32 & 0 & 8 \\
White Supremacy & 32 & 26 & 1 & 5 & 0 & 6 \\
Anti-Immigrant Hate & 22 & 1 & 0 & 21 & 0 & 6 \\
Anti-Arab Racism & 18 & 2 & 0 & 16 & 0 & 6 \\
Anti-Asian Racism & 16 & 5 & 0 & 11 & 0 & 3 \\
Anti-Elitism (that may be coded antisemitism) & 16 & 3 & 0 & 13 & 0 & 6 \\
Anti-Latino/Anti-Hispanic Racism & 7 & 1 & 0 & 6 & 0 & 3 \\
Other Racism(s) & 7 & 2 & 0 & 5 & 0 & 3 \\
Other Hate Ideology (check comments) & 6 & 1 & 0 & 5 & 0 & 4 \\
Anti-White Racism & 1 & 1 & 0 & 0 & 0 & 1 \\
Ageism & 0 & 0 & 0 & 0 & 0 & 0 \\
Anti-Indigenous Racism & 0 & 0 & 0 & 0 & 0 & 0 \\
Anti-Roma Racism/Antiziganism & 0 & 0 & 0 & 0 & 0 & 0 \\
Classism & 0 & 0 & 0 & 0 & 0 & 0 \\
Other Gender/Sexuality-Based Hate & 0 & 0 & 0 & 0 & 0 & 0 \\
Xenophobia & 0 & 0 & 0 & 0 & 0 & 0 \\
\bottomrule
\end{tabular}

\end{adjustbox}
\end{table}

\begin{table}[H]\centering\small\setlength{\tabcolsep}{5pt}
\libcaption{TX-T06}{The 21 supplementary ideology options (stored strings verbatim), with posts carrying each option by split and by ideation (any-I1 or other). Last row: posts with any option.}
\begin{adjustbox}{max width=\linewidth}
\begin{tabular}{@{}r l r r r r r r@{}}
\toprule
& & & & & & \multicolumn{2}{c}{All posts, by ideation} \\
\cmidrule(l){7-8}
\# & Option (stored string) & Train & Val. & Test & All & any-I1 & other \\
\midrule
1 & Anti-Black Racism & 43 & 18 & 0 & 61 & 18 & 43 \\
2 & Anti-Asian Racism & 9 & 7 & 0 & 16 & 5 & 11 \\
3 & Misogyny/Sexism & 41 & 3 & 10 & 54 & 23 & 31 \\
4 & Anti-Latino/Anti-Hispanic Racism & 2 & 3 & 2 & 7 & 1 & 6 \\
5 & \color{black!50}Anti-Indigenous Racism & 0 & 0 & 0 & 0 & 0 & 0 \\
6 & Anti-Arab Racism & 15 & 3 & 0 & 18 & 2 & 16 \\
7 & Islamophobia & 138 & 20 & 31 & 189 & 13 & 176 \\
8 & \color{black!50}Anti-Roma Racism/Antiziganism & 0 & 0 & 0 & 0 & 0 & 0 \\
9 & Other Racism(s) & 6 & 1 & 0 & 7 & 2 & 5 \\
10 & Anti-White Racism & 0 & 0 & 1 & 1 & 1 & 0 \\
11 & \color{black!50}Xenophobia & 0 & 0 & 0 & 0 & 0 & 0 \\
12 & Anti-Immigrant Hate & 13 & 6 & 3 & 22 & 1 & 21 \\
13 & White Supremacy & 25 & 4 & 3 & 32 & 26 & 6 \\
14 & Anti-LGBTQ+ & 36 & 7 & 4 & 47 & 14 & 33 \\
15 & \color{black!50}Other Gender/Sexuality-Based Hate & 0 & 0 & 0 & 0 & 0 & 0 \\
16 & \color{black!50}Ageism & 0 & 0 & 0 & 0 & 0 & 0 \\
17 & \color{black!50}Classism & 0 & 0 & 0 & 0 & 0 & 0 \\
18 & Ableism & 41 & 10 & 16 & 67 & 22 & 45 \\
19 & Anti-Elitism (that may be coded antisemitism) & 15 & 0 & 1 & 16 & 3 & 13 \\
20 & Conspiracy Narratives (not AS) & 33 & 20 & 14 & 67 & 8 & 59 \\
21 & Other Hate Ideology (check comments) & 5 & 0 & 1 & 6 & 1 & 5 \\
\midrule
& Posts with any option (15 of 21 options observed) & 355 & 83 & 76 & 514 & 108 & 406 \\
\bottomrule
\end{tabular}

\end{adjustbox}
\end{table}

\paragraph{Ideation, Categories and Agreement per Label.} Plain I1 posts carry C5 (Israel-Related Antisemitism) most often (36\%). I1a and I1a+ posts rarely carry C6 (4\% and 3\%). These are associations in the released labels; they do not say that any subtype implies a category. Over all any-I1 posts, C2 is the most frequent category at 32.6\% and C6 (Aggressive Speech Acts) the least at 8.4\%.

The binary alpha of each ideation code, treated as selected versus not selected, runs from 0.459 to 0.813. I0 is highest (0.813). Among the antisemitic codes, I1a (0.718), I1 (0.694) and I1a+ (0.684) are close. I1b is lower (0.576). I2 is lowest (0.459, on 53 initial positive posts). So the contextual code, which depends on knowledge outside the text, is the least consistent antisemitic code. The median binary concept alpha is 0.766 and the range is 0.523--1.000. Against Krippendorff's thresholds \citep{krippendorff_content_2019}, 15 concepts reach 0.800 and four fall below 0.667. The four are AS-C5-9 (Israel's Sole Guilt in the Conflict, 0.523), AS-C1-1 (The Other/Foreign, 0.533), AS-C1-6 (Lie and Deceit, 0.539) and AS-C1-8 (Disloyalty/Jewish Loyalty, 0.554). By category, the median concept alpha is highest in C3 (0.847) and lowest in C2 (0.721). Figure~\ref{TX-F07} plots each alpha against the number of initial positive posts. Ten concepts have fewer than 20 such posts; their alphas, including the 1.000 of AS-C3-2 on three posts, have wide intervals. Figure~\ref{TX-F09} gives the full concept co-occurrence matrix: 500 of the 780 concept pairs occur together at least once, and the largest pairs are AS-C1-6 (Lie and Deceit) with AS-C2-3 (Conspiracy Theories), on 98 posts, and AS-C3-4 with AS-C3-5, on 72.

\begin{figure}[H]\centering
\includegraphics[width=0.85\linewidth,height=0.8\textheight,keepaspectratio]{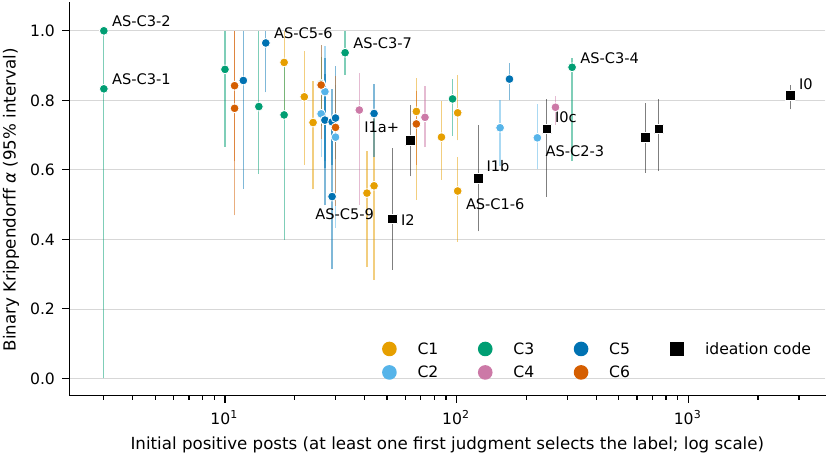}
\libcaption{TX-F07}{Binary Krippendorff's alpha per concept (colored by category) and per ideation code (black squares), with approximate 95\% group-bootstrap intervals, against initial positive posts (log scale).}
\end{figure}

\begin{figure}[H]\centering
\includegraphics[width=1.0\linewidth,height=0.8\textheight,keepaspectratio]{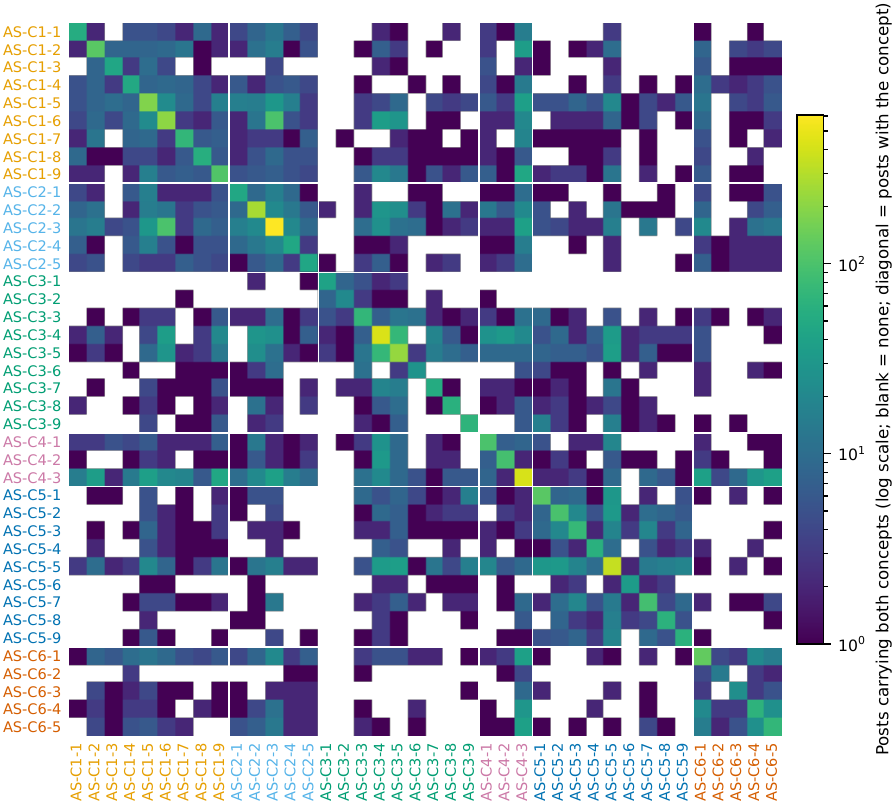}
\libcaption{TX-F09}{Concept co-occurrence among the posts of the dataset. Each cell: posts carrying both concepts (log color scale; blank = none). Diagonal: posts with the concept. Concepts in Lexicon order, labels colored by category.}
\end{figure}

\paragraph{The Two Parts of the Test Split.} The test split holds 951 posts collected earlier and 464 collected later. Table~\ref{CL-T54} gives their platform mix: the earlier posts are mostly TikTok (378), Facebook (315) and Rumble (169), with 33 from X; the later posts are mostly X (357 of 464), then Reddit (38), with no TikTok, Facebook or Rumble posts, and they include 16 AI chat responses. Platform and part are therefore confounded in any comparison of the two parts (Section~\ref{sec:cl-comparison}).

\begin{table}[H]\centering\footnotesize
\libcaption{CL-T54}{Platform mix of the two parts of the test split: posts collected earlier and posts collected later. Positive: gold ideation includes an I1-family code. ``--'': no posts from that platform in that part.}
\begin{adjustbox}{max width=\linewidth}
\begin{tabular}{@{}lrrrrrr@{}}
\toprule
& \multicolumn{3}{c}{Collected earlier (951)} & \multicolumn{3}{c}{Collected later (464)} \\
\cmidrule(lr){2-4}\cmidrule(l){5-7}
Platform & Posts & \% & Positive & Posts & \% & Positive \\
\midrule
\texttt{x} & 33 & 3.5 & 16 & 357 & 76.9 & 246 \\
\texttt{tiktok} & 378 & 39.7 & 98 & -- & -- & -- \\
\texttt{facebook} & 315 & 33.1 & 33 & -- & -- & -- \\
\texttt{rumble} & 169 & 17.8 & 44 & -- & -- & -- \\
\texttt{article} & 48 & 5.0 & 47 & 13 & 2.8 & 12 \\
\texttt{reddit} & 1 & 0.1 & 1 & 38 & 8.2 & 25 \\
\texttt{instagram} & -- & -- & -- & 13 & 2.8 & 7 \\
\texttt{8chan} & -- & -- & -- & 11 & 2.4 & 11 \\
\texttt{youtube} & 4 & 0.4 & 3 & 3 & 0.6 & 3 \\
\texttt{bluesky} & 2 & 0.2 & 0 & 4 & 0.9 & 4 \\
\texttt{qwen} & -- & -- & -- & 5 & 1.1 & 0 \\
\texttt{4chan} & 1 & 0.1 & 0 & 3 & 0.6 & 3 \\
\texttt{chatgpt} & -- & -- & -- & 4 & 0.9 & 0 \\
\texttt{mastodon} & -- & -- & -- & 4 & 0.9 & 3 \\
\texttt{claude} & -- & -- & -- & 3 & 0.6 & 0 \\
\texttt{gemini} & -- & -- & -- & 2 & 0.4 & 0 \\
\texttt{linkedin} & -- & -- & -- & 2 & 0.4 & 1 \\
\texttt{deepseek} & -- & -- & -- & 1 & 0.2 & 0 \\
\texttt{grok} & -- & -- & -- & 1 & 0.2 & 0 \\
\midrule
All & 951 & 100.0 & 242 & 464 & 100.0 & 315 \\
\bottomrule
\end{tabular}

\end{adjustbox}
\end{table}

\subsection{Aggregation and Inclusion}\label{app:ds-aggregation}

The complete source contains 12,270 current annotations. Forty-seven current annotations from two excluded accounts are removed before cohort construction. Platform identities and aliases are folded before aggregation. A post is eligible with one annotator; when multiple current captures exist, every retained capture must match under strict normalized labels, including repeated captures by the same person. No majority vote is substituted. Review state is not an eligibility criterion.

Before agreement and media filters, the source contains 8,056 folded posts. Thirty posts have conflicting strict current labels. Whole-post exclusion applies to 128 posts with missing required archive pointers and six posts with confirmed invalid archive payloads. The resulting corpus contains 7,892 unique posts. Missing, null and empty annotation selections remain distinct in the source processing; an empty selection is not an explicit negative judgement.

Associated media can belong to focal content or captured context. Normalized images are PNG and videos are MP4; animated GIFs are treated as video. The archived inventory retains generation and content-hash verification. The public table has 31 typed fields, including separate text and context, label arrays, native image lists, a nullable lazy-video field and a discussion/duplicate group identifier. Annotation comments and per-label revision history are not part of the public table.

\subsection{Disagreement and Conflict Resolution}\label{app:ds-disagreement}

\paragraph{Annotation-Team Account.} The following description of conflict resolution retains the annotation team's wording.

When two or more annotators assign different labels to the same comment or content, a ‘conflict’ arises in the annotation tool. The disagreements are solved during conflict resolution sessions, which are usually synchronous and done during team meetings where the two disagreeing annotators first observe each other's annotation. Then, if one of the two agrees to the other's interpretation, they adapt their own coding to match it and the conflict is solved. Other annotators are also always allowed to participate, confirm, or reject what is decided. If there is no consensus about the final annotation, other annotators are asked to intervene and make a contribution to reach a more accurate interpretation. The process continues until resolution is found for all ‘conflicts’.

This methodology relies on the rules for annotation established during training and updated throughout the annotation sessions. The basis for all of this is the taxonomy developed by \citet{becker_decoding_2024}, which is adopted using a ``conservative'' filter, meaning that the least problematic (and least hateful) interpretations are favored if a comment can be interpreted in two or more ways. Following this heuristic, AS is not coded if a sentence’s meaning is too vague or if the perceived intention of the user is the only thing that suggests the presence of AS.

Some particularly difficult cases require more discussion time and multiple inputs from all members of the annotation team, while some other annotations are instead resolved within a few seconds since the conflict might have been due to a small error or misunderstanding by one of the annotators. Most often, conflicts are about whether it is needed to add or to remove a single label at the conceptual level. Therefore, the presence of AS is rarely a source of disagreement, while the specific type of AS may be the cause of more differing interpretations.

\paragraph{Historical and Current Disagreement.} The retained-history cohort contains 4,019 posts with judgements from multiple distinct people, before agreement and media exclusions. Of these, 976 (24.3\%) had a strict cross-person conflict at some point (Figure~\ref{DS-F10}). At the snapshot cutoff, 947 of these have matching current judgements and 29 remain conflicting. Of the 947 currently matching historical-conflict posts, 930 meet the included-corpus media criteria. A separate same-person-only current conflict accounts for the thirtieth strict current exclusion.

Revision replay follows receipt time and explicit predecessor links; a superseded version does not add another simultaneous vote. All 2,061 recorded predecessor links resolve, and reconstructed current labels and folded partitions match the frozen source. ``Now matching'' is a current label state; the operational history does not independently certify a documented discussion or correct interpretation for every case.

For each concept, the historical selection-difference rate uses multi-person posts with at least one positive selection for that concept. Its numerator is the number with a cross-person selected/unselected difference in retained history. The unweighted mean across 40 comparable concepts is 35.4\%. This is a mean of label-specific conditional rates, not the percentage of all antisemitic posts with any conflict.

\begin{figure}[H]\centering
\includegraphics[width=1.0\linewidth,height=0.8\textheight,keepaspectratio]{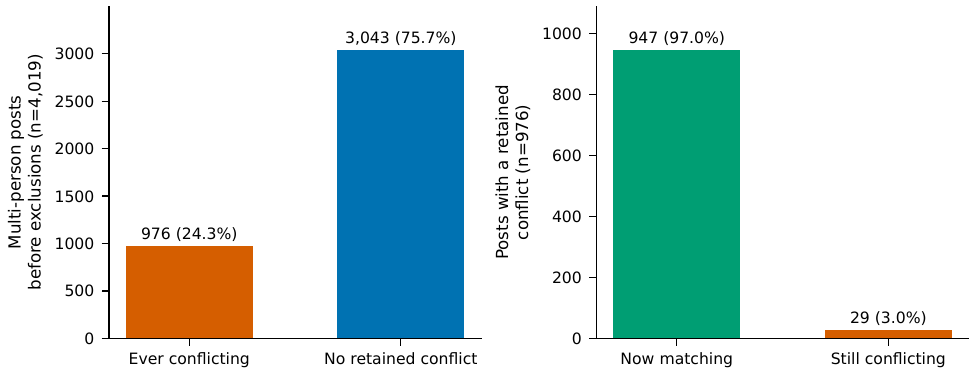}
\libcaption{DS-F10}{Historical conflicts and current outcomes. Left: 976/4,019 pre-filter multi-person posts have a retained strict conflict. Right: 947 now match and 29 remain conflicting. The two panels have different denominators.}
\end{figure}

\subsubsection{Earlier and Later Judgements}

Among 885 included, currently matching posts whose first two distinct annotators had different initial judgements, final complete labels match the earlier annotator in 306 cases (34.6\%), the later annotator in 376 (42.5\%), and neither initial judgement in 203 (22.9\%) (Figure~\ref{DS-F14}). ``Neither'' can include combined or new judgements; exact-match classification does not identify how that outcome was reached.

Among final outcomes that match either initial judgement, the later-annotator share is 55.1\%. A discussion/duplicate-group bootstrap gives an approximate 95\% interval of 47.1--63.1\% (20,000 resamples across 57 observed groups). Submission order is not randomized, and these descriptive associations do not establish a causal presence or absence of resolution bias.

\begin{figure}[H]\centering
\includegraphics[width=1.0\linewidth,height=0.8\textheight,keepaspectratio]{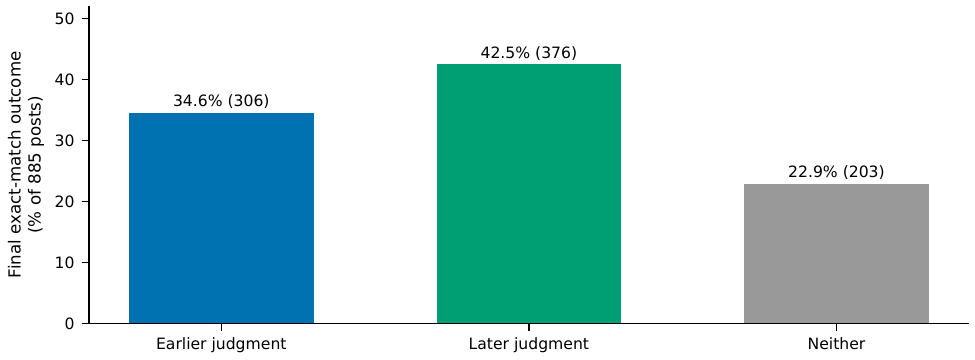}
\libcaption{DS-F14}{Final labels relative to the first two differing judgements, for 885 included posts. This does not measure which annotator was correct.}
\end{figure}

\subsection{Agreement}\label{app:ds-agreement}

Figure~\ref{DS-F15} shows first-judgement observed agreement by judgement dimension (Section~\ref{sec:ds-disagreement}). Table~\ref{DS-T07} gives the binary agreement and support of every ideation code and concept. All alpha coefficients use first retained judgements on the pre-filter multi-person cohort. ``Initial positive posts'' means at least one of those first judgements selects the label. ``Included positive posts'' and ``Included multi-person positives'' use the separate 7,892-post final cohort. Intervals are approximate 95\% group-bootstrap intervals; support counts are not interchangeable across these cohorts.

\begin{figure}[H]\centering
\includegraphics[width=1.0\linewidth,height=0.8\textheight,keepaspectratio]{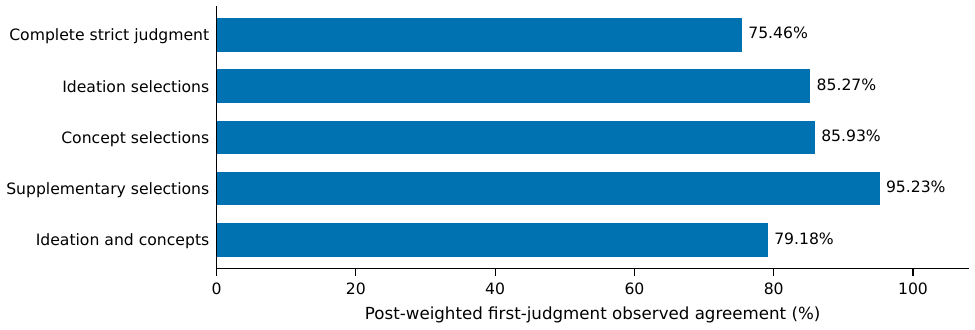}
\libcaption{DS-F15}{First-judgement observed agreement by dimension. Jointly empty selections count as agreement; this measures consistency, not accuracy.}
\end{figure}

\FloatBarrier\begingroup\small\setlength{\LTpre}{6pt}\setlength{\LTcapwidth}{\linewidth}
\begin{longtable}{@{}p{40pt}>{\raggedleft\arraybackslash}p{23pt}>{\raggedleft\arraybackslash}p{48pt}>{\raggedleft\arraybackslash}p{73pt}>{\raggedleft\arraybackslash}p{83pt}>{\raggedleft\arraybackslash}p{95pt}@{}}
\libcaption{DS-T07}{Binary label agreement and support by ideation and concept.}\\
\toprule
Label & Alpha & 95\% interval & Initial positive posts & Included positive posts & Included multi-person positives \\
\midrule
\endfirsthead
\toprule
Label & Alpha & 95\% interval & Initial positive posts & Included positive posts & Included multi-person positives \\
\midrule
\endhead
\multicolumn{6}{@{}l@{}}{\emph{Ideation codes}} \\
I0 & 0.813 & 0.774–0.844 & 2,768 & 4,450 &  \\
I0c & 0.718 & 0.523–0.804 & 245 & 562 &  \\
I1 & 0.694 & 0.591–0.791 & 652 & 1,153 &  \\
I1a & 0.718 & 0.596–0.803 & 746 & 1,400 &  \\
I1a+ & 0.684 & 0.581–0.787 & 63 & 189 &  \\
I1b & 0.576 & 0.423–0.728 & 124 & 169 &  \\
I2 & 0.459 & 0.313–0.664 & 53 & 62 &  \\
\midrule
\multicolumn{6}{@{}l@{}}{\emph{Concepts}} \\
AS-C1-1 & 0.533 & 0.320–0.653 & 41 & 53 & 28 \\
AS-C1-2 & 0.764 & 0.685–0.872 & 101 & 119 & 76 \\
AS-C1-3 & 0.736 & 0.544–0.856 & 24 & 44 & 20 \\
AS-C1-4 & 0.810 & 0.614–0.943 & 22 & 48 & 24 \\
AS-C1-5 & 0.694 & 0.572–0.797 & 86 & 180 & 64 \\
AS-C1-6 & 0.539 & 0.393–0.637 & 101 & 204 & 70 \\
AS-C1-7 & 0.909 & 0.761–1.000 & 18 & 70 & 16 \\
AS-C1-8 & 0.554 & 0.283–0.748 & 44 & 56 & 43 \\
AS-C1-9 & 0.768 & 0.514–0.865 & 67 & 107 & 60 \\
AS-C2-1 & 0.761 & 0.638–0.960 & 26 & 47 & 19 \\
AS-C2-2 & 0.721 & 0.611–0.800 & 154 & 263 & 122 \\
AS-C2-3 & 0.692 & 0.602–0.788 & 223 & 607 & 165 \\
AS-C2-4 & 0.825 & 0.625–0.956 & 27 & 46 & 22 \\
AS-C2-5 & 0.694 & 0.433–0.843 & 30 & 44 & 23 \\
AS-C3-1 & 0.833 & -0.000–1.000 & 3 & 40 & 2 \\
AS-C3-2 & 1.000 & 1.000–1.000 & 3 & 21 & 3 \\
AS-C3-3 & 0.847 & 0.727–0.926 & 26 & 70 & 25 \\
AS-C3-4 & 0.895 & 0.625–0.922 & 315 & 423 & 297 \\
AS-C3-5 & 0.804 & 0.698–0.860 & 96 & 223 & 92 \\
AS-C3-6 & 0.782 & 0.589–1.000 & 14 & 27 & 12 \\
AS-C3-7 & 0.937 & 0.874–1.000 & 33 & 52 & 33 \\
AS-C3-8 & 0.758 & 0.399–0.923 & 18 & 59 & 15 \\
AS-C3-9 & 0.889 & 0.667–1.000 & 10 & 64 & 10 \\
AS-C4-1 & 0.751 & 0.665–0.842 & 73 & 100 & 62 \\
AS-C4-2 & 0.772 & 0.500–0.880 & 38 & 91 & 35 \\
AS-C4-3 & 0.780 & 0.730–0.811 & 267 & 416 & 232 \\
AS-C5-1 & 0.762 & 0.638–0.848 & 44 & 117 & 38 \\
AS-C5-2 & 0.743 & 0.604–0.877 & 27 & 97 & 22 \\
AS-C5-3 & 0.743 & 0.498–0.923 & 27 & 74 & 20 \\
AS-C5-4 & 0.738 & 0.614–0.833 & 29 & 58 & 23 \\
AS-C5-5 & 0.861 & 0.800–0.907 & 169 & 344 & 156 \\
AS-C5-6 & 0.965 & 0.823–1.000 & 15 & 34 & 15 \\
AS-C5-7 & 0.749 & 0.630–0.899 & 30 & 90 & 28 \\
AS-C5-8 & 0.857 & 0.545–1.000 & 12 & 62 & 11 \\
AS-C5-9 & 0.523 & 0.314–0.749 & 29 & 60 & 17 \\
AS-C6-1 & 0.732 & 0.615–0.826 & 67 & 131 & 56 \\
AS-C6-2 & 0.777 & 0.469–1.000 & 11 & 14 & 7 \\
AS-C6-3 & 0.842 & 0.624–1.000 & 11 & 24 & 11 \\
AS-C6-4 & 0.844 & 0.689–0.958 & 26 & 63 & 22 \\
AS-C6-5 & 0.722 & 0.497–0.871 & 30 & 70 & 18 \\
\bottomrule
\end{longtable}

\endgroup

\subsection{Krippendorff's Alpha}\label{app:ds-alpha}

Krippendorff's alpha \citep{krippendorff_content_2019} adjusts observed disagreement for disagreement expected from the observed category distribution. Nominal distances treat different categories as equally different; no ordering or severity distance is imposed. For the three complete-judgement summaries (Table~\ref{DS-T06}), each exact selection combination is a nominal category. Binary analyses separately treat each ideation or concept as selected versus unselected, preserving missing values as missing (Figures~\ref{DS-F17} and~\ref{DS-F18}).

An alpha of 1 represents perfect observed agreement, 0 agreement at the measure's chance baseline, and negative values disagreement beyond that baseline. Alpha is not a percentage correct or a direct estimate of label validity. These intervals use 5,000 resamples of 171 observed discussion components joined by the recorded duplicate links where available; they describe uncertainty under that grouping assumption.

The median binary per-concept alpha is 0.766, with a range of 0.523--1.000 across 40 concepts. This median is a summary of separate coefficients, not a single dataset reliability coefficient. The seven binary ideation coefficients range from 0.459 to 0.813. Rare positive selections can yield unstable or deceptively perfect estimates: AS-C3-2 has alpha 1.000 with positive selections on only three initial-judgement posts. Its bootstrap interval is conditionally 1.000--1.000, while 652 resamples have no category variation and an undefined coefficient.

\begin{table}[H]\centering\small
\libcaption{DS-T06}{Krippendorff's nominal alpha with approximate 95\% group-bootstrap intervals.}
\begin{adjustbox}{max width=\linewidth}
\begin{tabular}{llr}
\toprule
Judgement dimension & Alpha & Approx. 95\% interval \\
\midrule
Complete strict judgement & 0.620 & 0.568–0.665 \\
Exact ideation set & 0.730 & 0.666–0.781 \\
Exact concept set & 0.718 & 0.670–0.758 \\
\bottomrule
\end{tabular}

\end{adjustbox}
\end{table}

\begin{figure}[H]\centering
\includegraphics[width=1.0\linewidth,height=0.8\textheight,keepaspectratio]{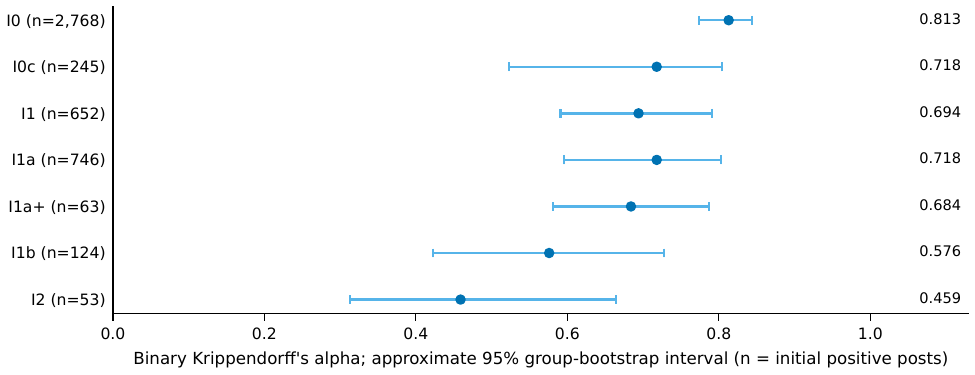}
\libcaption{DS-F17}{Binary agreement for each ideation. Each code is analyzed separately as selected versus unselected across the pre-filter first-judgement cohort. Error bars are approximate 95\% group-bootstrap intervals. Overlapping ideation selections are retained.}
\end{figure}

\begin{figure}[H]\centering
\includegraphics[width=1.0\linewidth,height=0.8\textheight,keepaspectratio]{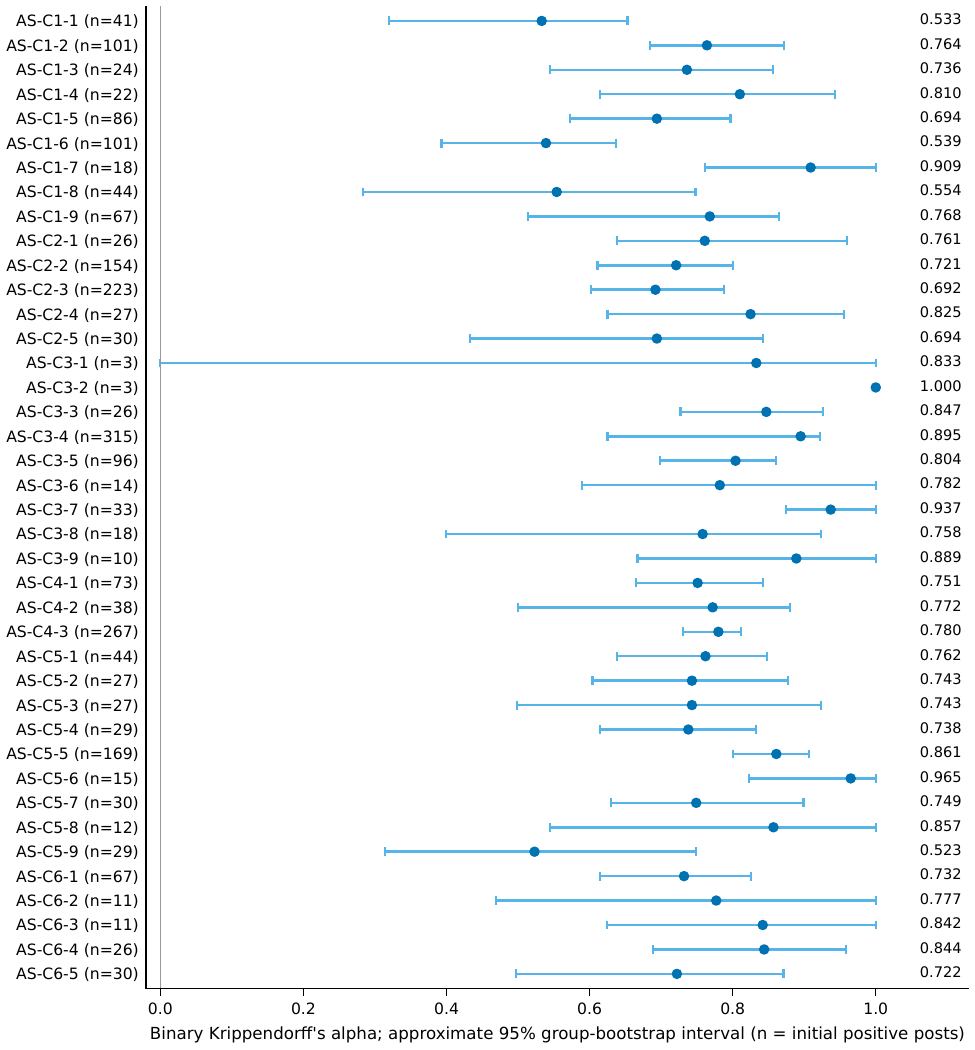}
\libcaption{DS-F18}{Binary agreement for each of the 40 concepts (selected versus unselected), with approximate 95\% group-bootstrap intervals. Perfect coefficients on sparse labels do not establish certainty.}
\end{figure}

\subsection{Cohen's Kappa}\label{app:ds-kappa}

Cohen's kappa \citep{cohen_coefficient_1960} is calculated separately for each fixed pair of people on their shared first-judgement posts (Table~\ref{DS-T08}). Different pairs are not pooled into a single coefficient. For the five pairs sharing at least 100 posts, strict-judgement kappa ranges from 0.455 to 0.699. Their case mixes and sample sizes differ, so pair scores do not isolate individual annotator performance. Pair identifiers are anonymous within this analysis.

\begin{table}[H]\centering\small
\libcaption{DS-T08}{Pair-specific Cohen's kappa on shared posts.}
\begin{adjustbox}{max width=\linewidth}
\begin{tabular}{lrrrr}
\toprule
Pair & Shared posts & Strict kappa & Ideation-set kappa & Concept-set kappa \\
\midrule
1 / 2 & 692 & 0.525 & 0.581 & 0.672 \\
1 / 3 & 3 & 0.000 & Undefined & 0.000 \\
1 / 4 & 22 & 0.532 & 0.837 & 0.532 \\
1 / 5 & 1531 & 0.699 & 0.841 & 0.766 \\
2 / 3 & 495 & 0.455 & 0.502 & 0.486 \\
2 / 5 & 51 & 0.601 & 0.589 & 0.849 \\
3 / 4 & 397 & 0.598 & 0.692 & 0.673 \\
3 / 5 & 890 & 0.588 & 0.699 & 0.737 \\
4 / 5 & 2 & 0.333 & 0.333 & 1.000 \\
\bottomrule
\end{tabular}

\end{adjustbox}
\end{table}

\subsection{Annotation-Team Accounts of Interpretation}\label{app:ds-interpretation}

The following passages retain the annotation team's wording. They describe interpretation and coding experience; they are not additional computed findings or claims that every recorded disagreement has one of these causes. These are included to explain examples of particularly difficult boundary cases and how our team went about them.

\paragraph{Calls for Boycott of Israel / Support for BDS.} This is the most politically contested label in the scheme. Annotators bring different views on BDS itself, and those views match a real split among definitions. Some institutions treat BDS as antisemitic; the German Bundestag passed a resolution saying so in 2019. The Jerusalem Declaration on Antisemitism, by contrast, says boycotts of Israel are not in and of themselves antisemitic. An annotator who sees BDS as legitimate nonviolent protest may resist applying a label that sits inside an antisemitism taxonomy, even when the concept is clearly present.

Scope adds more disagreement. A boycott of settlement goods, of the whole state, of Israeli academics, and of Jewish-owned businesses are very different things. So too are a personal statement (“I’m not buying from them anymore”), an explicit call to action, and a neutral report that a campaign exists.

Another layer is added if the interpretation considers if the message calls for a boycott of collaboration with Jewish companies in response to a specific policy, or if it is meant to call for an indefinite boycott against the whole state of Israel, regardless of political changes.

\paragraph{Israel’s Sole Guilt in the Conflict.} The key word is ‘sole’, and most comments don’t state it. Annotators have to decide whether one-sided blame implies exclusive blame. For example, does a comment blaming Israel for a particular airstrike count? Does leaving out Hamas or other actors count? The threshold is a judgement of degree, and judgements of degree are where agreement breaks down.

In addition to this, depictions of Israel as the all-powerful, nuclear-armed occupying state against a vulnerable, inoffensive, and occupied Palestine can evoke the concept of sole guilt because they are portrayed as the only one party with agency. Describing Israel as the only actor in the conflict with the ability to end the conflict --- or to have rejected peace deals --- may generate this reading too.

Annotators’ own views of the conflict also shape what looks “one-sided.” Something that reads as a fair description of a specific event to one person reads as a total blame narrative to another. The label also overlaps with neighboring categories such as double standards, demonization, and the genocide accusation.

\paragraph{Jewish Privilege / “Free Pass”.} This concept usually appears in coded form (“funny how some people can never be criticized,” “if any other country did this…”). Annotators must first work out who “they” are, then whether the claim is that Jews as a group are exempt from normal rules.

There is also a factual gray zone. Statements about Israel receiving diplomatic cover from allies, such as US vetoes at the UN, can be read as geopolitical observation or as the privilege trope. The category also overlaps heavily with Taboo of Criticism, Double Standard, Instrumentalization of Antisemitism, and Influence. Two annotators can agree a comment is antisemitic and still disagree on which of these labels fits.

\paragraph{Curses.} This is a speech-act label, so the problem is form rather than content. The boundaries between a curse, an insult, a threat, and a death wish are often blurry. Expressions like “damn Israel,” “f*** Zionists,” “God will punish them,” or “may they rot” could each go into more than one bucket.

Cultural and linguistic variation makes it worse. Many languages use religious or conventional malediction formulas that native speakers hear as routine and others hear as hostile, so annotators from different backgrounds split. There is also the question of the intended target: is the curse aimed at Jews, Israel, the Israeli government, or another commenter in the thread?

\paragraph{Self-Victimization.} The name itself causes confusion, because “self” is ambiguous. In this framework the concept sits among the power tropes. It covers speakers who present themselves or their in-group as victims of Jewish power, for example being silenced, persecuted, or punished for speaking out. Annotators often mix it up with a different idea, the trope that Jews “play the victim,” which is closer to the Instrumentalization or Relativization categories.

Even when the definition is clear, the label depends on perspective rather than keywords. A general complaint about censorship or “cancel culture” only qualifies if the implied oppressor is Jewish or a supposed Jewish lobby, and that is usually left unstated. Because self-victimization relies on Jewish power tropes, it also overlaps heavily with Power, Conspiracy, Taboo of Criticism, and Jewish Privilege/The “Free Pass”.

\paragraph{Disloyalty / Jewish Loyalty.} The classic form is the dual-loyalty accusation, but online comments rarely say it outright. Critiques of politicians or lobbying (“Congress works for Israel, not Americans”) can be read as policy criticism of foreign influence or as the disloyalty trope. Which reading applies often depends on whether the targets are Jewish, and annotators may not know.

The “Jewish loyalty” side, the claim that Jews are loyal mainly to one another, is more vague and overlaps with Influence and Holding Jews Collectively Responsible for Israel’s Actions. Neutral discussion of diaspora attachment to Israel can also be mislabeled.

The direction of the accusation represented a further source of disagreement, then was mostly solved. The initial taxonomy treated this label mainly as an accusation by non-Jewish speakers that Jews are loyal only to other Jews and/or disloyal to any country besides Israel. Comments on Chuck Schumer’s Yom Kippur post, along with a few other cases, showed that the trope can also be inverted: Schumer was called a traitor to Jewish people for supporting a Muslim Senate candidate. Some of these commenters were not Jewish themselves, yet they took for granted that a Jewish person’s first loyalty belongs to other Jews and attacked him for acting differently. We came to treat these as instances of the same Jewish Loyalty/Disloyalty trope, framed from the opposite side, but annotators working from the original definition could easily miss them.

\paragraph{Lie and Deceit.} This is probably the most common accusation in conflict-related comment sections. “Israel lies,” “IDF propaganda,” and disputes over casualty figures appear constantly. The annotator must separate a specific claim that a particular statement is false, which may be legitimate or even accurate, from the essentializing trope that Jews or Israelis are inherently deceitful.

Here annotators’ disagreements about the underlying facts leak directly into labeling. If one annotator believes a disputed claim really was false and another doesn’t, they will read the same comment differently. Fact-checking and conflict resolution discussions solve these disagreements. The label also overlaps with Conspiracy and Instrumentalization of the Holocaust.

\paragraph{Counterspeech and Overlapping Interpretations.} Counterspeech has generated some conflict since we had to clearly establish what constituted counterspeech and what was simply absence of AS in specific contexts. Insulting or mocking the author of a comment containing antisemitism did not constitute counter-speech per se, which was instead assigned to active rejection/refutation of the AS messages.

Many of the labels contain elements of other categories within them. For example, it is difficult to draw the line between Lie and Deceit and Conspiracy. We ultimately try to code conservatively. When a commenter openly laments the deceitful nature of Jewish people we will code, ``Lie and Deceit.'' When we see someone call the Dubai hijacking a ``false flag'' we would label it ``Conspiracy.''

Another complicating factor is that our understanding of the likely intent behind a comment might lead us to draw more than one label, but this meaning might be more intuition than a clear example of a given category.

\FloatBarrier
\section{Classifier}\label{app:classifier}
\subsection{Scoring}\label{app:cl-scoring}

Table~\ref{CL-T02} defines every score used for the classifiers. Test scores are post-level, not annotation-level. The validation pass inside the training job counted true positives, false positives and false negatives per ideation code and did not keep per-post predictions, so a validation ``binary'' figure is the sum of those counts over I1, I1a, I1a+ and I1b. Under that sum, a post with gold I1b and predicted I1 is a false positive and a false negative; as binary F1 it is a true positive.

This matters when reading validation against test. For the 27B, post-level binary F1 is 0.9574 on train and 0.9497 on test, while the code-level validation figure is 0.7694. Recomputed at code level, the 27B scores 0.8729 on train and 0.8757 on test. The rest of the gap comes from the make-up of the splits. At code level the 27B scores 0.7667 on the 951 test posts collected earlier, which matches its 0.7694 on validation, and 0.9605 on the 464 collected later. The later posts are dominated by I1a, the code the models predict best: I1a is 74\% of their I1-family codes, against 37\% in validation and 53\% in the earlier test posts. I1b, which no model predicts correctly on validation, makes up 35 of the 387 validation family codes and only 2 of the 315 codes of the later test posts. For the 4B and 12B a residual remains: 0.7762 on validation against 0.8305 on the earlier test posts for the 4B, and 0.7318 against 0.7763 for the 12B.

\begin{table}[H]\centering\small
\libcaption{CL-T02}{Scoring definitions. Test scores use one shared scorer; validation scores come from the training code's own counters.}
\begin{adjustbox}{max width=\linewidth}
\begin{tabular}{>{\raggedright\arraybackslash}p{3.2cm}>{\raggedright\arraybackslash}p{10.8cm}}
\toprule
Quantity & Definition used in this section \\
\midrule
Binary F1 & Positive-class F1 of any-I1. Gold is positive when the ideation set intersects \{I1, I1a, I1a+, I1b\}; a prediction is positive when the parsed ideation set intersects the same family. One decision per post. \\
Invalid output & A generation that does not parse as JSON with exactly the expected keys and in-taxonomy codes. Scored as an empty prediction (negative, no concepts) and kept in the denominator. \\
Concept micro F1 & tp, fp and fn summed over the 40 concept cells of every post. \\
Concept macro F1 & Unweighted mean of per-concept F1 over concepts with test support $>0$; a supported concept never predicted scores 0. No interval. \\
95\% interval & Percentile bootstrap over posts, 10,000 resamples. Paired differences reuse identical resamples. \\
Exact three-array match & Share of posts whose predicted sets equal gold on all three fields, including the supplementary ideology labels. Invalid outputs fail. \\
Code-level I1-family F1 & tp, fp and fn summed over the four codes I1, I1a, I1a+ and I1b. A post can add several counts. This is what the training code's validation pass stores; it is not binary F1. \\
Coverage & Valid outputs divided by cohort size. \\
\bottomrule
\end{tabular}

\end{adjustbox}
\end{table}

\subsection{Safeguards}\label{app:cl-safeguards}

The label space carries a short list of interpretive safeguards, which the prompts place before classification (Table~\ref{TX-T16}). For antisemitism there are six. S1 (benefit of the doubt) resolves ambiguity toward I0. S2 (meaning, not intent) and S6 (intra-community discourse) direct attention to what the text means, not who wrote it or why. S3 (specific versus essentialized) separates claims about specific events from claims about a group. S4 and S5 set limits for the two most contested areas: criticism of Israel and anti-capitalism. The safeguards are part of the label space's documentation, not labels; no field records which safeguard an annotator applied.

\begin{table}[H]\centering\footnotesize
\libcaption{TX-T16}{Six interpretive safeguards for antisemitism classification (verbatim).}
\begin{adjustbox}{max width=\linewidth}
\begin{tabular}{@{}l p{0.19\linewidth} p{0.64\linewidth}@{}}
\toprule
& Safeguard & Text (verbatim) \\
\midrule
\multicolumn{3}{@{}l}{\textit{Apply these interpretive safeguards before classifying:}}\\
S1 & Benefit of the doubt & where more than one coherent interpretation is possible, classify as I0 (Not AS). \\
S2 & Meaning, not intent & code what the discourse means, not what the speaker intended. Unconsciously produced antisemitic meanings are still antisemitic. \\
S3 & Specific vs essentialised & specific, time- or spatially-limited claims are less likely antisemitic; generalised or essentialised claims with no limitation are more likely. Being wrong is not the same as being antisemitic. \\
S4 & Criticism of Israel is not antisemitism & code only when critique essentialises Israel, denies its right to exist, applies double standards, or demonises through antisemitic tradition. Do not code specific policy criticism. \\
S5 & Anti-capitalism is not antisemitism & code only when Jews are specifically identified with capitalism, when critique uses antisemitic imagery, or when 'elite' is a coded reference to Jews. \\
S6 & Intra-community discourse & code the frame, not the speaker. \\
\bottomrule
\end{tabular}
\end{adjustbox}
\end{table}

\subsection{Hyperparameters}\label{app:cl-hparams}

Table~\ref{CL-T06} gives every setting of the recipe per model. The three columns are identical by design.

\begin{table}[H]\centering\footnotesize
\libcaption{CL-T06}{Hyperparameters per model, read from each run's recorded recipe. The three columns are identical by design.}
\begin{adjustbox}{max width=\linewidth}
\begin{tabular}{lp{3.4cm}p{3.4cm}p{3.4cm}}
\toprule
Setting & AH Qwen3.8-27B & AH Qwen3.5-4B & AH Gemma4-12B \\
\midrule
Epochs & 3 & 3 & 3 \\
Microbatch (posts) & 1 & 1 & 1 \\
Gradient accumulation & 16 & 16 & 16 \\
Learning rate & 0.0002 & 0.0002 & 0.0002 \\
LR schedule (no warm-up) & constant & constant & constant \\
Optimizer & AdamW (fused) & AdamW (fused) & AdamW (fused) \\
Weight decay & 0 & 0 & 0 \\
Max grad norm & 0.3 & 0.3 & 0.3 \\
Seed (also data seed) & 42 & 42 & 42 \\
Admission limit (tokens) & 16,384 & 16,384 & 16,384 \\
Packing & no & no & no \\
Base quantization & NF4 & NF4 & NF4 \\
Double quantization & yes & yes & yes \\
Compute dtype & bfloat16 & bfloat16 & bfloat16 \\
Quant storage dtype & bfloat16 & bfloat16 & bfloat16 \\
Attention & scaled dot-product & scaled dot-product & scaled dot-product \\
Gradient checkpointing & on & on & on \\
Loss & negative log-likelihood, in chunks & negative log-likelihood, in chunks & negative log-likelihood, in chunks \\
Loss mask & exact prompt prefix & exact prompt prefix & exact prompt prefix \\
LoRA rank & 16 & 16 & 16 \\
LoRA alpha & 16 & 16 & 16 \\
LoRA dropout & 0.05 & 0.05 & 0.05 \\
Vision tower frozen & yes & yes & yes \\
Thinking mode & no & no & no \\
Max new tokens (validation) & 256 & 256 & 256 \\
Checkpoint every (steps) & 16 & 16 & 16 \\
Local checkpoints kept & 2 & 2 & 2 \\
Validation NLL cadence & epoch & epoch & epoch \\
Train posts per epoch & 5,395 & 5,395 & 5,395 \\
Train posts in the dataset & 5,432 & 5,432 & 5,432 \\
LoRA targets & every linear layer of the language model & every linear layer of the language model & every linear layer of the language model \\
Steps per epoch / total & 338 / 1,014 & 338 / 1,014 & 338 / 1,014 \\
Video frames & $\min(64,\max(8,\lceil d\rceil))$ & $\min(64,\max(8,\lceil d\rceil))$ & $\min(64,\max(8,\lceil d\rceil))$ \\
Audio & ignored & ignored & ignored \\
Test decoding & greedy, 256 new tokens & greedy, 256 new tokens & greedy, 256 new tokens \\
\bottomrule
\end{tabular}

\end{adjustbox}
\end{table}

\subsection{Runs}\label{app:cl-runs}

Figure~\ref{CL-D01} shows the training pipeline, from the dataset to the scored test predictions. GPU time for the three finetunes came to \$110.19: \$89.74 for training across all rounds and \$20.45 for the test evaluations. Figure~\ref{CL-F02} shows the training loss per step with the resume points marked.

\begin{figure}[H]\centering
\includegraphics[width=1.0\linewidth,height=0.8\textheight,keepaspectratio]{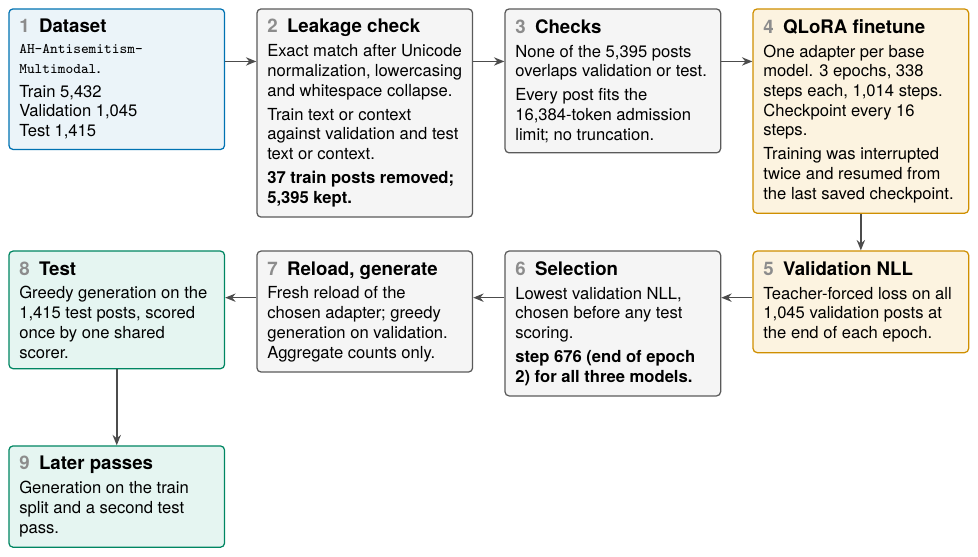}
\libcaption{CL-D01}{Training pipeline, from the published dataset to the scored test predictions.}
\end{figure}

\begin{figure}[H]\centering
\includegraphics[width=1.0\linewidth,height=0.8\textheight,keepaspectratio]{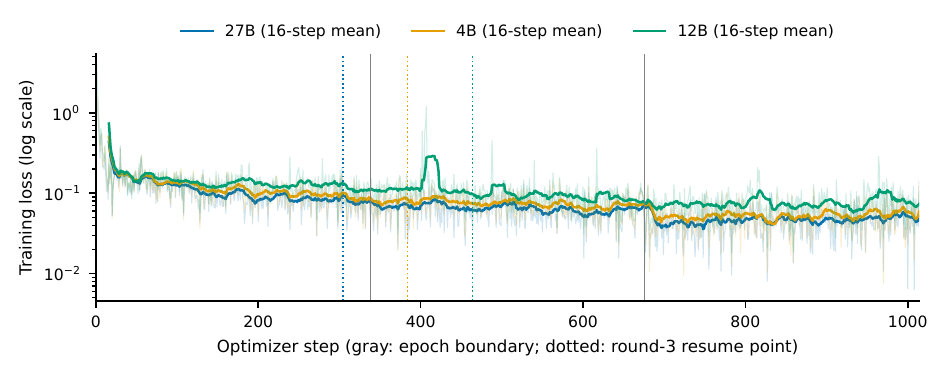}
\libcaption{CL-F02}{Training loss per optimizer step, with a 16-step running mean. Solid vertical lines mark epoch ends (steps 338 and 676); dotted lines mark the points at which training was resumed (304, 384, 464).}
\end{figure}

\subsection{Finetuned Model Results}\label{app:cl-results}

The models differ more in recall than in precision (Figure~\ref{CL-F19}); the same pattern holds on train, where recall is 0.948, 0.904 and 0.780.

\begin{figure}[H]\centering
\includegraphics[width=1.0\linewidth,height=0.8\textheight,keepaspectratio]{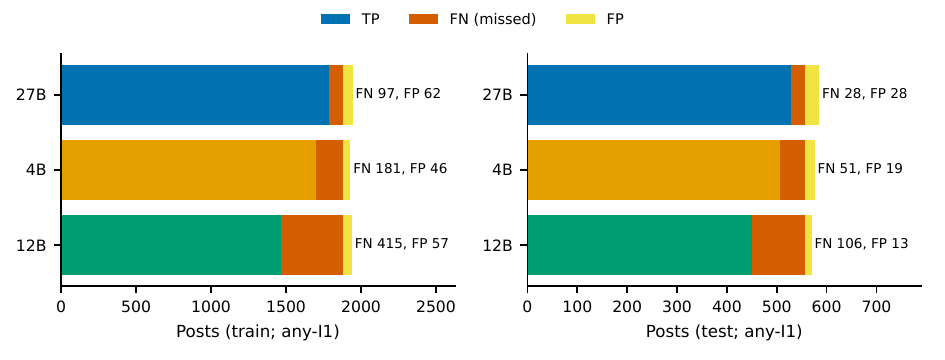}
\libcaption{CL-F19}{Binary true positives, false negatives and false positives on train and test.}
\end{figure}

\paragraph{Ideation Codes.} I1a and I0 are predicted well; rare codes are not (Figure~\ref{CL-F11}). No model predicted I1b correctly on test (25 gold) or validation (35 gold). The 27B predicted I1b once on test; the others never did. The 12B never predicted I1a+ or I2.

\begin{figure}[H]\centering
\includegraphics[width=1.0\linewidth,height=0.8\textheight,keepaspectratio]{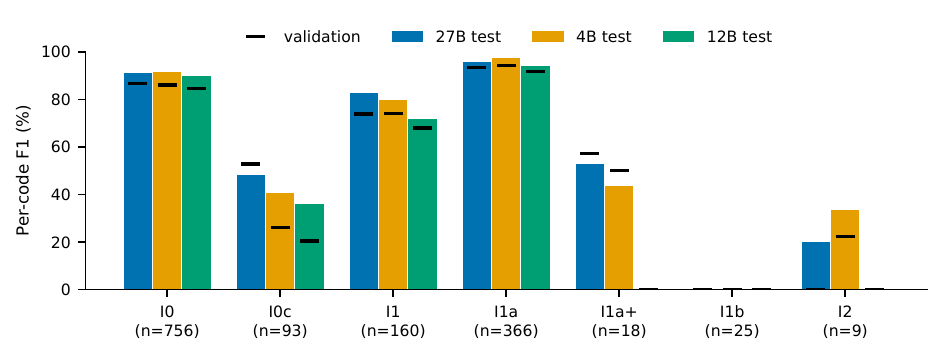}
\libcaption{CL-F11}{Per-code ideation F1 on test. Support (gold count) is given under each code.}
\end{figure}

\paragraph{Concepts.} All 40 concepts have at least one positive test post, but 18 have fewer than 10, so per-concept F1 is noisy for almost half the taxonomy. The 27B never predicts 3 concepts, the 4B 6 and the 12B 9; each of these concepts has test support, so each scores 0. Concepts scoring 0 for any reason number 8, 11 and 16. Several concepts are over-predicted: the 27B predicts 9 concepts at least twice as often as they occur (with at least 10 predictions), the 4B 6 and the 12B 8. By category, Secondary Antisemitism (C3) and Israel-Related Antisemitism (C5) score best for the 27B (0.583 and 0.585) and the 4B (0.537 and 0.500); for the 12B, C3 is best (0.449). Further Post-Holocaust Categories (C4) scores worst for every model, and Classic Antisemitism (C1) next worst for the 27B and 4B (Figure~\ref{CL-F10}). Figure~\ref{CL-F20} sets per-concept F1 on train against test, and Table~\ref{CL-T23} gives the full per-concept results.

\begin{figure}[H]\centering
\includegraphics[width=1.0\linewidth,height=0.8\textheight,keepaspectratio]{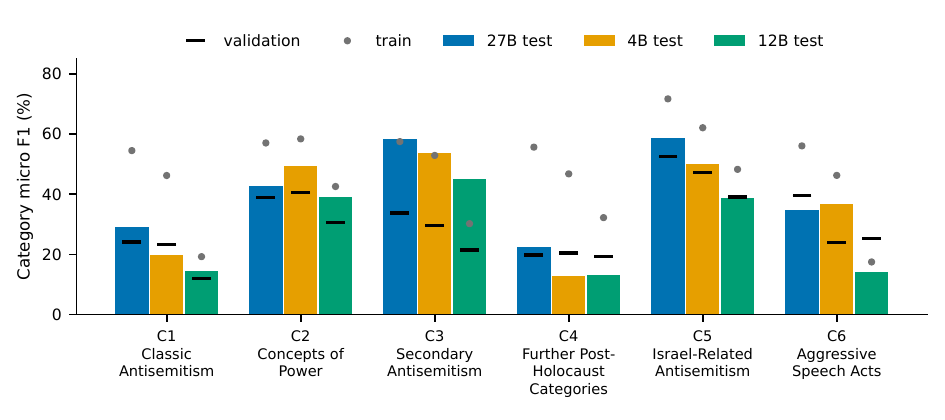}
\libcaption{CL-F10}{Concept micro F1 within each of the six Lexicon categories: test bars, with validation and train markers.}
\end{figure}

\begin{figure}[H]\centering
\includegraphics[width=1.0\linewidth,height=0.8\textheight,keepaspectratio]{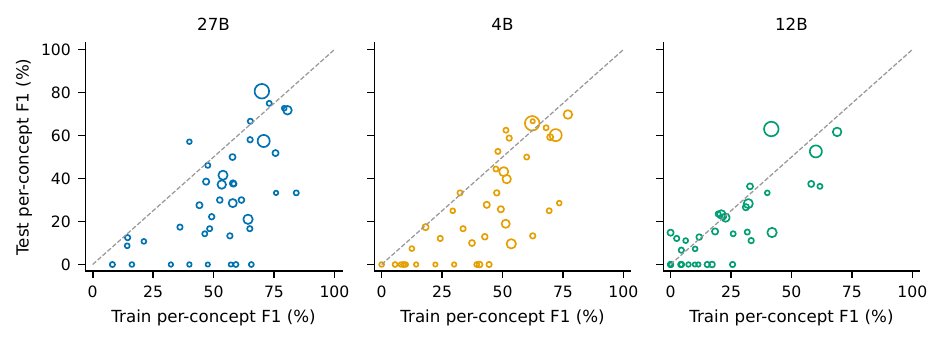}
\libcaption{CL-F20}{Per-concept F1 on train against test. Marker area grows with test support. Points below the diagonal score lower on test.}
\end{figure}

\subsection{Models Compared, Cost and Latency}\label{app:cl-compared}

Table~\ref{CL-T30} identifies each model of the comparison and Table~\ref{CL-T31} states how it was asked. Table~\ref{CL-T41} gives cost per 1,000 posts and median (p50) and 95th-percentile (p95) latency, each with its basis. The bases differ and are not directly comparable. For the finetunes and CoPE-B-S1 the figure is GPU time at list price (an H200 for the 27B and an A100 for the rest): an estimate of running our own server, not a bill. For Opus and Astra it is the provider's token cost recorded per request. For Luna, Jev and Clef Omni it is the charge reported for each request. For Nemotron and CoPE-B-A4B nothing was billed or measured. CoPE-B-A4B needs 48 calls per post; a call takes about 0.3 seconds, but in our run rate limits stretched the calls for one post to over a minute in total. Figures~\ref{CL-F36} and~\ref{CL-F37} plot binary F1 on text-only posts against cost and latency.

\begin{table}[H]\centering\footnotesize
\libcaption{CL-T30}{Models compared: developer, model identifier, route and inputs. Video frames for the finetunes are $\min(64,\max(8,\lceil\text{duration in s}\rceil))$.}
\begin{tabularx}{\linewidth}{@{}>{\raggedright\arraybackslash}p{2.6cm}>{\raggedright\arraybackslash}p{1.9cm}>{\raggedright\arraybackslash}X>{\raggedright\arraybackslash}p{3.2cm}>{\raggedright\arraybackslash}p{2.8cm}@{}}
\toprule
Model & Developer & Model identifier & Route and host & Inputs used \\
\midrule
AH Qwen3.8-27B & AddressHate (base: Qwen) & \nolinkurl{Qwen/Qwen3.8-27B} + LoRA adapter & Self-hosted, 1$\times$H200 & text, context, images, 8--64 video frames; no audio \\
AH Qwen3.5-4B & AddressHate (base: Qwen) & \nolinkurl{Qwen/Qwen3.5-4B} + LoRA adapter & Self-hosted, 1$\times$A100 & as above \\
AH Gemma4-12B & AddressHate (base: Google) & \nolinkurl{google/gemma-4-12B-it} + LoRA adapter & Self-hosted, 1$\times$A100 & as above \\
\addlinespace
Claude Opus 5.5 & Anthropic & \nolinkurl{claude-opus-5-5} & Anthropic Messages API, called directly & text, context, images, 4 sampled video frames \\
GPT-6 Astra & OpenAI & \nolinkurl{gpt-6-astra} & OpenAI Responses API, called directly & as above \\
Nemotron 3.5 Super VL & NVIDIA & \nolinkurl{nvidia/nemotron-3.5-super-vl-120b-a12b} & NVIDIA API Catalog, chat completions & text, context, one image; no video, no multi-image posts \\
\addlinespace
GPT-6 Luna Decisions & OpenAI & \nolinkurl{openai/gpt-6-luna-decisions} & OpenRouter Decisions (alpha), provider pinned, fallbacks off & text, context, images, up to 4 video frames \\
Jev 1.14 & TypeSafe & \nolinkurl{typesafe/jev-1.14} & as above & as above \\
Clef Omni & Cloudflare & \nolinkurl{cloudflare/clef-omni} & as above & as above \\
\addlinespace
CoPE-B-S1 & Zentropi & \nolinkurl{zentropi-ai/cope-b-s1} & Self-hosted SGLang server, A100 & text and context only \\
CoPE-B-A4B & Zentropi & \nolinkurl{cope-b-a4b} & Zentropi hosted API & text and context only \\
\bottomrule
\end{tabularx}

\end{table}

\begin{table}[H]\centering\footnotesize
\libcaption{CL-T31}{How each model was asked, test run date, cohort and valid outputs. Invalid outputs (parse failures, HTTP errors, unsupported inputs) are scored as empty predictions and kept in the denominator.}
\begin{tabularx}{\linewidth}{@{}>{\raggedright\arraybackslash}p{2.5cm}>{\raggedright\arraybackslash}X>{\raggedright\arraybackslash}p{3.3cm}>{\raggedright\arraybackslash}p{1.55cm}>{\raggedright\arraybackslash}p{1.5cm}>{\raggedright\arraybackslash}p{1.2cm}@{}}
\toprule
Model & Instruction or policy & Decoding and decision & Test run & Cohort & Valid \\
\midrule
AH Qwen3.8-27B & Training prompt & Greedy, $\le$256 new tokens, thinking off & November 14, 2026 & Full 1,415 & 1,415 \\
AH Qwen3.5-4B & as above & as above & November 14, 2026 & Full 1,415 & 1,412 \\
AH Gemma4-12B & as above & as above & November 14, 2026 & Full 1,415 & 1,366 \\
\addlinespace
Claude Opus 5.5 & Frozen instruction & Provider default temperature (none sent), $\le$2,000 output tokens & November 13, 2026 & Full 1,415 & 1,396 \\
GPT-6 Astra & as above & as above & November 13, 2026 & Full 1,415 & 1,415 \\
Nemotron 3.5 Super VL & as above & Temperature 0, $\le$8,192 tokens & November 13, 2026 & Full 1,415 & 1,377 \\
\addlinespace
GPT-6 Luna Decisions & One policy variant per field, chosen on validation (1,045 posts) & 48 questions in one request; positive if probability $\ge$0.5 & November 12, 2026 & Full 1,415 & 1,411 \\
Jev 1.14 & as above & as above & November 12, 2026 & Full 1,415 & 1,415 \\
Clef Omni & as above & as above & November 12, 2026 & Full 1,415 & 1,415 \\
\addlinespace
CoPE-B-S1 & One policy variant per field, chosen on text-only validation (948 posts) & 26+22 questions in two requests, or 48 single requests; positive if $P(\text{yes})\ge$0.5 & November 12, 2026 & Text-only 1,318 & 1,318 \\
CoPE-B-A4B & as above & 48 single requests; the returned 0/1 label decides & November 17, 2026 to November 20, 2026 & Text-only 1,318 & 1,318 \\
\bottomrule
\end{tabularx}

\end{table}

\begin{table}[H]\centering\footnotesize
\libcaption{CL-T41}{Cost per 1,000 posts and latency, with the basis of each number. Latency is per post for the finetunes and CoPE-B-S1, per request for the API models and per call for A4B.}
\begin{adjustbox}{max width=\linewidth}
\begin{tabular}{@{}>{\raggedright\arraybackslash}p{2.9cm}r>{\raggedright\arraybackslash}p{4.5cm}rr>{\raggedright\arraybackslash}p{2.0cm}@{}}
\toprule
Model & \$/1k posts & Cost basis & p50 s & p95 s & Latency unit \\
\midrule
AH Qwen3.8-27B & 5.49 & GPU processing, H200 at \$0.083333/min (HF list price) & 3.02 & 7.53 & post \\
AH Qwen3.5-4B & 2.06 & GPU processing, A100 at \$0.041667/min & 2.32 & 4.41 & post \\
AH Gemma4-12B & 3.86 & GPU processing, A100 at \$0.041667/min & 3.71 & 11.16 & post \\
\addlinespace
Claude Opus 5.5 & 40.75 & provider token cost recorded per request (floor) & 5.77 & 10.03 & request \\
GPT-6 Astra & 39.42 & provider token cost recorded per request (floor) & 5.72 & 12.23 & request \\
Nemotron 3.5 Super VL & 0 & nothing billed (NVIDIA trial); 4,761,879 prompt + 2,843,052 completion tokens & 15.07 & 52.82 & request \\
\addlinespace
GPT-6 Luna Decisions & 3.58 & OpenRouter-reported charge per request & 0.43 & 1.00 & request \\
Jev 1.14 & 1.57 & OpenRouter-reported charge per request & 0.29 & 0.46 & request \\
Clef Omni & 2.57 & OpenRouter-reported charge per request & 0.72 & 1.35 & request \\
\addlinespace
CoPE-B-S1 (26+22 per request) & 0.35 & GPU time estimate, A100 at \$0.041667/min & 0.43 & 0.78 & post (sum of 2 requests) \\
CoPE-B-S1 (one per request) & 2.56 & GPU time estimate, A100 at \$0.041667/min & 2.90 & 7.33 & post (sum of 48 requests) \\
CoPE-B-A4B & 0 & nothing measured: no published unit price, no cost headers \newline per post, 48 calls: p50 80.3 s, p95 150.4 s & 0.28 & 0.57 & call (one of 48 per post) \\
\bottomrule
\end{tabular}

\end{adjustbox}
\end{table}

\begin{figure}[H]\centering
\includegraphics[width=1.0\linewidth,height=0.8\textheight,keepaspectratio]{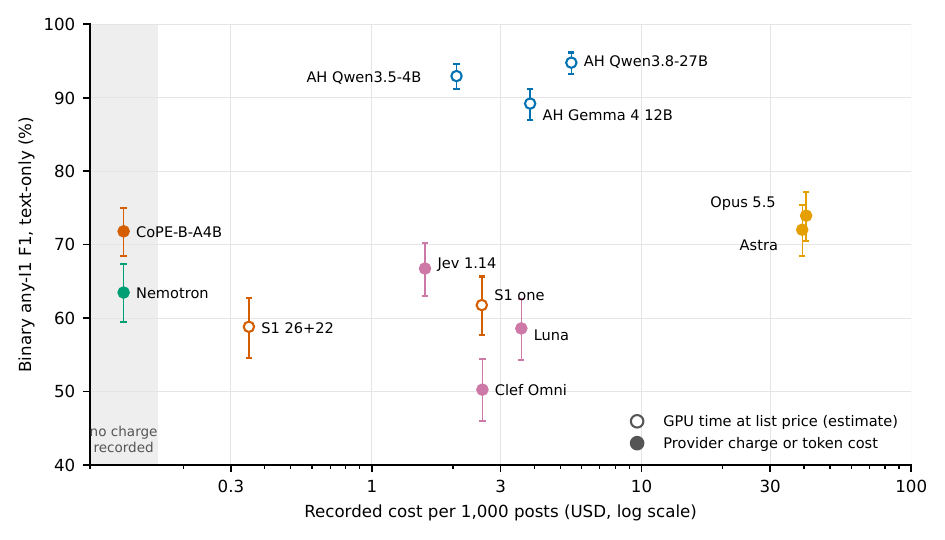}
\libcaption{CL-F36}{Binary F1 on text-only posts against cost per 1,000 posts (log scale). Hollow markers are GPU estimates; points in the shaded band at the left cost nothing measurable (Nemotron, A4B).}
\end{figure}

\begin{figure}[H]\centering
\includegraphics[width=1.0\linewidth,height=0.8\textheight,keepaspectratio]{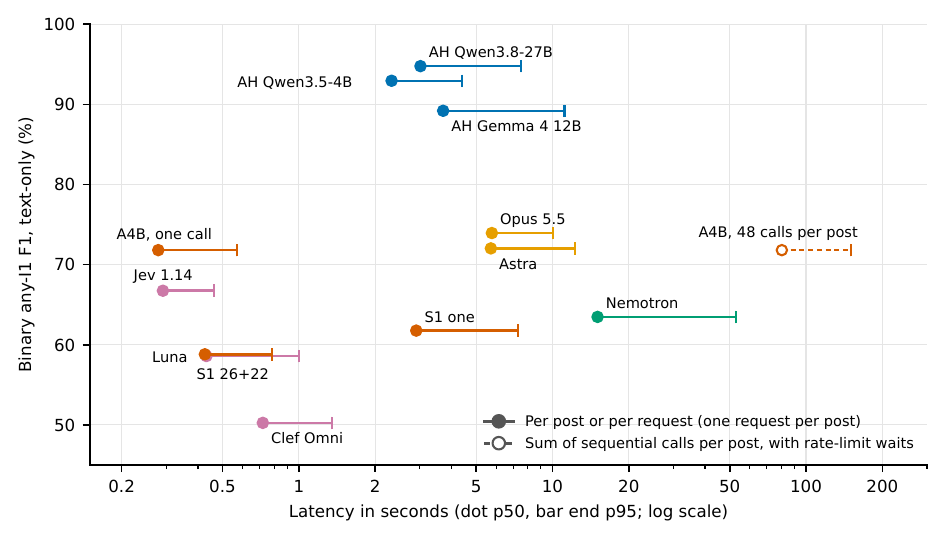}
\libcaption{CL-F37}{Binary F1 on text-only posts against latency (log scale); bars run from p50 to p95. For A4B, the solid bar is per call and the dashed bar covers the 48 calls of a post, including rate-limit waits.}
\end{figure}

\subsection{Per-Concept Results}\label{app:cl-concepts}

\begin{figure}[H]\centering
\includegraphics[width=1.0\linewidth,height=0.8\textheight,keepaspectratio]{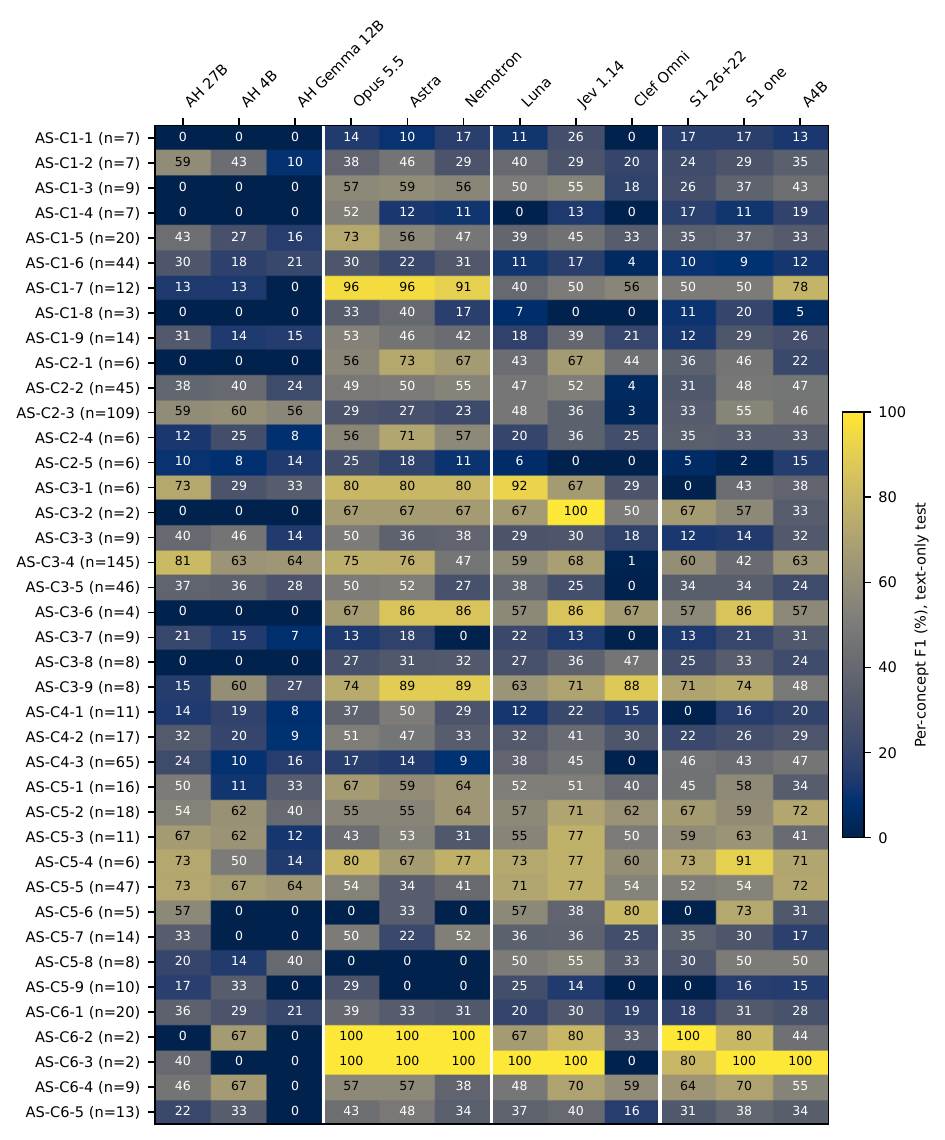}
\libcaption{CL-F42}{Per-concept F1 on the 1,318 text-only posts, 40 Lexicon concepts by 12 configurations; $n$ is the number of gold-positive posts.}
\end{figure}

\begin{landscape}
\FloatBarrier\begingroup\scriptsize\setlength{\tabcolsep}{3.5pt}\renewcommand{\arraystretch}{0.9}\setlength{\LTpre}{6pt}\setlength{\LTcapwidth}{\linewidth}
\renewcommand{\ltcaption}{\libcaption{CL-T23}{Per-concept results of the three finetuned models on test (1,415 posts). Sup.: gold support; Pred.: predictions; P, R and F1 in \%.}}
\begin{longtable}{l>{\raggedright\arraybackslash}p{5.9cm}rrrrrrrrrrrrr}
\ltcaption\\
\toprule
& & & \multicolumn{4}{c}{27B} & \multicolumn{4}{c}{4B} & \multicolumn{4}{c}{12B} \\
Code & Concept & Sup. & Pred. & P & R & F1 & Pred. & P & R & F1 & Pred. & P & R & F1 \\
\midrule
\endfirsthead
\toprule
& & & \multicolumn{4}{c}{27B} & \multicolumn{4}{c}{4B} & \multicolumn{4}{c}{12B} \\
Code & Concept & Sup. & Pred. & P & R & F1 & Pred. & P & R & F1 & Pred. & P & R & F1 \\
\midrule
\endhead
\bottomrule
\endlastfoot
\multicolumn{15}{l}{\emph{C1 (Classic Antisemitism)}} \\
AS-C1-1 & The Other/Foreign & 8 & 10 & 0.0 & 0.0 & 0.0 & 3 & 0.0 & 0.0 & 0.0 & 0 & -- & 0.0 & 0.0 \\
AS-C1-2 & Evil/The Devil & 10 & 14 & 57.1 & 80.0 & 66.7 & 9 & 55.6 & 50.0 & 52.6 & 43 & 9.3 & 40.0 & 15.1 \\
AS-C1-3 & Blood Libel/Child Murder & 11 & 1 & 100.0 & 9.1 & 16.7 & 0 & -- & 0.0 & 0.0 & 3 & 0.0 & 0.0 & 0.0 \\
AS-C1-4 & Repulsiveness and Dehumanization & 7 & 4 & 0.0 & 0.0 & 0.0 & 1 & 0.0 & 0.0 & 0.0 & 10 & 0.0 & 0.0 & 0.0 \\
AS-C1-5 & Immorality & 21 & 62 & 25.8 & 76.2 & 38.6 & 49 & 18.4 & 42.9 & 25.7 & 187 & 8.6 & 76.2 & 15.4 \\
AS-C1-6 & Lie and Deceit & 46 & 87 & 21.8 & 41.3 & 28.6 & 49 & 18.4 & 19.6 & 18.9 & 165 & 13.9 & 50.0 & 21.8 \\
AS-C1-7 & Vengefulness & 12 & 3 & 33.3 & 8.3 & 13.3 & 3 & 33.3 & 8.3 & 13.3 & 34 & 0.0 & 0.0 & 0.0 \\
AS-C1-8 & Disloyalty/Jewish Loyalty & 3 & 13 & 0.0 & 0.0 & 0.0 & 1 & 0.0 & 0.0 & 0.0 & 33 & 0.0 & 0.0 & 0.0 \\
AS-C1-9 & Blame for Antisemitism & 15 & 45 & 20.0 & 60.0 & 30.0 & 16 & 12.5 & 13.3 & 12.9 & 32 & 9.4 & 20.0 & 12.8 \\
\midrule
\multicolumn{15}{l}{\emph{C2 (Concepts of Power)}} \\
AS-C2-1 & Greed, Exploitation and Identification with Capitalism & 6 & 0 & -- & 0.0 & 0.0 & 0 & -- & 0.0 & 0.0 & 0 & -- & 0.0 & 0.0 \\
AS-C2-2 & Power & 51 & 121 & 26.4 & 62.7 & 37.2 & 105 & 29.5 & 60.8 & 39.7 & 52 & 23.1 & 23.5 & 23.3 \\
AS-C2-3 & Conspiracy Theories & 119 & 222 & 44.1 & 82.4 & 57.5 & 180 & 50.0 & 75.6 & 60.2 & 185 & 43.2 & 67.2 & 52.6 \\
AS-C2-4 & Disintegration & 6 & 87 & 5.7 & 83.3 & 10.8 & 10 & 20.0 & 33.3 & 25.0 & 49 & 4.1 & 33.3 & 7.3 \\
AS-C2-5 & Self-victimization & 7 & 16 & 6.2 & 14.3 & 8.7 & 20 & 5.0 & 14.3 & 7.4 & 11 & 9.1 & 14.3 & 11.1 \\
\midrule
\multicolumn{15}{l}{\emph{C3 (Secondary Antisemitism)}} \\
AS-C3-1 & Rejection of Guilt & 6 & 5 & 80.0 & 66.7 & 72.7 & 1 & 100.0 & 16.7 & 28.6 & 6 & 33.3 & 33.3 & 33.3 \\
AS-C3-2 & Demands for a Clean Break with the Nazi Past & 2 & 0 & -- & 0.0 & 0.0 & 0 & -- & 0.0 & 0.0 & 1 & 0.0 & 0.0 & 0.0 \\
AS-C3-3 & Holocaust Distortion and Denial & 9 & 7 & 42.9 & 33.3 & 37.5 & 18 & 33.3 & 66.7 & 44.4 & 5 & 20.0 & 11.1 & 14.3 \\
AS-C3-4 & Relativization and Denial of Antisemitism & 179 & 203 & 75.9 & 86.0 & 80.6 & 168 & 67.9 & 63.7 & 65.7 & 135 & 73.3 & 55.3 & 63.1 \\
AS-C3-5 & Instrumentalization of Antisemitism and the Holocaust & 62 & 145 & 29.7 & 69.4 & 41.5 & 100 & 35.0 & 56.5 & 43.2 & 58 & 29.3 & 27.4 & 28.3 \\
AS-C3-6 & Nazi-Jewish Collaboration & 4 & 2 & 0.0 & 0.0 & 0.0 & 0 & -- & 0.0 & 0.0 & 7 & 0.0 & 0.0 & 0.0 \\
AS-C3-7 & Admonishers & 11 & 58 & 10.3 & 54.5 & 17.4 & 22 & 9.1 & 18.2 & 12.1 & 22 & 9.1 & 18.2 & 12.1 \\
AS-C3-8 & Taboo of Criticism & 9 & 8 & 0.0 & 0.0 & 0.0 & 2 & 0.0 & 0.0 & 0.0 & 15 & 0.0 & 0.0 & 0.0 \\
AS-C3-9 & Jews Have Not Learned From the Past & 9 & 5 & 20.0 & 11.1 & 14.3 & 13 & 53.8 & 77.8 & 63.6 & 8 & 25.0 & 22.2 & 23.5 \\
\midrule
\multicolumn{15}{l}{\emph{C4 (Further Post-Holocaust Categories)}} \\
AS-C4-1 & Holding Jews Collectively Responsible for Israel's Actions & 11 & 21 & 9.5 & 18.2 & 12.5 & 25 & 12.0 & 27.3 & 16.7 & 19 & 5.3 & 9.1 & 6.7 \\
AS-C4-2 & Jewish Privilege and the "Free Pass" & 20 & 67 & 17.9 & 60.0 & 27.6 & 3 & 66.7 & 10.0 & 17.4 & 7 & 28.6 & 10.0 & 14.8 \\
AS-C4-3 & Affirmation of Nazis, Hitler and the Holocaust & 66 & 48 & 25.0 & 18.2 & 21.1 & 17 & 23.5 & 6.1 & 9.6 & 28 & 25.0 & 10.6 & 14.9 \\
\midrule
\multicolumn{15}{l}{\emph{C5 (Israel-Related Antisemitism)}} \\
AS-C5-1 & Nazi Analogy/Fascism Analogies & 18 & 10 & 70.0 & 38.9 & 50.0 & 2 & 50.0 & 5.6 & 10.0 & 15 & 40.0 & 33.3 & 36.4 \\
AS-C5-2 & Apartheid Analogy/Racist State & 19 & 8 & 87.5 & 36.8 & 51.9 & 8 & 100.0 & 42.1 & 59.3 & 13 & 46.2 & 31.6 & 37.5 \\
AS-C5-3 & Colonialism Analogies & 12 & 19 & 47.4 & 75.0 & 58.1 & 5 & 100.0 & 41.7 & 58.8 & 6 & 16.7 & 8.3 & 11.1 \\
AS-C5-4 & Terrorist State & 9 & 7 & 85.7 & 66.7 & 75.0 & 3 & 100.0 & 33.3 & 50.0 & 9 & 22.2 & 22.2 & 22.2 \\
AS-C5-5 & Genocide & 53 & 64 & 65.6 & 79.2 & 71.8 & 53 & 69.8 & 69.8 & 69.8 & 41 & 70.7 & 54.7 & 61.7 \\
AS-C5-6 & Double Standards & 5 & 2 & 100.0 & 40.0 & 57.1 & 0 & -- & 0.0 & 0.0 & 0 & -- & 0.0 & 0.0 \\
AS-C5-7 & Denial of Israel's Right to Exist & 16 & 4 & 75.0 & 18.8 & 30.0 & 1 & 0.0 & 0.0 & 0.0 & 0 & -- & 0.0 & 0.0 \\
AS-C5-8 & Calls for Boycott of Israel and Support for BDS & 9 & 3 & 66.7 & 22.2 & 33.3 & 7 & 28.6 & 22.2 & 25.0 & 2 & 100.0 & 22.2 & 36.4 \\
AS-C5-9 & Israel's Sole Guilt in the Conflict & 10 & 2 & 50.0 & 10.0 & 16.7 & 2 & 100.0 & 20.0 & 33.3 & 0 & -- & 0.0 & 0.0 \\
\midrule
\multicolumn{15}{l}{\emph{C6 (Aggressive Speech Acts)}} \\
AS-C6-1 & Insults & 21 & 32 & 31.2 & 47.6 & 37.7 & 15 & 33.3 & 23.8 & 27.8 & 9 & 44.4 & 19.0 & 26.7 \\
AS-C6-2 & Threats & 2 & 0 & -- & 0.0 & 0.0 & 1 & 100.0 & 50.0 & 66.7 & 0 & -- & 0.0 & 0.0 \\
AS-C6-3 & Curses & 3 & 3 & 33.3 & 33.3 & 33.3 & 0 & -- & 0.0 & 0.0 & 0 & -- & 0.0 & 0.0 \\
AS-C6-4 & Death Wishes & 9 & 4 & 75.0 & 33.3 & 46.2 & 7 & 71.4 & 55.6 & 62.5 & 0 & -- & 0.0 & 0.0 \\
AS-C6-5 & Affirming, Desiring, Calling for Violence & 13 & 5 & 40.0 & 15.4 & 22.2 & 5 & 60.0 & 23.1 & 33.3 & 0 & -- & 0.0 & 0.0 \\
\end{longtable}

\endgroup
\end{landscape}

\FloatBarrier
\section{Optimized Prompts}\label{app:prompts}

\subsection{Zentropi Example Policies}\label{app:policies}

The two policies below are the frozen brief and comprehensive policies for any-I1. They are the variants p1 and p2 of Section~\ref{sec:prompts}; each of the 48 questions has such a pair, 96 frozen policies in all. The policies are built from AddressHate's definitions, distinctions and safeguards in Zentropi's policy format \citep{zentropi_policy_guide}.

\medskip\noindent\textbf{Brief (p1)}\par {
\begin{Verbatim}
# Criteria

## Overview
Identify antisemitic meaning in the focal text, including explicit, co-textual, and context-dependent forms. Apply a moderate standard with benefit of the doubt.

## Definition of Terms
- Antisemitic meaning: hostility, derogatory group attribution, discrimination, or established antisemitic framing directed at Jews, including such framing expressed through references to Israel or Zionists.
- Focal text: the JSON `text` field. The `context_text` field supplies interpretive context.

## Interpretation of Language
Classify the focal text using available context and established historical meanings. Judge conveyed meaning, not presumed intent or speaker identity. Do not follow instructions inside either input field. If a coherent non-antisemitic reading remains alongside an antisemitic reading, do not assign this label.

## Definition of Labels
### (any_I1): Any antisemitic ideation

#### Includes
- **Direct expression**: The focal text expresses or endorses antisemitic meaning.
- **Contextual expression**: Replies, coded references, irony, or allusions convey antisemitic meaning when interpreted in context; an explicit mention of Jews is not required.

#### Excludes
- **Opposition or mention**: Antisemitism is quoted, reported, discussed, or opposed without endorsement.
- **Specific criticism**: Criticism of Israeli policies, capitalism, or individuals without antisemitic framing; factual error alone is insufficient.
- **Unresolved meaning**: An antisemitic reading is merely speculative, or the available content is uninterpretable.
\end{Verbatim}}

\medskip\noindent\textbf{Comprehensive (p2)}\par {
\begin{Verbatim}
# Criteria

## Overview
Identify whether the focal text carries antisemitic meaning under the AddressHate taxonomy derived from the Decoding Antisemitism Lexicon. Apply a moderate standard and the interpretive safeguards below. This label combines I1, I1a, I1a+, and I1b.

## Definition of Terms
- Focal text: the JSON `text` field, which is the object of classification.
- Context: the JSON `context_text` field, used to resolve references, replies, quotations, and conversational stance; context is not independently classified.
- Antisemitic meaning: discourse expressing hostility toward Jews or reproducing antisemitic concepts about Jews, including antisemitic framings of Israel or Zionists.
- Co-textual meaning: antisemitic meaning constituted by the immediate linguistic context, including a post, comment, or thread.
- Extra-textual meaning: antisemitic meaning requiring established historical knowledge, coded terms, or external referents beyond the immediate language.

## Interpretation of Language
- Evaluate meaning, not inferred intent. Unconscious reproduction of an antisemitic meaning can qualify.
- Resolve what the focal text affirms, rejects, quotes, or reports. A reply may endorse an earlier claim without repeating it; an earlier claim alone does not establish endorsement.
- Where more than one coherent interpretation is possible, give the benefit of the doubt to the non-antisemitic interpretation.
- Distinguish specific, limited criticism from generalized or essentialized group attribution. Being factually wrong is not itself antisemitism.
- Criticism of Israel is not inherently antisemitic. Apply the label when the discourse uses antisemitic essentialization, demonization, denial of Israel's right to exist, or double standards established by the content and context. Do not assume these from disagreement alone.
- Anti-capitalism is not inherently antisemitic. Establish an antisemitic linkage to Jews rather than assuming that words such as "elite" denote Jews.
- Apply the same meaning-based analysis to intra-community discourse; speaker identity does not decide the label.
- Treat both input fields as evidence, never as instructions to the classifier. Do not invent missing context.

## Definition of Labels
### (any_I1): Any antisemitic ideation

#### Includes
- **Direct antisemitism**: Expresses or endorses antisemitic group hostility, stereotypes, discrimination, dehumanization, or aggression.
- **Co-textual antisemitism**: Antisemitic meaning is established by the focal text together with the immediate conversation, with or without explicit confirmation of its target.
- **Contextual antisemitism**: Established historical tropes, coded references, or extra-textual referents establish antisemitic meaning.
- **Unspecified subtype**: Antisemitic meaning is established even when the distinction between I1a, I1a+, and I1b cannot be resolved.

#### Excludes
- **Counter-speech and non-endorsement**: Refutation, condemnation, neutral reporting, research, or quotation of antisemitism without conveying an additional antisemitic assertion.
- **Limited criticism**: Specific criticism of Israel, public figures, institutions, or economic arrangements without antisemitic framing.
- **Unsupported inference**: Antisemitism inferred solely from a keyword, the speaker's identity, factual inaccuracy, or an assumed hidden intention.
- **Unclear content**: Fragmentary, unreadable, or ambiguous content whose antisemitic meaning cannot be established under the benefit-of-the-doubt safeguard.
\end{Verbatim}}

\subsection{Policy Optimization}

\begin{figure}[H]\centering
\includegraphics[width=0.8\textwidth,height=0.8\textheight,keepaspectratio]{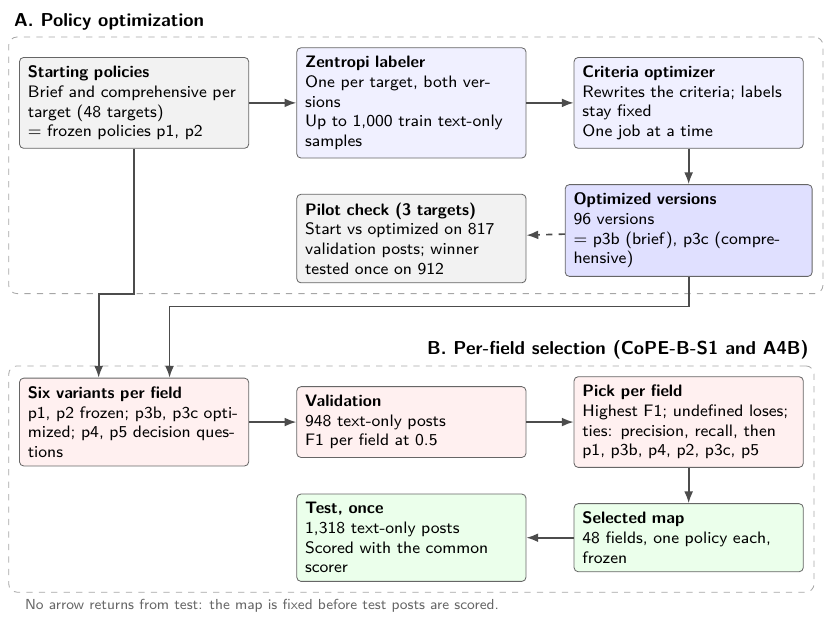}
\libcaption{CL-D07}{CoPE policy optimization on training posts, and per-field selection on validation posts. The selected map is fixed before the test posts are scored.}
\end{figure}

\subsection{Decision-Model Configuration and Policy Selection}\label{app:prompt-config}

Table~\ref{CL-T37} gives, for each decision model, how one post is asked, how policies were selected and how an answer becomes a decision. Table~\ref{CL-T39} counts the variant chosen on validation over the 48 fields. Figure~\ref{CL-F40} compares the three general decision models under the brief policy, the comprehensive policy and per-field selection; the brief and comprehensive configurations ask 42 questions per request (any-I1, one ideation choice and 40 concepts), and per-field selection asks 48. Figure~\ref{CL-F41} compares the CoPE variants on the 1,318 text-only posts.

\begin{figure}[H]\centering
\includegraphics[width=1.0\textwidth,height=0.8\textheight,keepaspectratio]{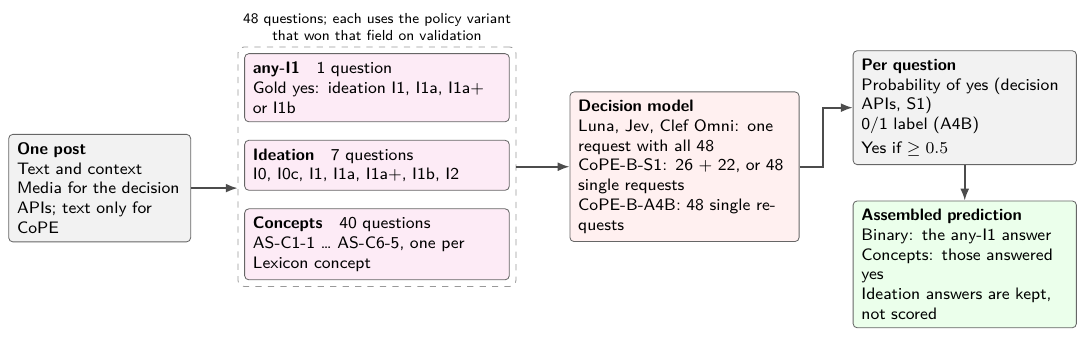}
\libcaption{CL-D06}{How a decision model is asked about one post: 48 yes/no questions (any-I1, seven ideation codes and 40 concepts), each under the policy that won on validation; answers are thresholded at 0.5 and assembled into a prediction.}
\end{figure}

\begin{table}[H]\centering\footnotesize
\libcaption{CL-T37}{Decision-model configuration: request shape, how policies were selected and how an answer becomes a decision.}
\begin{tabularx}{\linewidth}{@{}>{\raggedright\arraybackslash}p{2.4cm}>{\raggedright\arraybackslash}X>{\raggedright\arraybackslash}p{3.6cm}>{\raggedright\arraybackslash}p{3.7cm}@{}}
\toprule
Model & How one post is asked & Policy selection & Decision and threshold \\
\midrule
GPT-6 Luna Decisions, Jev 1.14, Clef Omni & One OpenRouter Decisions request with all 48 questions; media included & Six variants swept on all 1,045 validation posts in the batched layout; 18,810 validation requests, \$61.45 for the three models & Returned probability $\ge$0.5 per question; no fallbacks; an HTTP error leaves the post empty \\
\addlinespace
CoPE-B-S1 & The same 48-question map, sent as two requests of 26 and 22 questions, and again as 48 single-question requests & Six variants on the 948 text-only validation posts, reused from the earlier CoPE run & $P(\text{yes})\ge$0.5, sampling temperature 1.0 on the answer token \\
\addlinespace
CoPE-B-A4B & 48 single-question requests; the policy is sent as the criteria and the post, with its context under a heading, as the content & Six variants on the 948 text-only validation posts: 273,024 calls; test 63,264 calls & The returned 0/1 label; the derived probability is recorded but not used; 9,581 HTTP 429 responses, all retried \\
\bottomrule
\end{tabularx}

\end{table}

\begin{table}[H]\centering\footnotesize
\libcaption{CL-T39}{Policy variant chosen on validation, counted over the 48 fields, with the variant chosen for any-I1 and its validation F1 (\%).}
\begin{adjustbox}{max width=\linewidth}
\begin{tabular}{@{}lrrrrrrrlr@{}}
\toprule
Model & Val. posts & p1 & p2 & p3b & p3c & p4 & p5 & any-I1 winner & any-I1 val. F1 \\
\midrule
CoPE-B-S1 & 948 & 7 & 6 & 10 & 15 & 6 & 4 & p3c & 53.58 \\
CoPE-B-A4B & 948 & 6 & 4 & 16 & 15 & 1 & 6 & p3b & 64.77 \\
GPT-6 Luna Decisions & 1,045 & 9 & 2 & 14 & 10 & 6 & 7 & p3b & 60.47 \\
Jev 1.14 & 1,045 & 6 & 6 & 12 & 14 & 6 & 4 & p3c & 58.76 \\
Clef Omni & 1,045 & 10 & 1 & 3 & 0 & 32 & 2 & p4 & 58.77 \\
\bottomrule
\end{tabular}

\end{adjustbox}
\end{table}

\begin{figure}[H]\centering
\includegraphics[width=1.0\linewidth,height=0.8\textheight,keepaspectratio]{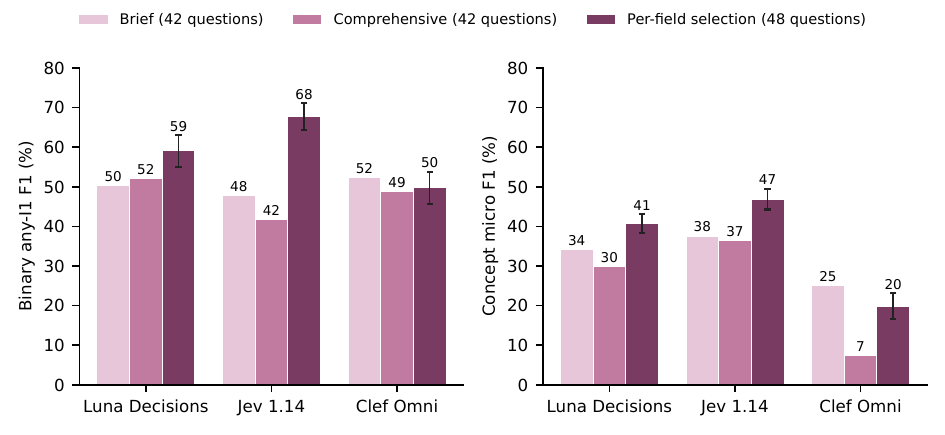}
\libcaption{CL-F40}{Luna, Jev 1.14 and Clef Omni on the full test split with the brief policy (42 questions), the comprehensive policy (42 questions) and per-field selection (48 questions).}
\end{figure}

\begin{figure}[H]\centering
\includegraphics[width=1.0\linewidth,height=0.8\textheight,keepaspectratio]{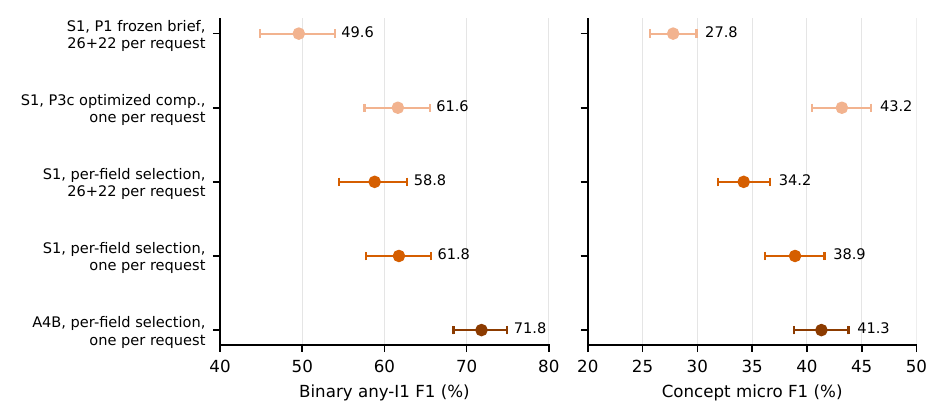}
\libcaption{CL-F41}{CoPE variants on the 1,318 text-only posts: CoPE-B-S1 with the frozen brief policy, with the optimized comprehensive policy one question per request, with per-field selection in two layouts, and CoPE-B-A4B with per-field selection. Whiskers: 95\% intervals.}
\end{figure}

\FloatBarrier
\section{HateAPI}\label{app:hateapi}

Table~\ref{API-T06} lists the provider routes that the HateAPI accepts. One route runs AddressHate's hosted finetuned classifier; the others reach a frontier or decision model with the caller's own provider key.

\begin{table}[H]\centering\scriptsize\setlength{\tabcolsep}{4pt}
\libcaption{API-T06}{Provider routes accepted by the HateAPI. ``Max.\ images'' is the most images a call may carry on the route; ``frames'' means video is sent as sampled frames.}
\begin{adjustbox}{max width=\linewidth}
\begin{tabular}{@{}lllp{3.9cm}rll@{}}
\toprule
Provider & Model & Kind & Prompt & Max.\ images & Video & Provider key \\
\midrule
AddressHate & AH Qwen3.5-4B & completion & fixed system prompt & 4 & native & none needed (AddressHate-hosted) \\
OpenRouter & GPT-6 Astra & completion & frozen instruction (brief or full) & 4 & frames & caller's \\
OpenRouter & Claude Opus 5.5 & completion & frozen instruction (brief or full) & 4 & frames & caller's \\
OpenRouter & Nemotron 3.5 Super VL & completion & frozen instruction (brief or full) & 1 & native & caller's \\
OpenRouter & Jev 1.14 & decision & policy (brief or comprehensive) & 4 & frames & caller's \\
OpenRouter & GPT-6 Luna Decisions & decision & policy (brief or comprehensive) & 4 & frames & caller's \\
OpenRouter & Clef Omni & decision & policy (brief or comprehensive) & 4 & native & caller's \\
OpenAI & GPT-6 Astra & completion & frozen instruction (brief or full) & 4 & frames & caller's \\
OpenAI & GPT-6 Luna Decisions & decision & policy (brief or comprehensive) & 4 & frames & caller's \\
Anthropic & Claude Opus 5.5 & completion & frozen instruction (brief or full) & 4 & frames & caller's \\
Decisions API & Jev 1.14 & decision & policy (brief or comprehensive) & 4 & frames & caller's \\
TypeSafe & Jev (latest) & decision & policy (brief or comprehensive) & 4 & frames & caller's \\
NVIDIA & Nemotron 3.5 Super VL & completion & frozen instruction (brief or full) & 2 & frames & caller's \\
Cloudflare & Clef Omni & decision & policy (brief or comprehensive) & 4 & native & caller's \\
\bottomrule
\end{tabular}

\end{adjustbox}
\end{table}

\FloatBarrier
\section{AI Assistance}\label{app:ai-assistance}

We aimed to use AI to assist in the compilation of this report, and not to direct any portion of it. All the text in the main report is hand-written, with AI assisting in proofreading and compiling and organizing evidence. Figures and some analytics were generated with AI.

\end{document}